\documentclass[10pt,twocolumn,letterpaper]{article}

\usepackage[normalem]{ulem}
\usepackage[pagenumbers]{cvpr} %

\newcommand{\method}[1]{\textit{LayersAsFrames}}

\usepackage{booktabs}
\usepackage{multirow}
\usepackage{pifont}
\usepackage{graphicx}
\usepackage{amssymb}
\usepackage[table]{xcolor}

\definecolor{ckgreen}{RGB}{34,139,34}
\definecolor{ckgray}{RGB}{170,170,170}
\definecolor{oursrow}{gray}{0.95}
\newcommand{\cmark}{\textcolor{ckgreen}{\ding{51}}}
\newcommand{\xmark}{\textcolor{ckgray}{\ding{55}}}
\newcommand{\na}{\textcolor{gray!70}{--}}  %

\definecolor{vid}{RGB}{40,90,160}
\definecolor{lay}{RGB}{10,160,20}
\definecolor{rowgray}{gray}{0.95}

\newcommand{\posresult}[1]{{\textcolor{ForestGreen}{\textbf{#1}}}}
\newcommand{\negresult}[1]{{\textcolor{red}{\textbf{#1}}}}

\newcommand{\fst}[1]{\textbf{#1}}
\newcommand{\snd}[1]{\underline{#1}}

\usepackage{makecell}   %
\newcommand{\nr}{\textcolor{gray!80}{\scriptsize n/r}}   %

  \usepackage{tikz,amsmath}
  \usetikzlibrary{arrows.meta,calc,decorations.pathreplacing}

  \usepackage{graphicx}
\usepackage{amsmath}
\usepackage{xcolor}
\usepackage{tikz}
\usetikzlibrary{arrows.meta,shadows}

\usepackage{graphicx}

\newcommand{\papericon}{%
  \raisebox{-0.22\height}{\includegraphics[height=1.1em]{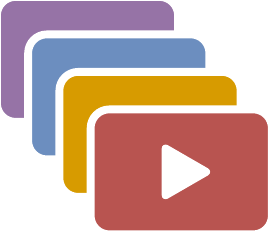}}%
}
\usepackage{xcolor}
\usepackage{pifont}
\usepackage{booktabs}

\newcommand{\gain}[1]{\textcolor{green!50!black}{#1}}
\definecolor{earlyPurple}{RGB}{112,48,160}
\newcommand{\tzdir}{sec/figures/fig/teaser/}

\newcommand{\crello}{Crello}                  %
\newcommand{\lica}{LICA}                      %
\newcommand{\prism}{PrismLayersPro}           %
\newcommand{\wan}{Wan2.2}                     %
\newcommand{\ltx}{LTX-2.5}                    %
\newcommand{\qwen}{Qwen-Image-Layered}        %

 \usepackage{colortbl}
\definecolor{oursrow}{RGB}{226,240,217}

\usepackage{tcolorbox}
\newtcolorbox{promptbox}[1]{colback=black!3, colframe=black!35, boxrule=0.5pt, arc=2pt,
  left=6pt, right=6pt, top=4pt, bottom=4pt, fonttitle=\bfseries\small, coltitle=black,
  colbacktitle=black!10, title={#1}}

  \usepackage{wrapfig}

\usepackage{placeins}

\definecolor{cvprblue}{rgb}{0.21,0.49,0.74}
\ifdefined\supponly\usepackage{xr}\fi
\usepackage[pagebackref,breaklinks,colorlinks,allcolors=cvprblue]{hyperref}
\makeatletter
\newcommand*{\addFileDependency}[1]{\typeout{(#1)}\@addtofilelist{#1}\IfFileExists{#1}{}{\typeout{No file #1.}}}
\makeatother
\ifdefined\supponly
  \addFileDependency{main_cvpr.tex}
  \addFileDependency{main_cvpr.aux}
\fi

\def\confName{CVPR}
\def\confYear{2027}

\usepackage{ulem}

\title{\vspace{-1.0cm}\resizebox{\linewidth}{!}
{\papericon\hspace{0.25em}LayersAsFrames: Image Layer Decomposition as Video Generation}}

\author{
Raghudeep Gadde$^{1*}$\quad
Manushree Vasu$^{2*}$\quad
Varun Jampani$^{1}$\quad
Deepti Ghadiyaram$^{2}$\\
$^{1}$Arcade AI\quad
$^{2}$Boston University
}

\begin{document}

\twocolumn[{%
\renewcommand\twocolumn[1][]{#1}%
\maketitle
{\renewcommand{\thefootnote}{*}\footnotetext{Equal contribution.}}

\begin{center}
  \providecommand{\tzdir}{sec/figures/fig/teaser/}  %
\providecommand{\method}{LayersAsFrames}
\usetikzlibrary{arrows.meta,shadows}
{\fontfamily{phv}\selectfont%
\definecolor{inkD}{HTML}{1A1A1A}\definecolor{ink}{HTML}{222222}\definecolor{inkM}{HTML}{555555}
\definecolor{vaA}{HTML}{B85450}\definecolor{vaAd}{HTML}{843C39}
\definecolor{vaB}{HTML}{D79B00}\definecolor{vaBd}{HTML}{9A6F00}
\definecolor{vaC}{HTML}{6C8EBF}\definecolor{vaCd}{HTML}{4D6689}
\definecolor{vaD}{HTML}{9673A6}\definecolor{vaDd}{HTML}{6C5277}
\definecolor{vaK}{HTML}{9E9E9E}\definecolor{vaKd}{HTML}{616161}
\definecolor{gTx}{HTML}{353A44}
\definecolor{tBg}{HTML}{E8F1FA}\definecolor{tBd}{HTML}{8FB0DA}\definecolor{tTx}{HTML}{1F4E8C}
\definecolor{pBg}{HTML}{EDEDED}\definecolor{pBd}{HTML}{6B6B6B}\definecolor{pTx}{HTML}{2A2A2A}
\definecolor{rL}{HTML}{FFE9A8}\definecolor{rLt}{HTML}{5C4700}\definecolor{rStk}{HTML}{D6B656}
\definecolor{bBg}{HTML}{E3EDFC}\definecolor{bBd}{HTML}{6C8EBF}\definecolor{bTx}{HTML}{2E5A9C}
\definecolor{bL}{HTML}{C3D7F5}\definecolor{bLt}{HTML}{1F3F70}\definecolor{bStk}{HTML}{6C8EBF}
\definecolor{loF}{HTML}{FFE3C2}\definecolor{loD}{HTML}{E58A2E}\definecolor{loT}{HTML}{7A3E00}
\definecolor{film}{HTML}{1E1E22}\definecolor{hole}{HTML}{E9ECF1}
\definecolor{okG}{HTML}{2E9E4F}\definecolor{noR}{HTML}{D64545}
\colorlet{vaFrz}{blue!60!cyan!80!black}\definecolor{vaFire}{RGB}{204,60,40}\colorlet{vaFireY}{yellow!70!orange}
\providecommand{\tzSnowC}{}\renewcommand{\tzSnowC}[1]{\tikz[baseline=-0.6ex,sharp corners]{\foreach \a in {30,90,...,330}{\draw[#1,line width=0.55pt,line cap=round] (0,0) -- (\a:0.11); \draw[#1,line width=0.45pt,line cap=round] (\a:0.065) -- ++(\a+45:0.035) (\a:0.065) -- ++(\a-45:0.035);}}}
\providecommand{\tzSnow}{}\renewcommand{\tzSnow}{\tzSnowC{vaFrz}}
\providecommand{\tzFlame}{}\renewcommand{\tzFlame}[2]{\tikz[baseline=0ex,x=0.55em,y=0.55em,sharp corners]{
  \fill[#1] (0,0) .. controls (-0.5,0) and (-0.55,0.5) .. (-0.2,0.85) .. controls (-0.15,0.6) and (0,0.55) .. (0.02,0.55)
    .. controls (0.1,0.8) and (0,1.0) .. (0.08,1.2) .. controls (0.5,0.9) and (0.55,0.35) .. (0.35,0.14) .. controls (0.25,0.03) and (0.12,0) .. (0,0) -- cycle;
  \fill[#2] (0.02,0.08) .. controls (-0.2,0.1) and (-0.2,0.35) .. (0.0,0.5) .. controls (0.05,0.38) and (0.22,0.3) .. (0.18,0.15) .. controls (0.14,0.09) and (0.08,0.08) .. (0.02,0.08) -- cycle;}}
\providecommand{\tzFire}{}\renewcommand{\tzFire}{\tzFlame{vaFire}{vaFireY}}
\providecommand{\tzRocket}{}\renewcommand{\tzRocket}{\raisebox{-0.2ex}{\includegraphics[height=1.05em]{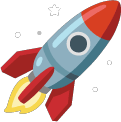}}}
\providecommand{\tzLogo}{}\renewcommand{\tzLogo}{\raisebox{-0.55ex}{\includegraphics[height=1.75em]{sec/figures/icon.pdf}}}
\resizebox{0.97\textwidth}{!}{%
\begin{tikzpicture}[x=1cm,y=1cm,font=\small,ink,
  arS/.style={-{Stealth[length=3.6pt,width=3pt]},line width=0.8pt,black!80},
  ar/.style={-{Stealth[length=5pt,width=4pt]},line width=0.9pt,black!80},
  panel/.style 2 args={fill=#1,draw=#2,line width=1.1pt,rounded corners=8pt,drop shadow={shadow xshift=0.8pt,shadow yshift=-1.3pt,opacity=0.12,fill=black!70}},
  ptitle/.style={font=\footnotesize\bfseries,anchor=north west,align=left},
  img/.style={inner sep=0pt,anchor=south west},
  axis/.style={-{Stealth[length=5pt,width=4pt]},gTx!80,line width=1pt},
  axl/.style={font=\scriptsize\bfseries,text=gTx!80,inner sep=1.5pt},
  axt/.style={font=\scriptsize\bfseries\itshape,text=gTx!80,inner sep=1.5pt},
  hdr/.style={font=\footnotesize\bfseries,text=gTx!85,align=center}]

\draw[panel={tBg}{tBd}] (0,0.18) rectangle (17.4,3.4);
\node[font=\normalsize\bfseries,text=tTx] at (8.7,3.03) {\raisebox{-0.45ex}{\includegraphics[height=1.45em]{sec/figures/icon.pdf}}\;\method{}};
\def\ry{1.8}   %
\def\ryL{1.56} %

\node[hdr,anchor=base] at (1.6,2.4) {Input Composite {\itshape I}};
\node[img] at (0.3,{\ryL-0.68}) {\includegraphics[width=2.6cm]{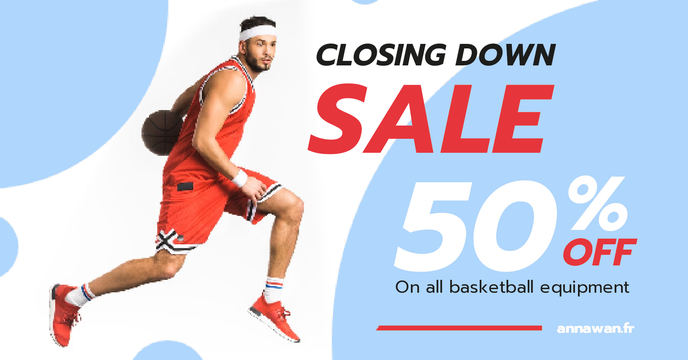}};
\draw[vaK,line width=0.8pt] (0.3,{\ryL-0.68}) rectangle ++(2.6,1.36);
\draw[ar] (3.0,\ryL) -- (3.38,\ryL);

\node[hdr,anchor=base] at (4.84,2.62) {RGBA Layers};
\node[font=\scriptsize\bfseries,text=gTx!80,anchor=north] at (4.84,{\ryL-0.98}) {(ordered by depth)};
\foreach \k/\c/\h in {uL1/vaD/0, uL2/vaC/0.42, uL3/vaB/0.84, uL4/vaA/1.26}{
  \begin{scope}[shift={(3.45,{\ryL-0.93+\h})},cm={1,0,0.5,0.52,(0,0)}]
    \fill[inkD,opacity=0.08] (0.05,-0.08) rectangle ++(2.2,1.151);
    \node[img,transform shape] at (0,0) {\includegraphics[width=2.2cm]{\tzdir \k_glass.png}};
    \draw[\c,line width=1pt,rounded corners=1pt] (0,0) rectangle ++(2.2,1.151);
  \end{scope}}
\foreach \c/\n/\h in {vaDd/1/0, vaCd/2/0.42, vaBd/3/0.84, vaAd/4/1.26}{
  \node[font=\scriptsize\bfseries\boldmath,anchor=west,text=\c] at (6.28,{\ryL-0.63+\h}) {{\itshape L}\textsubscript{\n}};}
\draw[axis] (6.86,{\ryL+0.7}) -- (6.86,{\ryL-0.7});
\node[axl,anchor=south] at (6.86,{\ryL+0.72}) {front};
\node[axl,anchor=north] at (6.86,{\ryL-0.72}) {back};

\node[font=\large\bfseries\boldmath,text=gTx] at (7.8,{\ryL+0.28}) {$\approx$};
\node[font=\scriptsize\bfseries,text=gTx!80,align=center,inner sep=0pt] at (7.8,{\ryL-0.32})
  {front = earlier\\[1pt]back = later};

\def\fx{8.75}\def\fw{1.55}\def\fg{0.1}\def\fh{0.811}\def\fyy{1.4}
\pgfmathsetmacro{\fW}{5*\fw+6*\fg}
\node[hdr,anchor=base] at ({\fx+\fW/2},2.62) {Frames of a Video Clip};
\fill[film,rounded corners=2.5pt] (\fx,{\fyy-0.2}) rectangle ({\fx+\fW},{\fyy+\fh+0.2});
\foreach \s in {0,...,20}{
  \fill[white,rounded corners=0.4pt] ({\fx+0.12+\s*0.39},{\fyy-0.15}) rectangle ++(0.14,0.09);
  \fill[white,rounded corners=0.4pt] ({\fx+0.12+\s*0.39},{\fyy+\fh+0.06}) rectangle ++(0.14,0.09);}
\foreach \f/\c/\i/\lab in {ucomposite/vaK/0/{{\itshape I} (condition)}, uL4_film/vaA/1/{{\itshape L}\textsubscript{4}}, uL3_film/vaB/2/{{\itshape L}\textsubscript{3}}, uL2_film/vaC/3/{{\itshape L}\textsubscript{2}}, uL1_film/vaD/4/{{\itshape L}\textsubscript{1}}}{
  \pgfmathsetmacro{\xf}{\fx+\fg+\i*(\fw+\fg)}
  \node[img] at (\xf,\fyy) {\includegraphics[width=\fw cm]{\tzdir \f.png}};
  \ifnum\i=0 \draw[vaKd,line width=1.1pt,dash pattern=on 3pt off 2pt] (\xf,\fyy) rectangle ++(\fw,\fh);
  \else \draw[\c,line width=1.1pt] (\xf,\fyy) rectangle ++(\fw,\fh); \fi
  \node[font=\scriptsize\bfseries\boldmath,text=\c!80!black,anchor=base] at ({\xf+\fw/2},0.82) {\lab};}
\draw[axis] (\fx,0.58) -- ({\fx+\fW},0.58);
\node[axl,anchor=north west] at (\fx,0.54) {earlier};
\node[axl,anchor=north east] at ({\fx+\fW},0.54) {later};
\node[axt,anchor=north] at ({\fx+\fW/2},0.54) {time order};

\node[font=\footnotesize\bfseries,text=ink,inner xsep=8pt] (ki) at (8.7,-0.17) {Key insight: reuse a video generation model as is};
\draw[black!35,line width=0.6pt] (0.15,-0.17) -- (ki.west) (ki.east) -- (17.25,-0.17);

\begin{scope}[yshift=-0.33cm]
\def\yc{-1.4}   %
\providecommand{\tzBlk}{}\renewcommand{\tzBlk}[6]{%
  \filldraw[fill=#3,draw=\blkStk,line width=1.1pt,rounded corners=5pt] (#1,{\yc-0.5}) rectangle (#2,{\yc+0.5});
  \node[align=center,text=#4,font=\footnotesize\bfseries,inner sep=0pt] at ({(#1+#2)/2},\yc) {#5};
  \if\relax\detokenize{#6}\relax\else
  \fill[white,draw=\blkStk,line width=0.8pt] ({#2+0.02},{\yc+0.5}) circle (0.17);
  \node[inner sep=0pt,scale=0.85] at ({#2+0.02},{\yc+0.5}) {#6};\fi}
\providecommand{\tzThumb}{}\renewcommand{\tzThumb}[2]{%
  \node[img] at (#1,{\yc-0.301}) {\includegraphics[width=1.15cm]{\tzdir ucomposite.png}};
  \draw[#2,line width=0.6pt] (#1,{\yc-0.301}) rectangle ++(1.15,0.602);}
\providecommand{\tzRow}{}\renewcommand{\tzRow}[5]{%
  \node[font=\fontsize{6.3}{7.5}\selectfont,text=ink,anchor=west,inner xsep=0pt,text height=1.7ex,text depth=0.45ex] (tzr) at #1
    {{\color{#3}\usefont{U}{pzd}{m}{n}#2}\;\textcolor{#3}{\bfseries #4}};
  \node[font=\fontsize{6.3}{7.5}\selectfont,text=black,anchor=east,inner xsep=0pt,text height=1.7ex,text depth=0.45ex] at (\tzRight,0 |- tzr.west) {#5};}
\newlength{\tzLab}
\providecommand{\tzX}{\char56}\providecommand{\tzC}{\char52}

\def\blkStk{rStk}
\draw[panel={pBg}{pBd}] (0,-0.12) rectangle (8.6,-3.1);
\node[ptitle,text=pTx] (ptl) at (0.15,-0.2) {Prior Work: Retrofitted Image Models};
\node[font=\scriptsize\itshape,text=pTx,anchor=base east,inner sep=0pt] at (8.45,0 |- ptl.base) {e.g., Qwen-Image-Layered};
\tzThumb{0.3}{vaK}
\draw[arS] (1.5,\yc) -- (1.77,\yc);
\tzBlk{1.8}{3.1}{rL}{rLt}{RGBA\\VAE}{\tzFire}
\draw[arS] (3.13,\yc) -- (3.45,\yc);
\tzBlk{3.48}{5.18}{rL}{rLt}{Layered\\DiT}{\tzFire}
\draw[arS] (5.21,\yc) -- (5.62,\yc);
\foreach \k/\c/\h in {uL1/vaD/0, uL2/vaC/0.2, uL3/vaB/0.4, uL4/vaA/0.6}{
  \begin{scope}[shift={(5.65,{\yc-0.68+\h})},cm={1,0,0.5,0.52,(0,0)}]
    \node[img,transform shape] at (0,0) {\includegraphics[width=2.1cm]{\tzdir \k_glass.png}};
    \draw[\c,line width=0.9pt] (0,0) rectangle ++(2.1,1.099);
  \end{scope}}
\setlength{\tzLab}{2.25cm}\def\tzRight{8.45}
\tzRow{(0.2,-2.22)}{\tzX}{noR}{ARCHITECTURE}{Custom RGBA VAE, layer-specific DiT}
\tzRow{(0.2,-2.55)}{\tzX}{noR}{TRAINING}{Multi-stage, large proprietary data}
\tzRow{(0.2,-2.88)}{\tzX}{noR}{SLOW INFERENCE}{}

\def\blkStk{bStk}
\draw[panel={bBg}{bBd}] (8.8,-0.12) rectangle (17.4,-3.1);
\node[ptitle,text=bTx] (otl) at (8.95,-0.2) {Ours: Video Diffusion Models};
\node[anchor=base east,font=\scriptsize\bfseries,text=tTx,inner sep=0pt] at (17.25,0 |- otl.base) {\raisebox{-0.35ex}{\includegraphics[height=1.45em]{sec/figures/icon.pdf}}\;\method{}};
\tzThumb{9.1}{vaK}
\draw[arS] (10.28,\yc) -- (10.55,\yc);
\tzBlk{10.58}{11.88}{bL}{bLt}{Video\\VAE}{\tzSnow}
\draw[arS] (11.91,\yc) -- (12.23,\yc);
\tzBlk{12.26}{13.96}{bL}{bLt}{Video\\DiT}{\tzSnow}
\node[fill=loF,draw=loD,line width=1pt,rounded corners=3pt,font=\scriptsize\bfseries,text=loT,inner xsep=4pt,inner ysep=2pt]
  at (13.11,{\yc-0.55}) {+\,LoRA\;\tzFire};
\draw[arS] (13.99,\yc) -- (14.27,\yc);
\fill[film,rounded corners=1.5pt] (14.3,{\yc-0.56}) rectangle (17.1,{\yc+0.56});
\foreach \s in {0,...,11}{
  \fill[hole] ({14.39+\s*0.23},{\yc-0.51}) rectangle ++(0.11,0.09);
  \fill[hole] ({14.39+\s*0.23},{\yc+0.42}) rectangle ++(0.11,0.09);}
\foreach \f/\c/\x in {uL3_film/vaB/14.66, uL2_film/vaC/15.74}{
  \node[img] at (\x,{\yc-0.262}) {\includegraphics[width=1.0cm]{\tzdir \f.png}};
  \draw[\c,line width=0.8pt] (\x,{\yc-0.262}) rectangle ++(1.0,0.523);}
\node[text=hole,font=\footnotesize\bfseries] at (14.48,\yc) {$\cdots$};
\node[text=hole,font=\footnotesize\bfseries] at (16.92,\yc) {$\cdots$};
\setlength{\tzLab}{2.6cm}\def\tzRight{17.25}
\tzRow{(9.0,-2.22)}{\tzC}{okG}{ARCHITECTURE}{Frozen, unchanged video VAE and DiT}
\tzRow{(9.0,-2.55)}{\tzC}{okG}{TRAINING}{Single-stage, small public data (${\sim}$20K)}
\tzRow{(9.0,-2.88)}{\tzC}{okG}{FASTER INFERENCE}{4.2--7.8$\times$ faster\;\tzRocket}
\end{scope}
\end{tikzpicture}}}\vspace{-0.6em}

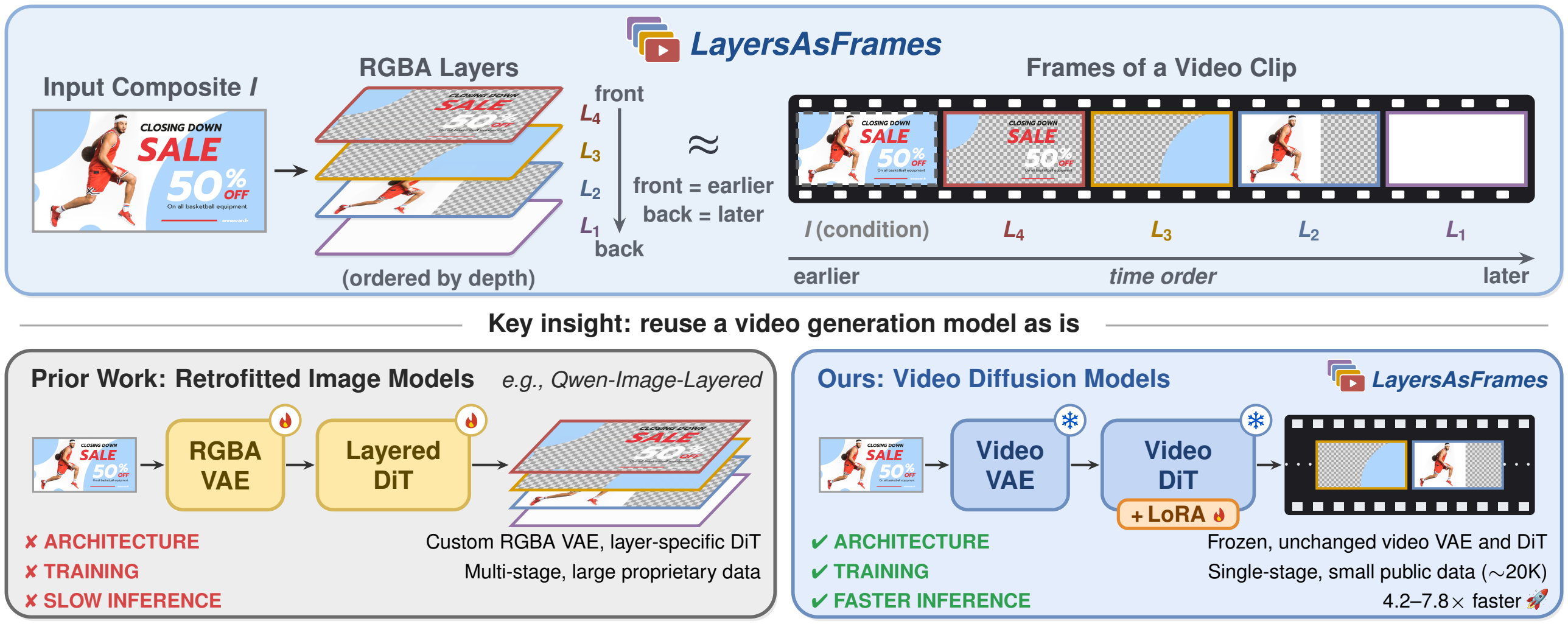
\captionof{figure}{\textbf{\method{}} treats an image's layers, ordered front (L4) to back (L1), as a clip's frames in time. Instead of retrofitting an image model with a custom RGBA VAE and DiT, we fine-tune a pretrained image-to-video model with LoRA~\cite{hu2021lora}. Each layer is rendered over black and white canvases, so the frozen video VAE suffices and alpha follows from triangulation matting.}
\label{fig:teaser}
\end{center}
\vspace{-0.5em}
}]

\begin{abstract}
{\renewcommand{\thefootnote}{*}\footnotetext{Equal contribution.}}

 \noindent 

Image layer decomposition unlocks fine-grained editability from flattened visuals by recovering an ordered stack of editable RGBA layers. Existing generative methods achieve this by heavily retrofitting image diffusion models with dedicated RGBA autoencoders, custom layer-axis modifications, and large proprietary datasets. Instead, we uncover a simpler, more natural foundation in pretrained image-to-video (I2V) diffusion models, whose innate priors for occlusion, amodal completion, and variable-length sequence generation align directly with layer decomposition. \textbf{\method{}} reformulates layer decomposition as I2V generation, treating the input composite as the first frame and its depth-ordered layers as subsequent frames. To preserve frozen RGB video autoencoders without modification, we render each RGBA layer over black and white backgrounds, recovering color and transparency analytically \textup{without training a dedicated RGBA autoencoder}. We train using LoRA on only 19.3K public Crello designs across Wan2.2 and LTX-2.5 and achieve the best IoU@5 and lowest L1 on Crello (second only to proprietary LiWi at IoU@0), outperform all baselines in zero-shot IoU@0 on LICA and PrismLayersPro, and run $4.2$--$7.8\times$ faster than Qwen-Image-Layered. On textile color separation, fine-tuning on only 150 artworks outperforms prior methods in L1 and PSNR. 
\end{abstract}

\vspace{-1.6em}
\section{Introduction}
\label{sec:intro}

Professional designers and artists work in layers, where each stores per-pixel color and transparency, to resize, recolor, restyle, or swap an element without disturbing the rest of the scene. However, most visual content including the output of modern image generators~\cite{ldm,sd35,bfl2024flux1dev,bfl2026flux2klein,dit} is a single flattened RGB image, where edits risk boundary artifacts and unintended changes elsewhere, or force regenerating the whole image. While manual decomposition into layers remains the status quo, it is slow and laborious. Bridging this gap, \textit{image layer decomposition}~\cite{layerd, cld, stablelayers, qwen_layered, mrt, pixelart} automates the recovery of an ordered stack of editable RGBA layers that composite back to the original (\cref{fig:teaser}), unlocking fine-grained downstream editing.

Automating clean layer generation is challenging and requires jointly solving segmentation, alpha matting, depth ordering, and amodal completion. Existing methods rely on image generative models that were not designed to emit an ordered sequence of transparent layers from a single image. Iterative pipelines~\cite{layerd, omnipsd} extract one layer at a time by pairing a matting network with an inpainter, causing boundary and completion errors to compound as the layer stack deepens. One-pass generative approaches avoid this by predicting all layers jointly, yet require heavy retrofitting such as per-layer bounding boxes as layout prompts~\cite{cld,mrt,pixelart}, a dedicated RGBA variational autoencoder (VAE)~\cite{alphavae,qwen_layered}, additional positional encodings to index layers, or multi-stage training~\cite{qwen_layered}. They also depend on proprietary layered corpora, with millions of samples as in \qwen{}~\cite{qwen_layered}, PixelART~\cite{pixelart} (4M), and MRT~\cite{mrt} (10M+), as shown in ~\cref{tab:properties}.

Our key insight is that \textbf{image layers and video frames share a common structural duality}: both form ordered sequences of spatially aligned images, progressing along depth rather than time. Beyond mere structural correspondence, pretrained image-to-video (I2V) diffusion models inherently learn object motion, occlusion, and amodal completion enabling them to separate visual elements and plausibly complete hidden content without task-specific training (\cref{fig:zeroshot_kf}) while their variable-length sequence generation naturally accommodates arbitrary layer counts. 

Building on these parallels, we introduce \method{}, which casts image layer decomposition as I2V generation by repurposing a pretrained \textit{video} diffusion model, leveraging its learned priors while preserving its core architecture. Specifically, the input image serves as the conditioning first frame, and its layers follow as subsequent frames from front to back. As shown in \cref{fig:teaser}, the composite and its layers form a single clip, allowing the model to generate the entire stack jointly.

However, directly repurposing I2V models for layer decomposition presents a fundamental challenge: \textit{pretrained video autoencoders operate on RGB frames and cannot represent the transparency required for RGBA layers.} Training a dedicated RGBA VAE or aligning an existing one with a pretrained video diffusion model would require substantial training and architectural adaptation. For instance, Qwen-Image-Layered 1.5~\cite{qwenlayered15} trains a 4-channel RGBA VAE for 400K steps before training its diffusion model. Instead, \textit{we represent transparency entirely within RGB by rendering each layer over black and white backgrounds.} Color and alpha can then be recovered analytically through triangulation matting~\cite{bluescreen_matting}, keeping the video VAE frozen.

\begin{figure}[t]
    \centering
    \includegraphics[width=0.9\linewidth]{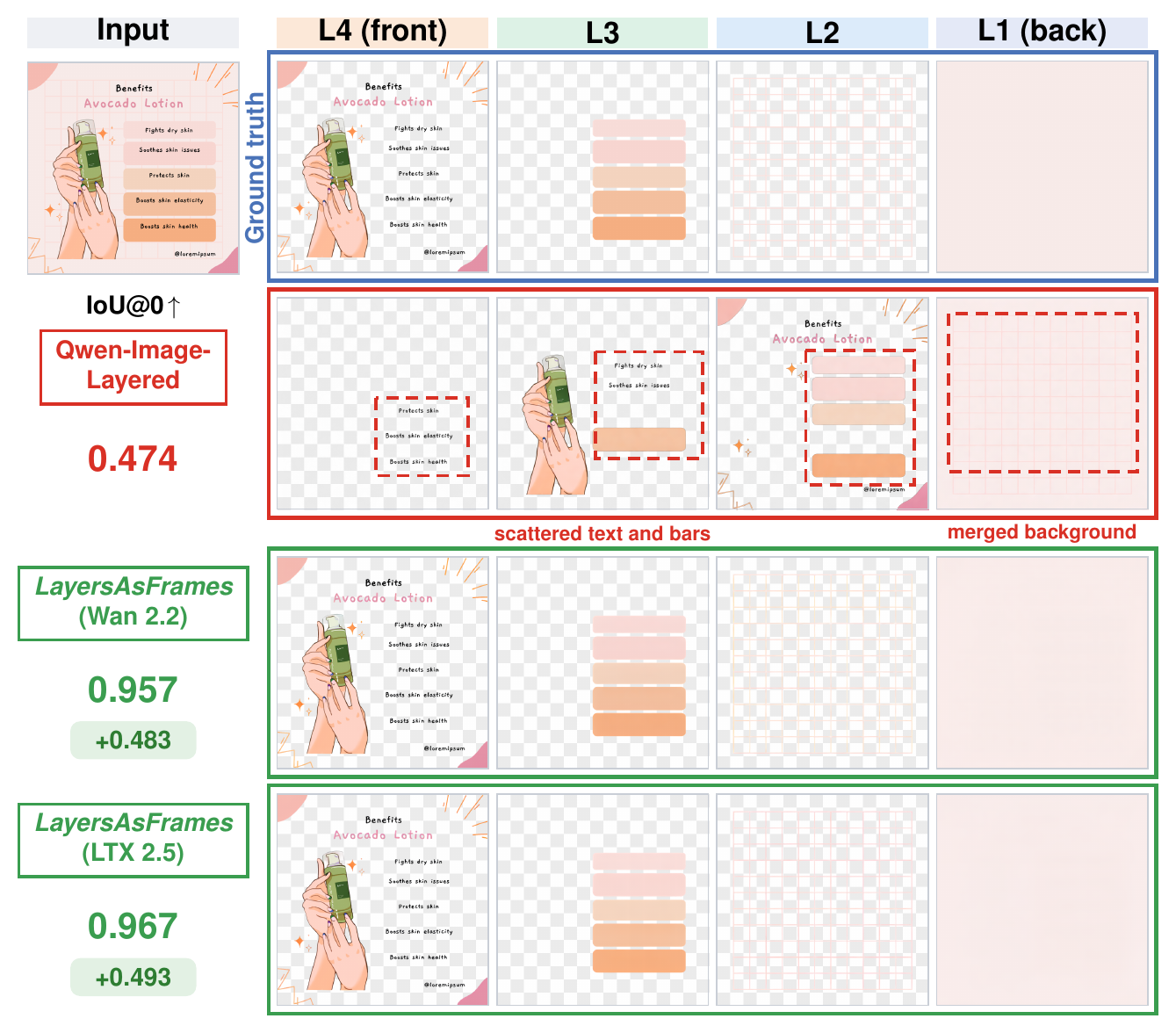}
    \caption{\textbf{\method{} turns a pretrained image-to-video model into a layer decomposer.} A zero-shot \lica{} design decomposed into four layers, from $L_4$ (front) to $L_1$ (back). \qwen{}~\cite{qwen_layered} scatters text and bars across layers and leaves the grid in the background (\textcolor{red}{\textbf{red dashed boxes}}), while \method{}, trained on only 19.3K public designs, recovers the ground-truth layers with both backbones.}
    \label{fig:lica_examples}
     \vspace{-1.0em}
\end{figure}

Furthermore, \method{} retains the pretrained model's spatio-temporal self-attention and 3D RoPE~\cite{rope} thus avoiding additional layer-specific positional encodings. We freeze the VAE, fine-tune the diffusion backbone using LoRA~\cite{hu2021lora}, and add lightweight composite guidance to condition each layer directly on the input image. By tapping into native I2V priors, \method{} establishes pretrained video models as a data-efficient foundation for image layer decomposition, learning from a small public dataset rather than the massive curated corpora as required by prior work. In summary, our contributions are:

\begin{itemize}
    \item \textbf{I2V formulation for layer decomposition:} We cast image layer decomposition as image-to-video generation, repurposing a pretrained video diffusion model to generate all layers jointly in one pass from the image alone without explicit layout guidance, across two distinct video models: Wan2.2~\cite{wan2025} and LTX-2.5~\cite{ltx}.
    \item \textbf{Training-free transparency representation:} Rendering each layer over black and white backgrounds enables an off-the-shelf RGB video VAE to represent semi-transparent RGBA layers and recover exact alpha analytically without modification.
    \item \textbf{Data and compute efficiency:} Trained on only 19.3K public Crello designs, \method{} achieves the lowest RGB L1 on Crello, up to \gain{{\boldmath$52.6\%$}} below the iterative LayerD, and matches or exceeds the IoU@5 of baselines trained on large-scale layered data, while running \gain{{\boldmath$4.2$--$7.8\times$}} faster than Qwen-Image-Layered~\cite{qwen_layered} with $3.6\times$ fewer parameters in the Wan2.2 variant.
    \item \textbf{Strong zero-shot generalization:} \method{} achieves the best zero-shot IoU@0 on a test set built from public LICA~\cite{hirsch2026lica} designs ($0.755$, \gain{{\boldmath$+15.1$}} points over the best one-pass baseline and \gain{{\boldmath$+5.5$}} over the iterative LayerD) and on PrismLayersPro~\cite{chen2025prismlayers} ($0.742$, \gain{{\boldmath$+4.7$}} points over the best baseline), as shown in \cref{fig:lica_examples}.
\end{itemize}

\section{Related Work}
\label{sec:related_work}

\noindent\textbf{Image layer decomposition.}
Early methods decompose an image into two layers, a foreground and a completed background, typically guided by a mask or text prompt~\cite{layerdecomp,layeringdiff,diffdecompose,outpaint,reflayer,cycle,omnialpha}, which limits them to a fixed number of layers.
Iterative methods instead peel off one layer at a time. LayerD~\cite{layerd} pairs a matting network with an inpainter, OmniPSD~\cite{omnipsd} trains extraction and inpainting LoRAs on an image-editing model, and Accordion~\cite{accordian} uses a vision-language agent that calls off-the-shelf segmentation and inpainting tools. Each step builds on the previous one, so errors accumulate and the number of runs grows with the number of layers.

One-pass methods predict all layers jointly. Many rely on explicit
layer-level guidance. CLD~\cite{cld} and RevealLayer~\cite{reveallayer}
use bounding boxes, MRT~\cite{mrt} handles up to 32 boxed layers,
PixelART~\cite{pixelart} operates in pixel space using boxes from a
built-in detector, and Ming-Image-0.1-Design-Layer~\cite{ming2026designlayer}
follows a text-based layer plan. In these cases, the layer structure comes from external output. 

In contrast, Qwen-Image-Layered~\cite{qwen_layered}, like ours, takes only the image and the number of layers $K$, adapting Qwen-Image-Edit with a layer-specific DiT, 3D RoPE for layer positions, and an RGBA VAE. LiWi~\cite{he2026liwi} extends it to real photographs with a shadow layer, Stable-Layers~\cite{stablelayers} refines it with VLM-judged reinforcement learning, and its successor~\cite{qwenlayered15} decomposes with per-layer text. All these one-pass methods build on 12--20B-parameter denoisers~\cite{cld,reveallayer,mrt,qwen_layered,stablelayers,he2026liwi,qwenlayered15} or large private datasets~\cite{mrt,pixelart,qwen_layered,qwenlayered15}.
\begin{table}[t]
\centering
\caption{\textbf{Summarizing the properties of state-of-the-art image layer decomposition methods.}
\emph{Input}: what is needed besides the image and $K$. \emph{Runs}: model runs to obtain $K$ layers. \emph{No RGBA VAE}: reuses the pretrained VAE (--: no VAE). \emph{Size}: parameters of the denoiser and VAE, excluding the text encoder. \emph{Data}: training samples (\nr: not reported). $\hookrightarrow$: fine-tuned from Qwen-Layered.}
\label{tab:properties}
\scriptsize
\definecolor{grpTwo}{HTML}{F3EEF8}%
\definecolor{grpIter}{HTML}{FDF1E6}%
\definecolor{grpGuid}{HTML}{EAF4F4}%
\definecolor{grpImg}{HTML}{FCEFF2}%
\definecolor{grpOurs}{HTML}{E6F2E3}%
\setlength{\tabcolsep}{2.6pt}
\renewcommand{\arraystretch}{0.95}
\begin{tabular}{@{\hspace{3pt}}l l c c c r r@{\hspace{3pt}}}
\toprule
Method & Input & Runs & \makecell{No RGBA\\VAE} & \makecell{Video\\prior} & Size & Data \\
\midrule
\rowcolor{grpTwo}\multicolumn{7}{@{\hspace{3pt}}l}{\textit{Two-layer}} \\
\rowcolor{grpTwo}LayerDecomp~\cite{layerdecomp}        & Mask          & $K{-}1$ & \xmark & \xmark & 5B      & \nr \\
\rowcolor{grpTwo}LayeringDiff~\cite{layeringdiff}      & Text          & $K{-}1$ & \cmark & \xmark & \nr     & 20K \\
\rowcolor{grpTwo}DiffDecompose~\cite{diffdecompose}    & Text, blend   & $K{-}1$ & \cmark & \xmark & 12.0B   & ${\le}$60K \\
\rowcolor{grpTwo}Outpaint-Remove~\cite{outpaint}       & Mask          & $K{-}1$ & \xmark & \xmark & 12.0B   & 100K \\
\rowcolor{grpTwo}RefLayer~\cite{reflayer}              & Mask/text     & $K{-}1$ & \cmark & \xmark & \nr     & 1.1M \\
\rowcolor{grpTwo}Cycle-Consistent~\cite{cycle}         & Mask, text    & $K{-}1$ & \cmark & \xmark & 12.0B   & 10K \\
\rowcolor{grpTwo}OmniAlpha~\cite{omnialpha}            & None          & $K{-}1$ & \xmark & \xmark & 20.6B   & 12K \\
\rowcolor{grpIter}\multicolumn{7}{@{\hspace{3pt}}l}{\textit{Iterative peeling / agentic}} \\
\rowcolor{grpIter}Accordion~\cite{accordian}            & None          & $K{-}1$ & \cmark & \xmark & \nr     & 39K \\
\rowcolor{grpIter}LayerD~\cite{layerd}                  & None          & $K{-}1$ & \cmark & \xmark & 0.27B   & 19.5K \\
\rowcolor{grpIter}OmniPSD~\cite{omnipsd}                & None          & $K{-}1$ & \xmark & \xmark & 12.0B   & 200K \\
\rowcolor{grpGuid}\multicolumn{7}{@{\hspace{3pt}}l}{\textit{One-pass, guided}} \\
\rowcolor{grpGuid}CLD~\cite{cld}                        & Boxes         & 1 & \xmark & \xmark & 12.0B   & 18K \\
\rowcolor{grpGuid}RevealLayer~\cite{reveallayer}        & Boxes         & 1 & \xmark & \xmark & 12.0B   & 100K \\
\rowcolor{grpGuid}MRT~\cite{mrt}                        & Boxes, order  & 1 & \cmark & \xmark & 20.6B   & 10M+ \\
\rowcolor{grpGuid}PixelART~\cite{pixelart}              & Boxes, order  & 1 & --     & \xmark & 1.05B   & 4M \\
\rowcolor{grpGuid}Ming~\cite{ming2026designlayer}       & Layer plan    & 1 & \xmark & \xmark & 6.3B    & \nr \\
\rowcolor{grpGuid}Qwen-Layered 1.5~\cite{qwenlayered15} & Layer text    & 1 & \xmark & \xmark & 20.6B   & \nr \\
\rowcolor{grpImg}\multicolumn{7}{@{\hspace{3pt}}l}{\textit{One-pass, image only}} \\
\rowcolor{grpImg}\qwen{}~\cite{qwen_layered}      & None          & 1 & \xmark & \xmark & 20.6B   & \nr \\
\rowcolor{grpImg}\hspace{3pt}$\hookrightarrow$\,LiWi~\cite{he2026liwi} & None & 1 & \xmark & \xmark & 20.6B & 102K \\
\rowcolor{grpImg}\hspace{3pt}$\hookrightarrow$\,Stable-Layers~\cite{stablelayers} & None & 1 & \xmark & \xmark & 20.6B & \nr \\
\rowcolor{grpOurs}\multicolumn{7}{@{\hspace{3pt}}l}{\textbf{\method{} (ours)}} \\
\rowcolor{grpOurs}\hspace{3pt}\textbf{\wan{}}           & None          & 1 & \cmark & \cmark & 5.7B    & 19.3K \\
\rowcolor{grpOurs}\hspace{3pt}\textbf{\ltx{}}           & None          & 1 & \cmark & \cmark & 21.7B   & 19.3K \\
\bottomrule
\end{tabular}
 \vspace{-1.0em}
\end{table}

\noindent \textbf{Video layer decomposition.}
Video layer decomposition splits an input video into layers, such as objects, foreground, and background, from early work like Omnimatte~\cite{lu2021omnimatte} to recent methods built on video diffusion models~\cite{generative_omnimatte, omnimatte_zero,easyomnimatte,dbl,layerflow,univid}. However, they all take a video as input and typically rely on motion cues or per-object masks to separate layers. Unlike these, we leverage video diffusion to decompose a single image, not a video, into a variable number of layers.

\noindent \textbf{Leveraging video diffusion models.}
Video diffusion models are increasingly used beyond video generation for their strong visual priors, including zero-shot image tasks such as segmentation and detection~\cite{veo3}, image editing posed as image-to-video generation~\cite{framepainter,frame2frame,realgeneral,unireal}, novel view synthesis~\cite{vivid,viewcrafter,framecrafter}, and rendering~\cite{diffusion_render,unirelight,svim}. Closest to our work, PLACID~\cite{placid} composes multiple objects into an image by generating a clip in which they move into place. We address the inverse problem of \textit{decomposing} a single image into its layers.

\section{Approach}
\subsection{Preliminaries} \label{sec:prelim}
\noindent\textbf{RGBA layers and alpha compositing.} \label{sec:alpha_compositing}
An RGB image $I \in [0,1]^{H \times W \times 3}$ is a raster image, in which
all visual content is composed into a single 2D canvas. A layered
representation~\cite{compositing, images_as_layers} instead decomposes an image into
multiple RGBA layers ordered by depth. If some objects are occluded or partially visible in the RGB image, the layers represent them fully, including the regions hidden by the layers in front of them. We represent an image with $K$ RGBA layers $\{L_k\}_{k=1}^{K}$, where each layer $L_k = (C_k, \alpha_k)$ has a color image
$C_k \in [0,1]^{H \times W \times 3}$ and an alpha channel $\alpha_k \in [0,1]^{H \times W}$ that gives the opacity of each pixel, from fully transparent ($\alpha_k = 0$) to fully opaque ($\alpha_k = 1$)~\cite{compositing}. The layers are ordered from \textit{back to front}: $L_1$ is a fully opaque background while $L_K$ is the frontmost layer. A layer can only occlude the layers behind it. That is, $L_2$ can occlude only $L_1$ while $L_3$ can occlude both $L_2$ and $L_1$.

We define $I_k$ as the composite of the first $k$ layers: the current layer $C_k$, weighted by $\alpha_k$, over the composite of the layers behind it, $I_{k-1}$, weighted by $1-\alpha_k$:
\begin{equation}
  I_1 = C_1, \quad
  I_k = \alpha_k C_k + (1 - \alpha_k) I_{k-1}, \quad
  I = I_K ,
  \label{eq:composite}
\end{equation}
where all operations are per-pixel.
Therefore, the order of the layers matters: swapping two overlapping layers changes which one is visible.

Layer decomposition reverses this compositing: given only $I$, we recover $K$ layers. The problem is ill-posed for two reasons. \textit{(i)}~Each pixel provides three RGB values but maps to $4K$ unknowns (RGBA for each of $K$ layers). \textit{(ii)}~Content hidden behind overlapping objects is absent from $I$ and must be inferred. Solving this requires a strong prior on how scenes are composed, which motivates our use of image-to-video generative models.

\noindent\textbf{Video diffusion models.} \label{sec:video_diff}
Video diffusion models~\cite{wan2025,ltx} generate a sequence of frames jointly by extending diffusion to the temporal axis. We briefly review their components.

\noindent\textbf{Spatio-temporal VAE.} A 3D VAE compresses a video into a latent in both space and time, and a decoder maps the latent back to pixels. The first frame is encoded into its own latent, and every subsequent group of $r$ frames, where $r$ is the temporal compression factor, into a single latent. A clip of $1 + rT$ frames thus becomes $1 + T$ latents.

\noindent\textbf{Diffusion transformer (DiT)~\cite{dit}.} The DiT splits the latent into patch tokens and conditions on text through cross-attention. Two components model the temporal axis: \textit{(i)}~spatio-temporal self-attention over the tokens of all frames, so every token can attend to every region of every frame, and \textit{(ii)}~3D rotary position embeddings (RoPE)~\cite{rope}, which assign each token a position in space and time.

\noindent\textbf{Flow matching~\cite{flow_matching,rectified_flow}.} Given a clean latent $\mathbf{z}_0$ and Gaussian noise $\boldsymbol{\epsilon} \sim \mathcal{N}(\mathbf{0}, \mathbf{I})$, a noisy latent is $\mathbf{z}_\sigma = (1 - \sigma)\,\mathbf{z}_0 + \sigma\,\boldsymbol{\epsilon}$, where $\sigma \in [0, 1]$ controls the noise level (clean data at $\sigma = 0$, pure noise at $\sigma = 1$). Let $\mathbf{y}$ denote the text prompt and $\mathbf{c}$ an optional image condition.
The network $v_\theta$ is trained to predict the velocity $\boldsymbol{\epsilon} - \mathbf{z}_0$:
\begin{equation}
  \mathcal{L} = \mathbb{E}_{\mathbf{z}_0, \boldsymbol{\epsilon}, \sigma}
  \Big[ \big\| v_\theta(\mathbf{z}_\sigma, \sigma, \mathbf{c}, \mathbf{y})
  - (\boldsymbol{\epsilon} - \mathbf{z}_0) \big\|_2^2 \Big].
  \label{eq:fm}
\end{equation}
At inference, sampling starts from pure noise and moves the latent along the predicted velocity until $\sigma = 0$ in a fixed number of steps, and the VAE decodes the final latent. %

\subsection{Layers as Frames: Repurposing I2V Priors} \label{sec:repurpose}

\begin{table}[t]
\centering
\caption{\textbf{How \method{} reuses each I2V component.}}
\label{tab:reuse}
\scriptsize
\definecolor{ruVid}{HTML}{2E5A9C}\definecolor{ruLay}{HTML}{2E7D32}
\setlength{\tabcolsep}{3pt}
\renewcommand{\arraystretch}{1.15}
\begin{tabular}{@{}lcl@{}}
\toprule
\textcolor{ruVid}{\textbf{Video model}} & & \textcolor{ruLay}{\textbf{Layer decomposition}} \\
\midrule
Frozen 3D VAE              & \textcolor{black!45}{$\rightarrow$} & encodes each layer as one latent \\
Frame index in 3D RoPE     & \textcolor{black!45}{$\rightarrow$} & layer index (depth order) \\
Spatio-temporal attention  & \textcolor{black!45}{$\rightarrow$} & layers attend to each other \\
First-frame conditioning   & \textcolor{black!45}{$\rightarrow$} & conditions on the composite \\
Variable clip length       & \textcolor{black!45}{$\rightarrow$} & variable number of layers $K$ \\
\bottomrule
\end{tabular}
\vspace{-1.0em}
\end{table}

\begin{figure}[t]
  \centering
  \includegraphics[width=0.8\linewidth]{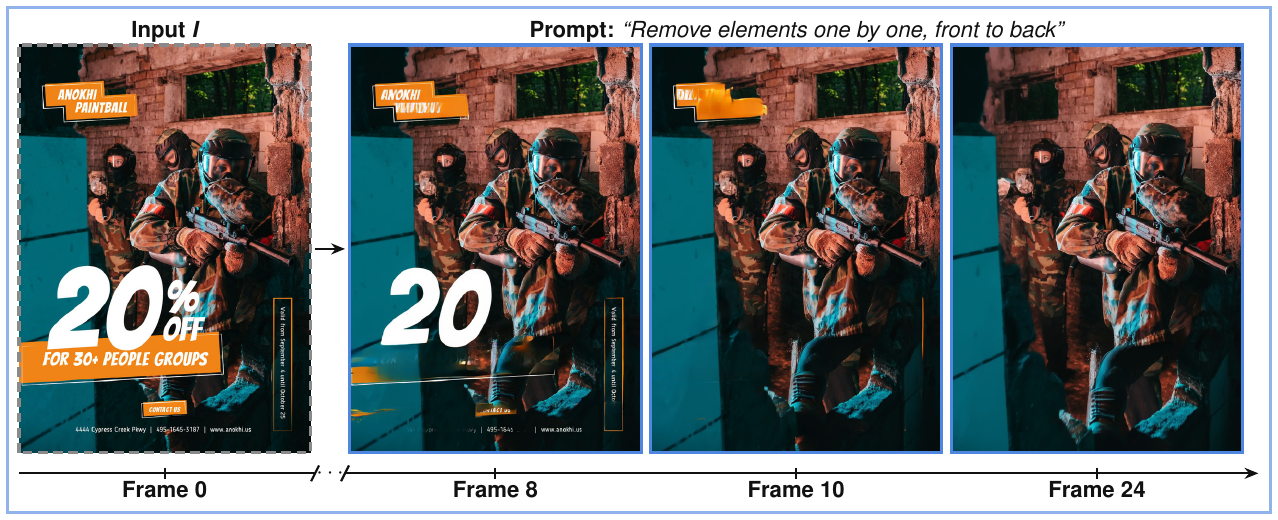}

\caption{\textbf{Probing pretrained video generation capabilities}. Without task-specific fine-tuning, the pretrained LTX-2.5 model is prompted to remove its elements sequentially from front to back. Notice how the generated frames show progressive removal of overlaid content such as the text, and plausible completion of the revealed background with \textbf{no explicit task-specific training}. This observation motivates our choice to leverage pretrained I2V models as a foundational element of \method{}.} 
\label{fig:zeroshot_kf}
\vspace{-1.2em}
\end{figure}

We repurpose a pretrained image-to-video model for layer decomposition by conditioning it on the composite image and treating the layers as video frames. As summarized in \cref{tab:reuse}, we reuse the components of a pretrained model as is, 
preserving the model's learned video priors for occlusion reasoning and hidden content completion (\cref{fig:zeroshot_kf}). Since the model stays unchanged, we instead adapt how the layers are represented in its input. This raises two challenges, a)~\textbf{representing a layered image as a clip} and b)~\textbf{representing transparency with an RGB-only VAE}.

\noindent \textbf{a) Representing a layered image as a clip.}  Given an RGB image $I$ and the number of layers $K$, we predict its $K$ RGBA layers. The clip starts with $I$ as the conditioning frame, followed by the layers in front-to-back order, $L_K, L_{K-1}, \dots, L_1$, where $L_1$ is the opaque background. During training, the clip is built from the ground-truth layers. At inference, the layer latents start from noise and are denoised by the model, conditioned on $I$.

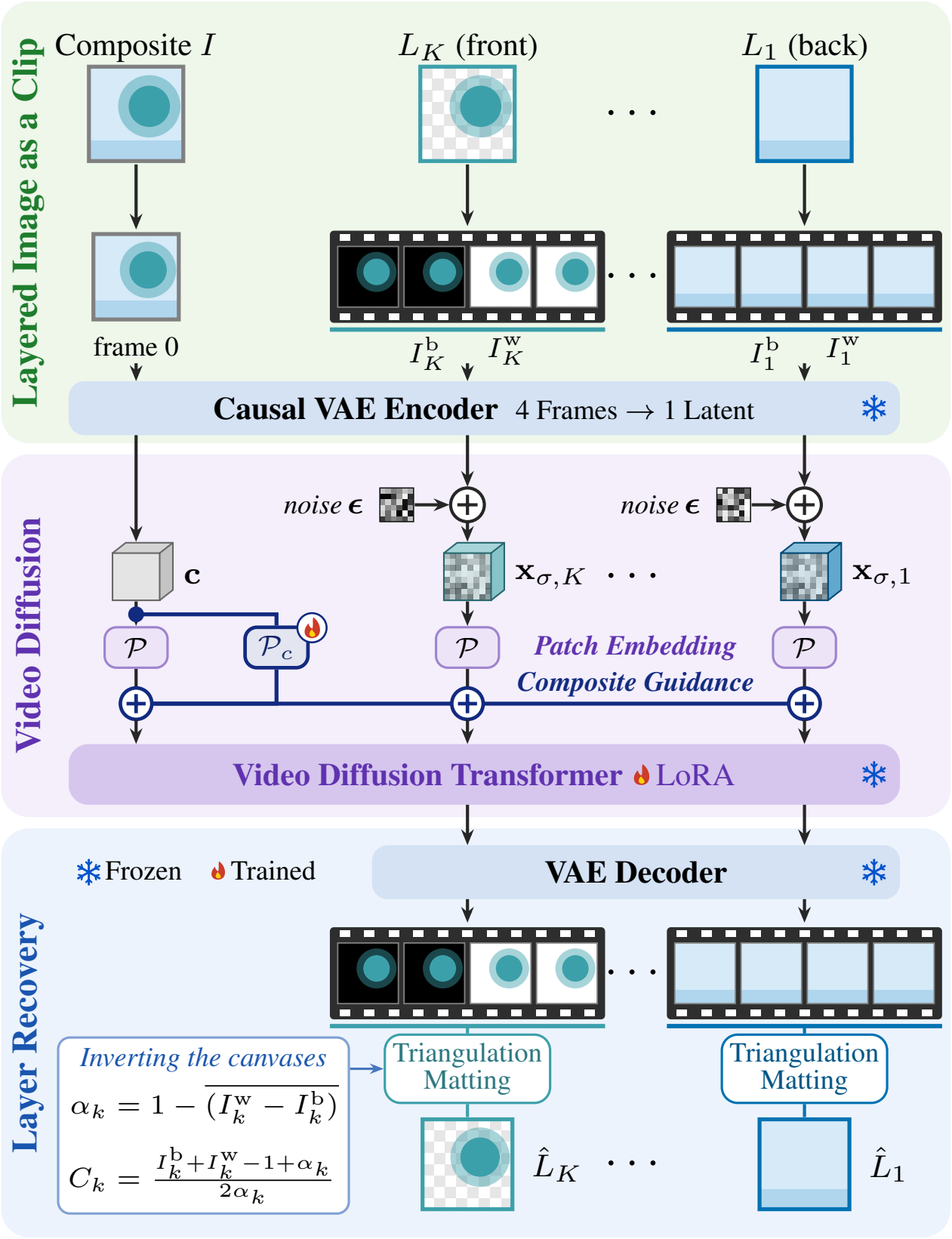
\begin{figure}[t]
\centering
{%
\definecolor{vaSky}{RGB}{214,234,248}\definecolor{vaGnd}{RGB}{176,214,238}
\newcommand{\vaBg}{\fill[vaSky] (0,0) rectangle (1,1);
  \fill[vaGnd] (0,0) rectangle (1,0.22);}
\newcommand{\vaRec}{\fill[vaB,rounded corners=0.6pt] (0.14,0.26) rectangle (0.58,0.70);}
\definecolor{vaRed}{RGB}{60,160,170}
\newcommand{\vaBolt}{\fill[vaRed,opacity=0.45,even odd rule] (0.64,0.58) circle (0.33) (0.64,0.58) circle (0.22);
  \fill[vaRed] (0.64,0.58) circle (0.22);}
\newcommand{\vaChk}{\fill[white] (0,0) rectangle (1,1);
  \foreach \i in {0,...,7}{\foreach \j in {0,...,7}{
    \pgfmathtruncatemacro{\cp}{mod(\i+\j,2)}\ifnum\cp=1
      \fill[gray!20] ({\i/8},{\j/8}) rectangle ({(\i+1)/8},{(\j+1)/8});\fi}}}
\newcommand{\vaArt}[1]{\ifcase#1\or\vaBg\or\vaRec\or\vaBolt\or\vaBg\vaRec\vaBolt\or\vaBg\vaBolt\fi}
\newcommand{\vaCard}[5]{\begin{scope}[shift={(#1,#2)},scale=#3]
  \if#4w\fill[white](0,0)rectangle(1,1);\fi
  \if#4k\fill[black](0,0)rectangle(1,1);\fi
  \if#4c\vaChk\fi
  \vaArt{#5}\draw[black!50,line width=0.35pt] (0,0) rectangle (1,1);\end{scope}}
\newcommand{\vaLat}[4]{\begin{scope}[shift={(#1-0.21,#2-0.21)},scale=0.42]
  \fill[#3!28] (0,0) rectangle (1,1);
  \ifnum#4=1 \pgfmathsetseed{11}\foreach \i in {0,...,7}{\foreach \j in {0,...,7}{
     \pgfmathtruncatemacro{\gv}{100*rnd}\fill[black!\gv,opacity=0.55] ({\i/8},{\j/8}) rectangle ++(0.125,0.125);}}\fi
  \fill[#3!45] (0,1) -- (0.28,1.22) -- (1.28,1.22) -- (1,1) -- cycle;
  \fill[#3!62] (1,0) -- (1.28,0.22) -- (1.28,1.22) -- (1,1) -- cycle;
  \draw[#3!65!black,line width=0.4pt] (0,0) rectangle (1,1) (0,1) -- (0.28,1.22) -- (1.28,1.22) -- (1.28,0.22) -- (1,0) (1,1) -- (1.28,1.22);
  \end{scope}}
\newcommand{\vaSnowIcon}{\tikz[baseline=-0.6ex,sharp corners]{\foreach \a in {30,90,...,330}{\draw[vaFrz,line width=0.55pt,line cap=round] (0,0) -- (\a:0.11); \draw[vaFrz,line width=0.45pt,line cap=round] (\a:0.065) -- ++(\a+45:0.035) (\a:0.065) -- ++(\a-45:0.035);}}}
\newcommand{\vaSnow}[2]{\node[inner sep=0pt] at (#1,#2) {\vaSnowIcon};}
\definecolor{vaFire}{RGB}{204,60,40}
\newcommand{\vaLoraIcon}{\tikz[baseline=0ex,x=0.55em,y=0.55em,sharp corners]{
  \fill[vaFire] (0,0) .. controls (-0.5,0) and (-0.55,0.5) .. (-0.2,0.85) .. controls (-0.15,0.6) and (0,0.55) .. (0.02,0.55)
    .. controls (0.1,0.8) and (0,1.0) .. (0.08,1.2) .. controls (0.5,0.9) and (0.55,0.35) .. (0.35,0.14) .. controls (0.25,0.03) and (0.12,0) .. (0,0) -- cycle;
  \fill[yellow!70!orange] (0.02,0.08) .. controls (-0.2,0.1) and (-0.2,0.35) .. (0.0,0.5) .. controls (0.05,0.38) and (0.22,0.3) .. (0.18,0.15) .. controls (0.14,0.09) and (0.08,0.08) .. (0.02,0.08) -- cycle;}}
\newcommand{\vaPill}{\vaLoraIcon\,LoRA}

\definecolor{vaA}{RGB}{60,160,170}    %
\definecolor{vaB}{RGB}{230,159,0}     %
\definecolor{vaC}{RGB}{0,114,178}    %
\definecolor{vaK}{RGB}{160,160,160}   %
\definecolor{vaInk}{RGB}{0,0,0}
\definecolor{vaMute}{RGB}{20,20,20}
\definecolor{vaFrz}{RGB}{90,120,150}
\definecolor{vaBar}{RGB}{244,244,244}
\definecolor{vaAcc}{RGB}{0,158,115}
\definecolor{gpix}{RGB}{84,110,150}   %
\definecolor{glat}{RGB}{124,96,176}   %
\definecolor{gden}{RGB}{196,86,64}    %

\definecolor{pGreen}{RGB}{238,247,234}  \definecolor{pGreenT}{RGB}{30,125,45}
\definecolor{pPurple}{RGB}{244,239,251} \definecolor{pPurpleT}{RGB}{95,50,175}
\definecolor{pBlue}{RGB}{236,243,252}   \definecolor{pBlueT}{RGB}{25,85,175}
\definecolor{pGray}{RGB}{238,240,243}
\definecolor{mSteel}{RGB}{212,226,244}  \definecolor{mPlum}{RGB}{214,198,238}
\colorlet{vaFrz}{blue!60!cyan!80!black}

\definecolor{cgCol}{RGB}{18,42,128}   %
\resizebox{\linewidth}{!}{%
\begin{tikzpicture}[font=\footnotesize, vaInk,
  ar/.style={-{Stealth[length=4pt,width=3.2pt]},line width=0.8pt,black!85},
  panel/.style={fill=#1,rounded corners=7pt},
  ptitle/.style={font=\small\bfseries,anchor=north west},
  mod/.style={fill=mSteel,rounded corners=4pt},
  pe/.style={fill=mPlum!45,draw=pPurpleT!60,line width=0.6pt,rounded corners=3pt,font=\scriptsize,
             text=black,minimum width=0.56cm,minimum height=0.36cm,inner sep=1pt}]
\def\cA{0}\def\cB{2.95}\def\cC{5.95}      %
\def\t{0.54}\def\g{0.05}                 %
\def\sh{0.41}                            %
\def\xP{-1.2}\def\xQ{7.25}               %
\def\yT{1.5}\def\yA{0.05}\def\yE{-1.12}
\def\yN{-1.98}\def\yL{-2.62}\def\yP{-3.25}\def\yG{-3.75}\def\yD{-4.38}
\def\yV{-5.25}\def\yF{-6.15}\def\yM{-7.0}\def\yO{-7.85}
\newcommand{\vaStrip}[4]{%
  \fill[black!82,rounded corners=1pt] (#1-2*\t-1.5*\g-0.07,#2-\sh) rectangle (#1+2*\t+1.5*\g+0.07,#2+\sh);
  \foreach \h in {0,...,10}{
    \fill[white] ({#1-2*\t-1.5*\g+0.02+\h*0.218},#2+\sh-0.085) rectangle ++(0.09,0.055);
    \fill[white] ({#1-2*\t-1.5*\g+0.02+\h*0.218},#2-\sh+0.03) rectangle ++(0.09,0.055);}
  \foreach \j/\b in {0/k,1/k,2/w,3/w}{
    \pgfmathsetmacro{\fx}{#1-2*\t-1.5*\g+\j*(\t+\g)}\pgfmathsetmacro{\fy}{#2-\t/2}%
    \vaCard{\fx}{\fy}{\t}{\b}{#3}}
  \draw[#4,line width=1.1pt] (#1-2*\t-1.5*\g-0.07,#2-\sh-0.06) -- (#1+2*\t+1.5*\g+0.07,#2-\sh-0.06);}
\fill[panel=pGreen]  (\xP,2.5)   rectangle (\xQ,-1.43);
\fill[panel=pPurple] (\xP,-1.53) rectangle (\xQ,-4.76);
\fill[panel=pBlue]   (\xP,-4.86) rectangle (\xQ,-8.5);
\node[font=\small\bfseries,text=pGreenT,rotate=90]  at (\xP+0.24,0.53)   {Layered Image as a Clip};
\node[font=\small\bfseries,text=pPurpleT,rotate=90] at (\xP+0.24,-3.14)  {Video Diffusion};
\node[font=\small\bfseries,text=pBlueT,rotate=90]   at (\xP+0.24,-6.68)  {Layer Recovery};
\node[anchor=west,font=\scriptsize] at (\xP+0.55,\yV)
  {\vaSnowIcon\,Frozen\quad\vaLoraIcon\,Trained};
\vaCard{\cA-0.42}{\yT-0.42}{0.84}{n}{5}\draw[vaK!80!black,line width=1pt] (\cA-0.42,\yT-0.42) rectangle ++(0.84,0.84);
\vaCard{\cB-0.42}{\yT-0.42}{0.84}{c}{3}\draw[vaA,line width=1pt] (\cB-0.42,\yT-0.42) rectangle ++(0.84,0.84);
\vaCard{\cC-0.42}{\yT-0.42}{0.84}{n}{1}\draw[vaC,line width=1pt] (\cC-0.42,\yT-0.42) rectangle ++(0.84,0.84);
\node[anchor=base] at (\cA,\yT+0.52) {Composite $I$};
\node[anchor=base] at (\cB,\yT+0.52) {$L_K$ (front)};
\node[anchor=base] at (\cC,\yT+0.52) {$L_1$ (back)};
\vaCard{\cA-0.38}{\yA-0.38}{0.76}{n}{5}\draw[vaK!80!black,line width=1pt] (\cA-0.38,\yA-0.38) rectangle ++(0.76,0.76);
\node[font=\scriptsize,anchor=north,inner sep=1pt] at (\cA,\yA-\sh-0.08) {frame 0};
\vaStrip{\cB}{\yA}{3}{vaA}
\vaStrip{\cC}{\yA}{1}{vaC}
\foreach \x/\n in {\cB/K,\cC/1}{
  \node[font=\scriptsize,anchor=north,inner sep=1pt] at (\x-\t/2-\g-0.03,\yA-\sh-0.08) {$I^{\mathrm{b}}_{\n}$};
  \node[font=\scriptsize,anchor=north,inner sep=1pt] at (\x+\t/2+\g+0.03,\yA-\sh-0.08) {$I^{\mathrm{w}}_{\n}$};}
\draw[ar] (\cA,\yT-0.45) -- (\cA,\yA+0.42);
\foreach \x in {\cB,\cC}{\draw[ar] (\x,\yT-0.45) -- (\x,{\yA+\sh+0.04});}
\fill[mod] (\cA-0.6,\yE-0.24) rectangle (\cC+0.85,\yE+0.24);
\node at ({(\cA+\cC)/2+0.12},\yE) {\textbf{Causal VAE Encoder}\;\;{\scriptsize 4 Frames $\to$ 1 Latent}};
\vaSnow{\cC+0.62}{\yE}
\draw[ar] (\cA,\yA-\sh-0.36) -- (\cA,\yE+0.24);
\foreach \x in {\cB,\cC}{\draw[ar] (\x,{\yA-\sh-0.36}) -- (\x,\yE+0.24);}
\draw[ar] (\cA,\yE-0.24) -- (\cA,\yL+0.31);
\vaLat{\cA}{\yL}{vaK}{0}\node[anchor=west] at (\cA+0.3,\yL) {$\mathbf{c}$};
\foreach \x/\cc/\n/\sd in {\cB/vaA/K/27,\cC/vaC/1/17}{
  \draw[ar] (\x,\yE-0.24) -- (\x,\yN+0.16);
  \draw[black!85,line width=0.8pt,fill=white] (\x,\yN) circle (0.15);
  \draw[black!85,line width=0.8pt] (\x-0.09,\yN) -- ++(0.18,0) (\x,\yN-0.09) -- ++(0,0.18);
  \begin{scope}[shift={(\x-0.78,\yN-0.15)},scale=0.3]
    \pgfmathsetseed{\sd}\foreach \i in {0,...,5}{\foreach \j in {0,...,5}{
      \pgfmathtruncatemacro{\gv}{100*rnd}\fill[black!\gv] ({\i/6},{\j/6}) rectangle ++(0.1667,0.1667);}}
    \draw[vaMute,line width=0.3pt] (0,0) rectangle (1,1);
  \end{scope}
  \draw[ar] (\x-0.47,\yN) -- (\x-0.16,\yN);
  \node[anchor=east] at (\x-0.8,\yN) {{\scriptsize\itshape noise}\,$\boldsymbol{\epsilon}$};
  \draw[ar] (\x,\yN-0.15) -- (\x,\yL+0.31);
  \vaLat{\x}{\yL}{\cc}{1}\node[anchor=west] at (\x+0.3,\yL) {$\mathbf{x}_{\sigma,\n}$};}
\foreach \x [count=\i] in {\cA,\cB,\cC}{
  \node[pe] (pe\i) at (\x,\yP) {$\mathcal{P}$};
  \draw[ar] (\x,\yL-0.22) -- (pe\i.north);
  \draw[black!85,line width=0.8pt] (pe\i.south) -- (\x,\yG+0.14);
  \draw[cgCol,line width=0.9pt,fill=white] (\x,\yG) circle (0.14);
  \draw[cgCol,line width=0.9pt] (\x-0.085,\yG) -- ++(0.17,0) (\x,\yG-0.085) -- ++(0,0.17);
  \draw[ar] (\x,\yG-0.14) -- (\x,\yD+0.27);}
\node[fill=cgCol!12,draw=cgCol,line width=0.9pt,rounded corners=3pt,font=\scriptsize,text=cgCol!80!black,
      minimum width=0.56cm,minimum height=0.36cm,inner sep=1pt] (pc) at (1.25,\yP) {$\mathcal{P}_c$};
\fill[white,draw=cgCol,line width=0.5pt] ($(pc.north east)+(0.02,-0.02)$) circle (0.13);
\node[inner sep=0pt] at ($(pc.north east)+(0.02,-0.02)$) {\vaLoraIcon};
\coordinate (tap) at (\cA,{(\yL-0.22+\yP+0.18)/2});
\fill[cgCol] (tap) circle (2pt);
\draw[cgCol,line width=1pt] (tap) -| (pc.north);
\draw[cgCol,line width=1pt] (pc.south) |- (\cA+0.14,\yG);
\draw[cgCol,line width=1pt] (\cA+0.14,\yG) -- (\cB-0.14,\yG) (\cB+0.14,\yG) -- (\cC-0.14,\yG);
\node[font=\scriptsize\bfseries\itshape,text=cgCol,anchor=south,inner sep=1pt] at ({(\cB+\cC)/2},\yG+0.02) {Composite Guidance};
\fill[fill=mPlum,rounded corners=5pt] (\cA-0.6,\yD-0.27) rectangle (\cC+0.85,\yD+0.27);
\node[text=pPurpleT,align=center] at ({(\cA+\cC)/2+0.12},\yD) {\textbf{Video Diffusion Transformer}\;\vaLoraIcon\,LoRA};
\vaSnow{\cC+0.62}{\yD}
\foreach \x in {\cB,\cC}{\draw[ar] (\x,\yD-0.27) -- (\x,\yV+0.24);}
\fill[mod] (\cB-0.85,\yV-0.24) rectangle (\cC+0.85,\yV+0.24);
\node at ({(\cB+\cC)/2},\yV) {\textbf{VAE Decoder}};
\vaSnow{\cC+0.62}{\yV}
\foreach \x/\a/\cc/\o/\n in {\cB/3/vaA/c/K,\cC/1/vaC/n/1}{
  \draw[ar] (\x,\yV-0.24) -- (\x,{\yF+\sh+0.04});
  \vaStrip{\x}{\yF}{\a}{\cc}
  \node[font=\scriptsize,text=\cc!75!black,fill=white,draw=\cc,line width=0.6pt,rounded corners=4pt,inner sep=2pt,align=center]
    (m\n) at (\x,\yM) {Triangulation\\[-1pt]Matting};
  \draw[\cc,line width=0.8pt] (\x,{\yF-\sh-0.06}) -- (m\n.north);
  \draw[\cc,line width=0.8pt] (m\n.south) -- (\x,\yO+0.42);
  \vaCard{\x-0.4}{\yO-0.4}{0.8}{\o}{\a}\draw[\cc,line width=1pt] (\x-0.4,\yO-0.4) rectangle ++(0.8,0.8);
  \node[anchor=west] at (\x+0.45,\yO) {$\hat L_{\n}$};}
\node[draw=pBlueT!55,line width=0.6pt,fill=white,rounded corners=3pt,inner xsep=2.5pt,inner ysep=2.5pt,align=center,font=\scriptsize]
  (eqs) at (0.6,{(\yM+\yO)/2-0.08})
  {{\itshape\color{pBlueT}Inverting the canvases}\\[2pt]
   $\begin{aligned}\alpha_k &= 1-\overline{(I^{\mathrm{w}}_k-I^{\mathrm{b}}_k)}\\[2pt]
     C_k &= \tfrac{I^{\mathrm{b}}_k+I^{\mathrm{w}}_k-1+\alpha_k}{2\alpha_k}\end{aligned}$};
\draw[-{Stealth[length=3.5pt]},pBlueT!80,line width=0.6pt] (eqs.east |- mK.west) -- (mK.west);

\node[font=\scriptsize\bfseries\itshape,text=pPurpleT] at ({(\cB+\cC)/2},\yP) {Patch Embedding};
\foreach \yy in {\yT,\yA,\yL,\yF,\yO}{\node[font=\large\bfseries] at ({(\cB+\cC)/2},\yy) {$\cdots$};}
\end{tikzpicture}}}
\caption{\textbf{Method Overview.} The composite $I$ is the first frame, and each layer follows as $r$ frames, half over a black canvas ($I^{\mathrm{b}}_k$) and half over a white one ($I^{\mathrm{w}}_k$)(shown for \wan{}). The frozen VAE encodes $I$ into a clean latent $\mathbf{c}$ and each layer into one latent. The DiT, trained only through LoRA and $\mathcal{P}_c$, denoises all layers jointly, with $\mathcal{P}_c(\mathbf{c})$ added to every frame's tokens. Alpha and color are recovered from the two canvases by triangulation matting (\cref{eq:triangulation}).}
\label{fig:method}
 \vspace{-1.2em}
\end{figure}

A key choice is the number of frames to use to represent each layer. A causal VAE compresses the first frame into its own latent and each following group of $r$ frames into one latent (\cref{sec:video_diff}). By allocating $r$ frames to each layer, \textbf{every layer occupies exactly one latent}, so a $K$-layer image becomes a clip of $1 + rK$ frames and $1 + K$ latents. We use $r{=}4$ for \wan{} (\cref{fig:method}) and $r{=}8$ for \ltx{}, matching each VAE's temporal compression. Each layer latent receives its own temporal position in 3D RoPE, so the positional encodings are reused without modification.

\noindent \textbf{b) Representing Transparency with a VAE.}
The video VAE only encodes RGB, however, each layer has an extra alpha channel.
To address this gap,
we encode transparency using ordinary RGB frames by compositing the layers onto
a white and a black canvas. Concretely, let a given layer occupy $r$ frames: we choose to make the
first $r/2$ composited onto a black canvas, and the remaining $r/2$ onto a white canvas, as seen in~\Cref{fig:method}. Replacing $I_{k-1}$ in \cref{eq:composite}, with a solid black or white canvas yields:
\begin{equation}
  I^{\mathrm{b}}_k = \alpha_k C_k, \qquad
  I^{\mathrm{w}}_k = \alpha_k C_k + (1 - \alpha_k).
  \label{eq:bw_composite}
\end{equation}
With this change, the layers are now RGB images and can be encoded by the
pretrained VAE without modification. Subtracting $I^{\mathrm{b}}_k$ from
$I^{\mathrm{w}}_k$ removes the color term and yields $1 - \alpha_k$ in every
color channel. Following triangulation matting~\cite{bluescreen_matting}, we
therefore recover alpha and color as
\begin{equation}
  \alpha_k = 1 - \overline{\big(I^{\mathrm{w}}_k - I^{\mathrm{b}}_k\big)}, \qquad
  C_k = \frac{I^{\mathrm{b}}_k + I^{\mathrm{w}}_k - 1 + \alpha_k}{2\,\alpha_k},
  \label{eq:triangulation}
\end{equation}

where $\overline{(\cdot)}$ denotes the mean over color channels, and $C_k$ averages
the color estimates from the black and the white rendering, for pixels with
$\alpha_k > 0$. Two canvases are essential to separate color from transparency.

With both representation challenges addressed, we introduce two additional training time adaptations: c)~\textbf{stronger conditioning on the composite image} and d)~\textbf{a noise schedule that emphasizes early denoising steps}.

\noindent \textbf{c) Composite Image as Guidance.}
Although the clean composite latent $\mathbf{c}$ occupies the first frame, subsequent layer tokens can access its information only through self-attention. To provide a more direct conditioning signal, we introduce a trainable patch embedding $\mathcal{P}_c$ and add $\mathcal{P}_c(\mathbf{c})$ to the patch tokens of every frame. We initialize $\mathcal{P}_c$ from the pretrained patch embedding $\mathcal{P}$, scaled by $0.1$. This adds only ${\sim}0.6$M parameters.

\noindent \textbf{d) Noise Schedule during Training.}
We fine-tune with the flow-matching objective of \cref{eq:fm}, adding noise and computing the loss only on the layer latents, while the composite latent $\mathbf{c}$ stays clean. Each clip uses one noise level $\sigma$ for all its layer latents, with independent Gaussian noise per latent.

\begin{figure}[t]
  \centering
  \includegraphics[width=0.85\linewidth]{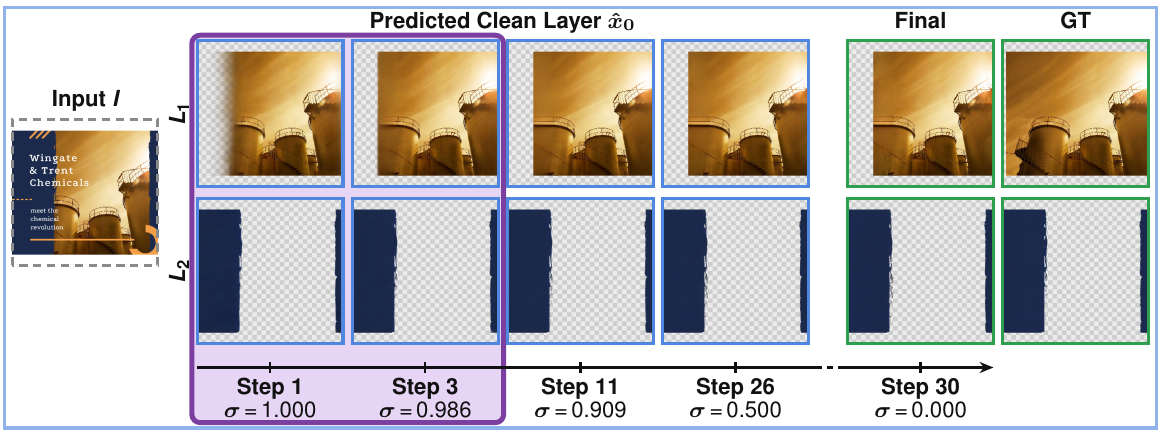}
  \caption{\textbf{Layer structure is assigned early in denoising.}
Predicted clean layers $\hat{x}_0$ of two layers in a design at several steps of denoising.
The \textcolor{earlyPurple}{\textbf{purple box}} highlights the early, high-noise steps ($\sigma \ge 0.986$).
Already at step~1, major elements are assigned to their respective layers. Later steps only refine details such as the blurry left edge of $L_1$. This motivates sampling high noise levels more often during training.}
\label{fig:x0_traj}
 \vspace{-1.0em}
\end{figure}

We observe that the assignment of visual elements to individual layers is largely determined during the earliest, high-noise denoising steps (\cref{fig:x0_traj}), while subsequent steps primarily refine their appearance. This motivates emphasizing high-noise timesteps during training. Concretely, for each training clip, with probability $0.5$ we draw $\sigma \sim \mathcal{U}[0.95, 1]$. Otherwise, we sample $\sigma$ using the pretrained model's shifted timestep schedule, $\sigma = \frac{su}{1+(s-1)u}$, where $u \sim \mathcal{U}[0,1]$ and $s$ is the backbone-specific shift. Concurrent work, PixelART~\cite{pixelart}, similarly emphasizes high-noise timesteps during training.

\noindent\textbf{Layer recovery at inference.}
We denoise all $K$ layer latents jointly with each backbone's default sampler and decode them with the VAE. For each layer, we average the decoded frames of each canvas before applying \cref{eq:triangulation}, dividing by $\max(\alpha_k, 10^{-3})$ for stability. Since decoding can leave alpha slightly above $0$ or below $1$ in fully transparent or opaque regions, we apply a linear stretch $\alpha_k \leftarrow \operatorname{clip}\big((\alpha_k - \tau)/(1 - 2\tau), 0, 1\big)$ with $\tau = 0.1$.

\section{Experiments: Image Layer Decomposition}
\label{sec: experiments}
\providecommand{\cmark}{\ding{51}}
\providecommand{\xmark}{\ding{55}}
\begin{table*}[t]
\centering

\caption{\textbf{Layer decomposition on \crello{}~\cite{crello}, \lica{}~\cite{hirsch2026lica} and \prism{}~\cite{chen2025prismlayers}}. IoU and L1 follow LayerD's protocol at 0 and up to 5 merges; PSNR and SSIM compare the recomposited layers with the input (full protocol in Supplementary). \emph{Size}: denoiser and VAE parameters. \emph{Prop.}: trained on non-public layered data. $^\ast$Fine-tuned from \qwen{} without layer annotations. $^\dagger$Published numbers. Best in \textbf{bold}, second \underline{underlined}.}

\label{tab:main640}
\scriptsize
\renewcommand{\arraystretch}{1.08}
\setlength{\tabcolsep}{2.4pt}
\setlength{\aboverulesep}{0pt}\setlength{\belowrulesep}{0pt}
\newcolumntype{?}{!{\color{black!30}\vrule width 0.5pt}}
\definecolor{hdA}{HTML}{DCEBFA}\definecolor{hdB}{HTML}{E9E3F8}\definecolor{hdC}{HTML}{FBE6D6}   %
\definecolor{grpBg}{HTML}{F3F3F3}
\definecolor{oursGreen}{HTML}{E9F5EC}
\newcommand{\grpv}[1]{\rowcolor{grpBg}\multicolumn{3}{@{}l?}{\textsc{#1}} & \multicolumn{6}{c?}{} & \multicolumn{6}{c?}{} & \multicolumn{6}{c}{}}
\begin{tabular}{@{}l r c ? cccccc ? cccccc ? cccccc@{}}
\toprule
 & & & \multicolumn{6}{>{\columncolor{hdA}}c?}{\rule{0pt}{2.6ex}\textbf{Crello}} & \multicolumn{6}{>{\columncolor{hdB}}c?}{\textbf{LICA} (zero-shot)} & \multicolumn{6}{>{\columncolor{hdC}}c}{\textbf{PrismLayersPro} (zero-shot)} \\
 & & & \multicolumn{2}{c}{IoU $\uparrow$} & \multicolumn{2}{c}{L1 $\downarrow$} & \multicolumn{2}{c?}{Comp. $\uparrow$} & \multicolumn{2}{c}{IoU $\uparrow$} & \multicolumn{2}{c}{L1 $\downarrow$} & \multicolumn{2}{c?}{Comp. $\uparrow$} & \multicolumn{2}{c}{IoU $\uparrow$} & \multicolumn{2}{c}{L1 $\downarrow$} & \multicolumn{2}{c}{Comp. $\uparrow$} \\
\cmidrule(lr){4-5}\cmidrule(lr){6-7}\cmidrule(lr){8-9}\cmidrule(lr){10-11}\cmidrule(lr){12-13}\cmidrule(lr){14-15}\cmidrule(lr){16-17}\cmidrule(lr){18-19}\cmidrule(lr){20-21}
Method & Size & Prop. & @0 & @5 & @0 & @5 & PSNR & SSIM & @0 & @5 & @0 & @5 & PSNR & SSIM & @0 & @5 & @0 & @5 & PSNR & SSIM \\
\midrule
\grpv{Iterative, Crello-trained} \\
LayerD~\cite{layerd} & 0.27B & \xmark & 0.771 & 0.907 & 0.076 & 0.040 & \fst{34.5} & \fst{0.985} & 0.700 & 0.878 & 0.081 & 0.045 & \fst{36.5} & \fst{0.992} & 0.645 & 0.879 & 0.054 & \fst{0.030} & \fst{37.2} & \fst{0.991} \\
\grpv{One pass, zero-shot} \\
Qwen-Layered~\cite{qwen_layered} & 20.6B & \cmark & 0.710 & 0.863 & 0.104 & 0.055 & 27.2 & 0.885 & 0.591 & 0.811 & 0.131 & 0.066 & 27.8 & 0.931 & 0.691 & 0.869 & 0.064 & 0.042 & \snd{29.4} & 0.931 \\
Stable-Layers~\cite{stablelayers} & 20.6B & \xmark$^\ast$ & 0.696 & 0.852 & 0.089 & 0.052 & 23.9 & 0.855 & 0.604 & 0.821 & 0.115 & 0.061 & 25.6 & 0.922 & 0.695 & 0.878 & \snd{0.051} & 0.036 & 27.1 & 0.924 \\
\grpv{One pass, Crello-trained} \\
Qwen-Layered$^\dagger$~\cite{qwen_layered} & 20.6B & \cmark & 0.871 & 0.916 & 0.059 & 0.036 & \na & \na & \na & \na & \na & \na & \na & \na & \na & \na & \na & \na & \na & \na \\
LiWi$^\dagger$~\cite{he2026liwi} & 20.6B & \cmark & \fst{0.882} & \snd{0.931} & 0.051 & 0.032 & \na & \na & \na & \na & \na & \na & \na & \na & \na & \na & \na & \na & \na & \na \\
\rowcolor{oursGreen}
\textbf{Ours (Wan2.2)} & 5.7B & \xmark & 0.850 & 0.927 & \snd{0.041} & \snd{0.028} & \snd{28.7} & \snd{0.911} & \snd{0.742} & \snd{0.884} & \snd{0.070} & \snd{0.037} & \snd{30.2} & \snd{0.960} & \snd{0.729} & \snd{0.901} & \fst{0.048} & 0.033 & 29.2 & 0.935 \\
\rowcolor{oursGreen}
\textbf{Ours (LTX-2.5)} & 21.7B & \xmark & \snd{0.874} & \fst{0.936} & \fst{0.036} & \fst{0.025} & 28.6 & 0.898 & \fst{0.755} & \fst{0.885} & \fst{0.066} & \fst{0.036} & 29.8 & 0.957 & \fst{0.742} & \fst{0.905} & \fst{0.048} & \snd{0.032} & \snd{29.4} & \snd{0.941} \\
\bottomrule
\end{tabular}
 \vspace{-0.5 em}
\end{table*}
\subsection{Implementation Details}
\label{sec: implementation}

\noindent \textbf{I2V Models.}
We evaluate two pretrained image-to-video backbones: \wan{}~\cite{wan2025}, a 5.7B-parameter model whose 3D causal VAE compresses $16{\times}16$ in space and $4{\times}$ in time ($r{=}4$), and \ltx{}~\cite{ltx}, a 21.7B-parameter model with $32{\times}32$ spatial and $8{\times}$ temporal compression ($r{=}8$). 
We train only rank-128 LoRA adapters~\cite{hu2021lora} in the transformer and the composite embedding $\mathcal{P}_c$ with AdamW~\cite{adamw}, keeping the VAE, text encoder, and transformer weights frozen.
For sampling, we use each backbone's default pretrained sampler with 30 steps and no classifier-free guidance. Further details are in the Supplementary.

\noindent \textbf{Training Data.}
 We train on only the ${\sim}$19.3K designs of the public Crello dataset~\cite{crello}. Each design is rendered at $704{\times}1280$, and non-overlapping elements are merged into depth-ordered groups with the LayerD~\cite{layerd} protocol as it is, giving 2 to 8 layers per design. We expand the data with layer-level augmentations (randomly dropping foreground elements or swapping backgrounds between designs of the same canvas size). Designs with $K{\geq}5$ make up only 19.2\% of the data, therefore, we oversample them $2{\times}$.

\noindent\textbf{Benchmarks.}
We evaluate on three benchmarks: (i)~the \crello{} test split, (ii)~\lica{}~\cite{hirsch2026lica}, with $620$ public designs which we render and merge into depth groups using the same pipeline as \crello{} (details in supplementary material), and (iii)~\prism{}~\cite{chen2025prismlayers}, with $997$ synthetic designs. \lica{} and \prism{} serve as zero-shot benchmarks and have $K{\le}8$ layers.

\noindent\textbf{Baselines.}
We compare against the iterative method LayerD~\cite{layerd}, one-pass methods like 
\qwen{}~\cite{qwen_layered}, which is trained in three stages on large-scale layered data, Stable-Layers~\cite{stablelayers} and LiWi~\cite{he2026liwi}, both fine-tuned on top of \qwen{}.

\noindent \textbf{Evaluation Metrics.}
Following~\cite{layerd,qwen_layered}, we evaluate layer decomposition using \textbf{alpha soft IoU} and \textbf{RGB L1} between the ground-truth and predicted layers. Since non-overlapping elements can belong to either adjacent layer, the evaluation allows adjacent layers to be merged iteratively. We report results without merging (IoU\texttt{@0}) and with up to five merges (IoU\texttt{@5}), and likewise for L1.
We also report PSNR and SSIM between the input image and the composite of the predicted layers.

\subsection{Main Results}
\label{sec:main_results}
\begin{figure}[t]
    \centering
    \includegraphics[width=0.9\linewidth]{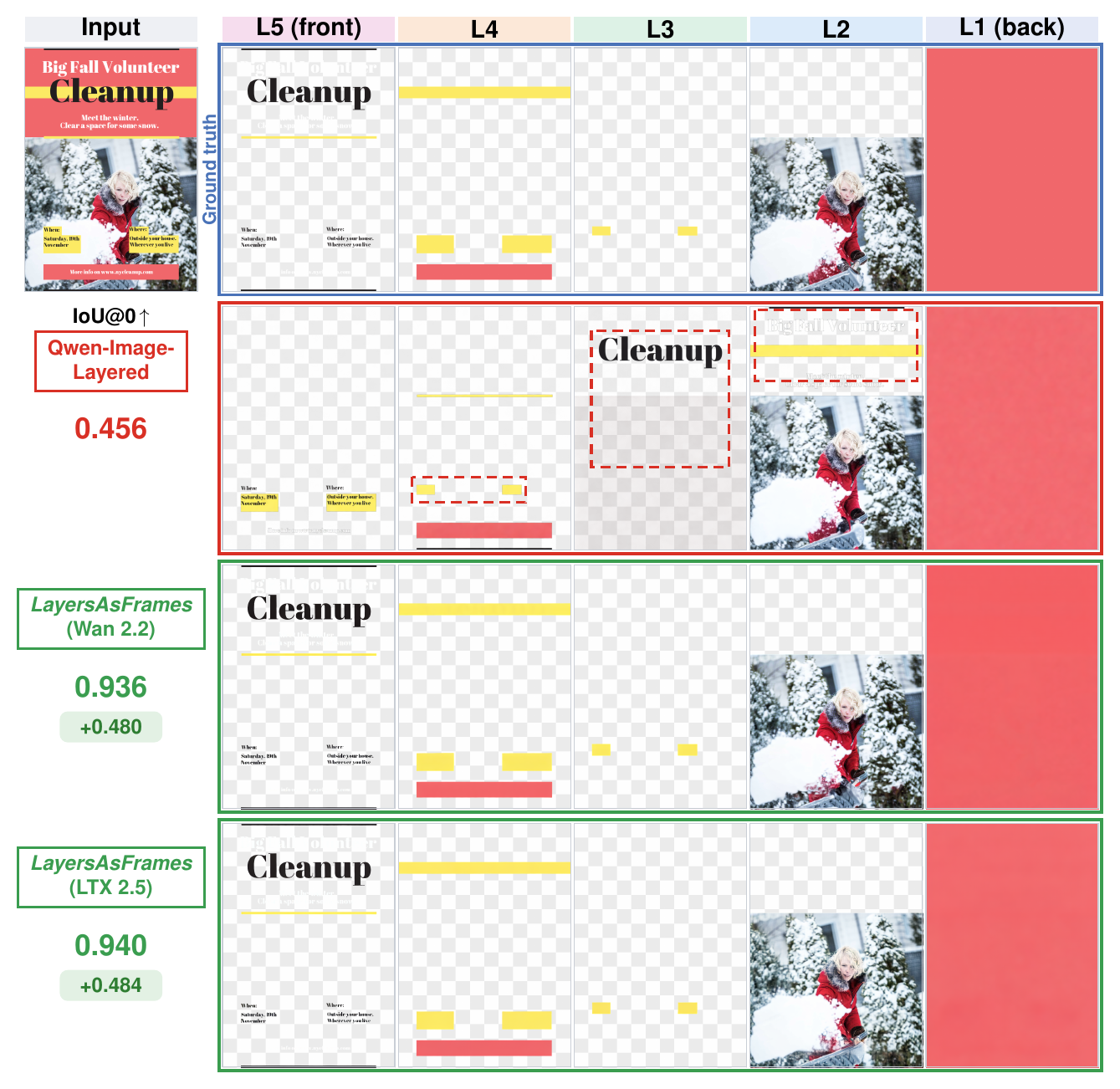}
    \caption{\textbf{Qualitative comparison} on \crello{} ($K$ =5). \qwen{} merges elements, misorders layers, or leaves elements in the background (\textcolor{red}{\textbf{red dashed boxes}}). \method{} stays close to the ground truth with both backbones. IoU\texttt{@0} is shown on the left.} 
 \vspace{-1.3em}
    \label{fig:qual_results_main}
\end{figure}

\noindent\textbf{Comparison on \crello{}.} From \Cref{tab:main640},
compared to iterative LayerD~\cite{layerd}, \method{} improves IoU\texttt{@0} by \gain{$+7.9$} points with \wan{} and \gain{$+10.3$} points with \ltx{}, and lowers RGB L1 by \gain{$46.1\%$} and \gain{$52.6\%$}, respectively. Against \qwen{}$^\dagger$ and LiWi$^\dagger$, both of which are fine-tuned on \crello{} after large-scale layered pretraining\footnote{The \crello{}-fine-tuned \qwen{}$^\dagger$ and LiWi$^\dagger$ have no public weights, so we report their published numbers. The zero-shot benchmarks, unseen during training, have all methods run with public weights under the exact same protocol, further ensuring a fair comparison.}, \wan{} trails by 2.1--3.2 points at IoU\texttt{@0} but exceeds \qwen{}$^\dagger$ at IoU\texttt{@5} (\gain{$+1.1$}). It comes within 0.4 points of LiWi$^\dagger$. \ltx{} is comparable to both at IoU\texttt{@0} (0.874 vs.\ 0.871 and 0.882) and exceeds both at IoU\texttt{@5} (\gain{$+2.0$} and \gain{$+0.5$}).
\textit{On color accuracy}, both variants achieve lower RGB L1 than all baselines.
Overall, fine-tuning a pretrained video model on a small dataset matches or exceeds methods trained on large layered datasets, and a larger backbone of \ltx{} improves results further. Qualitatively, notice how the baselines merge elements or misorder layers, while \method{} stays close to the ground truth, as seen in \cref{fig:qual_results_main}. More visual examples in suppl.

\noindent\textbf{Zero-shot generalization.}
On \lica{} and \prism{}, both unseen during training, both variants outperform all baselines in IoU\texttt{@0}.
\textit{On \lica{}}, \wan{} reaches an IoU\texttt{@0} of \posresult{0.742}, exceeding the strongest one-pass baseline, Stable-Layers, by \gain{$+13.8$} points and the iterative LayerD by \gain{$+4.2$} points. \ltx{} yields a IoU\texttt{@0} of \posresult{0.755}, increasing these margins to \gain{$+15.1$} and \gain{$+5.5$} points. It also achieves the highest IoU\texttt{@5} (\posresult{0.885}).
\textit{On \prism{}}, \wan{} reaches an IoU\texttt{@0} of 0.729, exceeding Stable-Layers by \gain{$+3.4$} points and \ltx{} reaches 0.742, increasing this margin to \gain{$+4.7$} points. \ltx{} also achieves the highest IoU\texttt{@5} of \posresult{0.905}.
\textit{On color accuracy} measured by L1, both variants achieve the lowest RGB L1 on \lica{} and the lowest L1\texttt{@0} on \prism{}.
Overall, scaling from \wan{} to \ltx{} improves IoU\texttt{@0} on both unseen benchmarks (\gain{$+1.3$} points each). Qualitatively, \method{} closely matches the ground truth on \lica{} (\cref{fig:lica_examples}) and generalizes beyond designs to real-world artwork (\cref{fig:artwork}).

\noindent\textbf{Evaluating composite reconstruction.}
LayerD~\cite{layerd} achieves the highest composite PSNR and SSIM by preserving visible input pixels and inpainting only occluded regions. However, high composite fidelity does not guarantee accurate layer decomposition, and LayerD trails \method{} in IoU across all benchmarks. Among one-pass methods, \method{} achieves the best composite reconstruction on all three benchmarks, as shown in ~\cref{tab:main640}. 

\begin{figure}[t]
  \centering
  \includegraphics[width=0.78\linewidth]{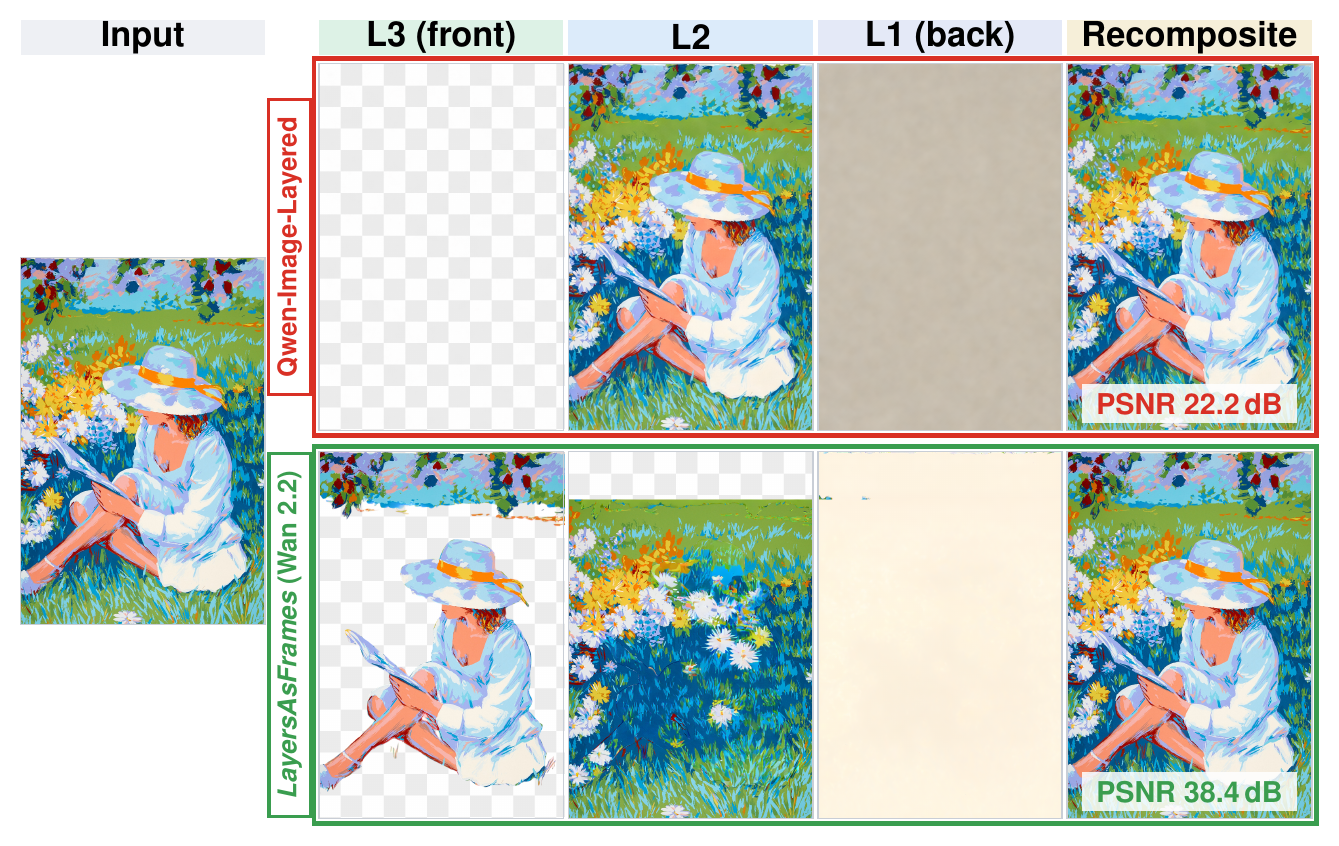}
 \caption{\textbf{Zero-shot decomposition of artwork}\protect\footnotemark{}: \qwen{} renders the whole painting in one layer, while \method{}, trained only on graphic designs, separates the girl, meadow, and background, generalizing to real-world artwork.}
  \label{fig:artwork}
   \vspace{-0.3 em}
\end{figure}
\footnotetext{Source: Google Images.}

\begin{table}[t]
\centering
\caption{\textbf{RGBA reconstruction on AIM-500}~\cite{aim} ($1024^2$). Frozen video VAEs with our dual-canvas encoding (and alpha stretch $\tau$) match image VAEs retrained for alpha. $f$/$t$/$c$: spatial/temporal downsampling and channels. $^\dagger$Published numbers.}
\label{tab:vae}
\scriptsize
\definecolor{vaeGrp}{HTML}{F3F3F3}\definecolor{vaeOurs}{HTML}{E9F5EC}\definecolor{vaeHdr}{HTML}{E4E9F5}
\setlength{\tabcolsep}{3.2pt}
\setlength{\aboverulesep}{0pt}\setlength{\belowrulesep}{0pt}
\renewcommand{\arraystretch}{1.05}
\begin{tabular}{l c ccccc}
\toprule
\rowcolor{vaeHdr} & & \multicolumn{4}{c}{RGB} & $\alpha$ \\
\rowcolor{vaeHdr}Method & Latent & PSNR$\uparrow$ & SSIM$\uparrow$ & rFID$\downarrow$ & LPIPS$\downarrow$ & MAE$\downarrow$ \\
\midrule
\rowcolor{vaeGrp}\multicolumn{7}{l}{\textit{Image VAEs, retrained for alpha}} \\
AlphaVAE-FLUX$^\dagger$~\cite{alphavae} & f8c16 & 36.94 & .9737 & 11.79 & .0283 & .0057 \\
Qwen RGBA-VAE~\cite{qwen_layered}         & f8c16     & \underline{38.62} & \textbf{.9802} & 5.31 & \underline{.0123} & .0047 \\
\rowcolor{vaeGrp}\multicolumn{7}{l}{\textit{Video VAEs, frozen (ours, dual canvas)}} \\
\rowcolor{vaeOurs}LTX-2.5~\cite{ltx} & f32t8c128 & 37.84 & .9695 & \underline{4.38} & .0179 & \underline{.0042} \\
\rowcolor{vaeOurs}Wan2.2~\cite{wan2025}  & f16t4c48  & \textbf{39.90} & \underline{.9799} & \textbf{3.09} & \textbf{.0109} & \textbf{.0033} \\
\bottomrule
\end{tabular}
 \vspace{-1.0em}
\end{table}

\subsection{RGBA with a Frozen Video VAE}
\label{sec:vae}
To verify the efficacy of our proposed compositing which eliminates the need to train a separate RGBA VAE, we evaluate RGBA reconstruction quality on AIM-500~\cite{aim} at $1024{\times}1024$. %
From \cref{tab:vae}, note that \method{} with \ltx{} and \wan{} as backbones achieve comparable or better PSNR values of $37.84\,dB$ and $39.90\,dB$ over retrained image RGBA VAEs. Note that both \wan{} and \ltx{} compress to more spatially compact latents than the RGBA VAEs and still yield higher PSNR. Our results confirm that pretrained video VAEs are highly effective for high-fidelity RGBA reconstruction.

\section{Analysis}
\label{sec:ablation}
\begin{figure}[t]
  \centering
  \includegraphics[width=0.8\linewidth]{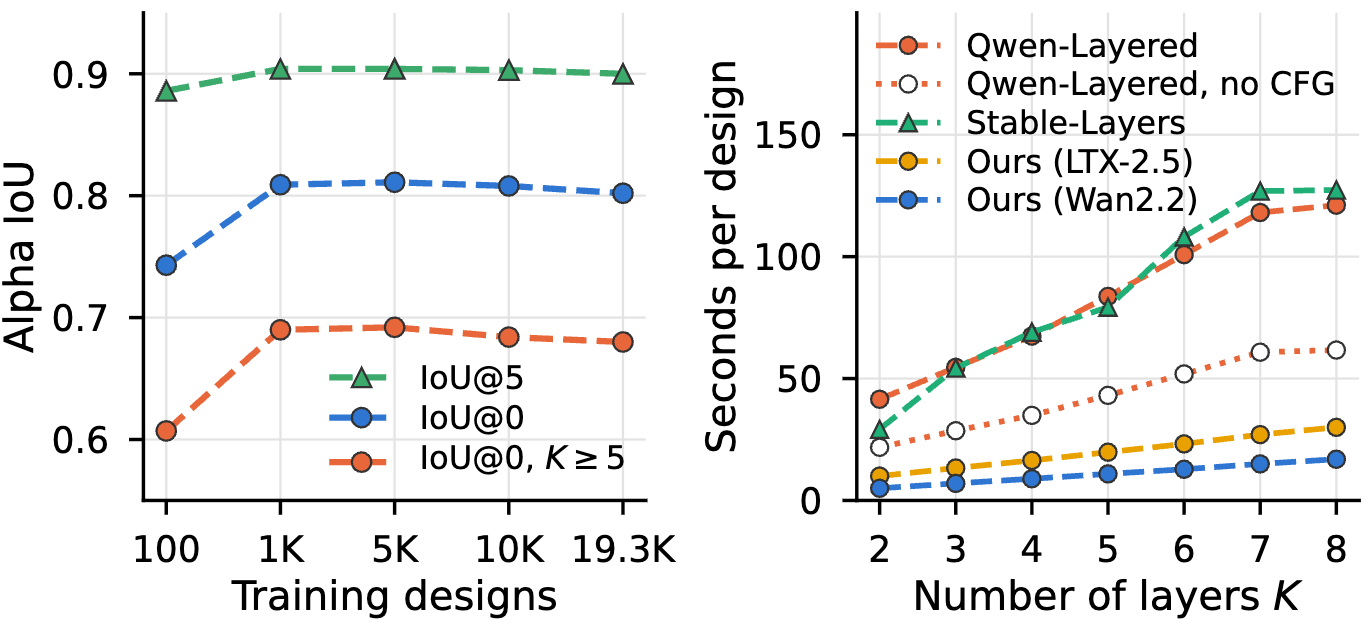}
  \par\vspace{-2pt}
  {\footnotesize\hspace{0.135\linewidth}(a) Training set size\hspace{0.2\linewidth}(b) Inference time per design}
  \vspace{-4pt}
  \caption{\textbf{\method{} is data-efficient and fast.}
  (a)~IoU on \crello{} versus training designs, under a reduced budget (15K steps) without augmentation, so absolute numbers are lower than in \cref{tab:main640}. With ${\sim}5\%$ of the data, \method{} matches full-data performance.
  (b)~Time per design versus number of layers $K$ on 1 H200. \method{} is \gain{$4.2$--$7.8\times$} faster than \qwen{}. The inference cost gap widens with $K$.}
  \label{fig:data_speed}
   \vspace{-1.0em}
\end{figure}

\noindent\textbf{\method{} needs very little training data.}
We train on \crello{} subsets of 100 to 19.3K designs, sampled uniformly over layer counts $K{=}2$ to $8$, with the same reduced training budget with the \wan{} variant (\cref{fig:data_speed}a). Remarkably, with only 100 designs, \method{} yields 0.743 IoU\texttt{@0} and 0.886 IoU\texttt{@5}, indicating its suitability for domains with scarce layered data, such as textile color separation as we show next (\cref{sec:color_sep}). With 1,000 designs (${\sim}5\%$ of the entire training data), \method{} reaches 0.809 IoU\texttt{@0} and 0.904 IoU\texttt{@5}, comparable to full-data training.

\noindent \textbf{\method{} is fast and memory efficient.}
We measure inference time on a single H200 GPU with each method's default settings. \method{} generates all layers in one pass with about half the tokens per layer of \qwen{} (\cref{fig:data_speed} b). On average, our method takes $14.9$\,s (\ltx{}) and $8.0$\,s (\wan{}) per design, versus $62.1$\,s for \qwen{} and $59.6$\,s for Stable-Layers, making it \gain{$4.2\times$} and \gain{$7.8\times$} faster than \qwen{}. It continues to be \gain{$2.2\times$} and \gain{$4.0\times$} faster without classifier-free guidance. The gap widens with $K$ (\cref{fig:data_speed}b), and at $K{=}8$ \qwen{} takes $121$\,s versus $30$\,s and $17$\,s for ours. \method{} also uses less GPU memory, $46.8$\,GiB (\ltx{}) and $33.0$\,GiB (\wan{}) on average, versus \negresult{$61.9$}\,GiB for \qwen{}.

\begin{figure}[t]
    \centering
    \includegraphics[width=\linewidth]{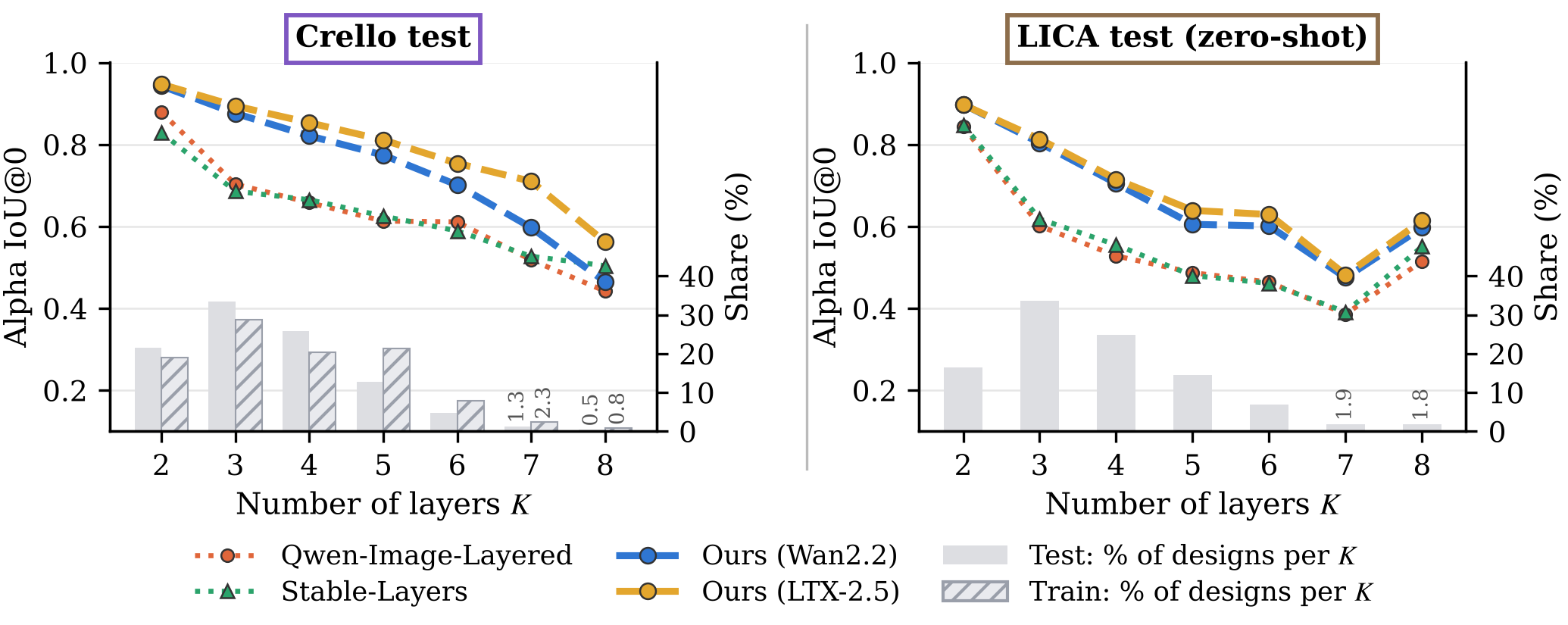}
    \caption{\textbf{IoU\texttt{@0} per layer count $K$} on \crello{} and \lica{} (zero-shot). Baselines drop sharply beyond $K{=}2$, while \method{} degrades gradually. \ltx{} leads at every $K$. Bars: share of designs per $K$ in each test (solid) and training (hatched).}
    \label{fig:iou_per_k}
\end{figure}

\noindent\textbf{\method{} maintains strong performance across layer counts.}
As shown in \cref{fig:iou_per_k}, the baselines degrade rapidly as the number of layers grows beyond $K{=}2$. For $K{=}3$ to $7$, \method{} outperforms the baselines on both benchmarks, despite never being trained on \lica{}. \ltx{} achieves the highest IoU\texttt{@0} at every layer count, while \wan{} trails the baselines only at $K{=}8$ on \crello{}.
Training data is long-tailed over layer counts (hatched bars in \cref{fig:iou_per_k}). We note that even after oversampling, $K{=}7$ and $K{=}8$ designs make up only $2.3\%$ and $0.8\%$ of training and test samples.
This leads to noisy estimates on test data, such as sudden performance drop of all models at $K{=}7$ on \lica{}.

\noindent \textbf {Both high-noise sampling and composite guidance help.}
We ablate both training choices on \crello{} under a reduced training budget without data augmentation on the \wan{} variant. From  \cref{tab:ablation_factors}, we observe that sampling high noise levels more often raises IoU\texttt{@0} from 0.730 to \gain{0.766} and lowers L1\texttt{@0} from 0.133 to \gain{0.116}. Crucially, we note that \textbf{the gain is largest on complex designs with $K{\ge}5$ layers, where IoU\texttt{@0} rises from 0.552 to \gain{0.606}.} This indicates that complex designs particularly benefit from higher noise in the early timesteps (\cref{fig:x0_traj}).
Composite guidance improves color fidelity, lowering L1\texttt{@5} from 0.060 to \gain{0.052} and raising IoU\texttt{@0} to 0.751. Combining both gives the best performance, motivating our choice to use both.
\definecolor{ablYes}{HTML}{2E9E4F}\definecolor{ablNo}{HTML}{B0B0B0}\definecolor{ablFull}{HTML}{E9F5EC}\definecolor{ablHdr}{HTML}{E4E9F5}
\providecommand{\ayes}{\textcolor{ablYes}{\ding{51}}}
\providecommand{\ano}{\textcolor{ablNo}{\ding{55}}}
\begin{table}[t]
  \vspace{-1.0em}

\centering
\caption{Role of high-noise (HN) sampling and composite guidance (CG) on model performance.}
\label{tab:ablation_factors}
\scriptsize
\setlength{\aboverulesep}{0pt}\setlength{\belowrulesep}{0pt}
\setlength{\tabcolsep}{4pt}
\renewcommand{\arraystretch}{0.92}
\begin{tabular}{cc cccc}
\toprule
\rowcolor{ablHdr}HN & CG & IoU@0$\uparrow$ & IoU@0 ($K{\ge}5$)$\uparrow$ & L1@0$\downarrow$ & L1@5$\downarrow$ \\
\midrule
\ano  & \ano  & 0.730 & 0.552 & 0.133 & 0.060 \\
\ano  & \ayes & 0.751 & 0.587 & 0.122 & \underline{0.052} \\
\ayes & \ano  & \underline{0.766} & \textbf{0.606} & \underline{0.116} & 0.054 \\
\rowcolor{ablFull}
\ayes & \ayes & \textbf{0.774} & \underline{0.592} & \textbf{0.110} & \textbf{0.051} \\
\bottomrule
\end{tabular}
 \vspace{-1.0 em}
\end{table}

\section{Experiments: Color Layer Separation}
\label{sec:color_sep}
Beyond object-level decomposition, we apply \method{} to color layer separation, which decomposes an image into $K$ individual color layers to support applications such as palette-based recoloring, layer-based compositing, and artwork editing 
(see~\cite{akimoto2020fast} for details). Given an RGB artwork and the number of colors $K$, the model predicts how each color layer appears in isolation. Without architectural changes, we represent each layer as $r=4$ repeated RGB frames after the conditioning image, retaining the frozen video VAE and training objective (\Cref{sec:repurpose}). For such specialized tasks, acquiring large-scale training data is expensive, as ground-truth layers require per-artwork optimization and manual verification. We therefore fine-tune a rank-$32$ LoRA on \emph{only 150 artworks} and evaluate on $100$ held-out samples against specialized color separation 
methods~\cite{akimoto2020fast,tan2018efficient,tan2019pigmento,aksoy2017unmixing} and \qwen{}~\cite{qwen_layered} fine-tuned with LoRA on the same data. As shown in \cref{tab:color}, \method{} outperforms the fine-tuned \qwen{} baseline by a wide margin. It reduces RGB L1 by \gain{$31\%$} ($0.0554$ vs.\ $0.0803$), increases PSNR by \gain{$+4.08$}\,dB ($24.21$ vs.\ $20.13$\,dB), and improves SSIM from $0.705$ to $0.756$ while achieving the best RGB L1 and PSNR across all methods (\gain{$+1.48$}\,dB over Tan~\etal~\cite{tan2018efficient}). These results show that pretrained video priors allow \method{} to adapt effectively to data-scarce decomposition tasks.

\definecolor{ablFull}{HTML}{E9F5EC}\definecolor{ablHdr}{HTML}{E4E9F5}
\begin{table}[t]
\centering
\caption{\textbf{Color layer separation on textile artworks.} Per-layer metrics against pseudo-ground truth, averaged over 100 held-out artworks. Best in \textbf{bold}, second \underline{underlined}.}
\label{tab:color}
\scriptsize
\setlength{\aboverulesep}{0pt}\setlength{\belowrulesep}{0pt}
\setlength{\tabcolsep}{4pt}
\renewcommand{\arraystretch}{1.0}
\begin{tabular}{l!{\color{black!25}\vrule width 0.5pt}ccc}
\toprule
\rowcolor{ablHdr}Method & L1\,$\downarrow$ & PSNR\,$\uparrow$ & SSIM\,$\uparrow$ \\
\midrule
FSCS~\cite{akimoto2020fast} & 0.0597 & 22.42 & 0.726 \\
Tan et al.~\cite{tan2018efficient} & \underline{0.0588} & \underline{22.73} & \textbf{0.773} \\
Pigmento~\cite{tan2019pigmento} & 0.0641 & 21.17 & 0.725 \\
Aksoy et al.~\cite{aksoy2017unmixing} & 0.0743 & 20.59 & 0.690 \\
\qwen{}~\cite{qwen_layered} + LoRA & 0.0803 & 20.13 & 0.705 \\
\rowcolor{ablFull}
\textbf{\method{} (\wan{})} & \textbf{0.0554} & \textbf{24.21} & \underline{0.756} \\
\bottomrule
\end{tabular}
 \vspace{-1.2em}
\end{table}

\section{Conclusion}
\label{sec:conclusion}
\method{} casts image layer decomposition as image-to-video generation, repurposing a pretrained I2V model. Where prior one-pass methods train a dedicated RGBA VAE, we reuse the frozen video VAE by rendering each layer over black and white canvases thus representing transparency in RGB. Trained with LoRA adapters on only 19.3K public \crello{} designs, \method{} outperforms one-pass methods built on retrofitted models and large layered datasets. Our method achieves the best zero-shot IoU\texttt{@0} on \lica{}~\cite{hirsch2026lica} and \prism{}~\cite{chen2025prismlayers}, runs $4.2$--$7.8{\times}$ faster than \qwen{}~\cite{qwen_layered}, seamlessly integrates with two I2V backbones, and generalizes to the task of textile color separation. These results show that priors from a generative video model lay a strong, data-efficient foundation for image layer decomposition.

\noindent \textbf{Limitations and future work:} \method{} currently requires the number of layers $K$ as input, so predicting $K$ directly from the image to lift this constraint is a natural future step. Complex designs are also rare in training, e.g., those with $K{\ge}7$ make up only about $3\%$ of samples. Thus, curating training datasets with more complex designs is a fruitful direction to explore to help improve performance. Finally, we plan to extend \method{} to multi-turn editing, where layers are edited over successive turns.

\clearpage
\newpage
{
    \small
    \bibliographystyle{ieeenat_fullname}
    \bibliography{main}
}

\clearpage
\setcounter{page}{1}

\makeatletter
\let\suppOrigAddcontentsline\addcontentsline
\renewcommand{\addcontentsline}[3]{%
  \def\supp@tmp{#1}\def\supp@toc{toc}%
  \ifx\supp@tmp\supp@toc\suppOrigAddcontentsline{stoc}{#2}{#3}\else\suppOrigAddcontentsline{#1}{#2}{#3}\fi}
\newcommand{\supptableofcontents}{\section*{Contents}\@starttoc{stoc}}
\makeatother

\setcounter{section}{0}\renewcommand{\thesection}{\Alph{section}}
\setcounter{figure}{0}\renewcommand{\thefigure}{S\arabic{figure}}
\setcounter{table}{0}\renewcommand{\thetable}{S\arabic{table}}
\setcounter{equation}{0}\renewcommand{\theequation}{S\arabic{equation}}
\makeatletter %
\renewcommand{\theHsection}{supp.\Alph{section}}
\renewcommand{\theHfigure}{supp.\arabic{figure}}
\renewcommand{\theHtable}{supp.\arabic{table}}
\renewcommand{\theHequation}{supp.\arabic{equation}}
\makeatother

\newcommand{\supptodo}[1]{\textcolor{red}{\textbf{[TODO: #1]}}}

\onecolumn
\begin{center}
  {\Large\bfseries\papericon\ LayersAsFrames: Image Layer Decomposition as Video Generation\par}
  \vspace{0.6em}
  {\large Supplementary Material\par}
  \vspace{1.2em}
\end{center}
\supptableofcontents
\clearpage

\section{Additional Implementation Details}
\label{sec:supp_implementation}

\subsection{Model and Training}
\label{sec:supp_training}

\noindent \textbf{Backbones.}
We use Wan2.2-TI2V-5B~\cite{wan2025} and LTX-2.5~\cite{ltx}. Both models stay frozen throughout training. We train a rank-128 LoRA on the attention and feed-forward layers of every transformer block, together with the composite embedding $\mathcal{P}_c$. The composite is encoded as a clean first latent with timestep 0.

\noindent \textbf{Clip layout.}
Each layer occupies exactly one latent, rendered over a black and then a white canvas. For \wan{}, whose VAE encodes four frames per latent, a layer is $[B,B,W,W]$. For \ltx{}, with eight frames per latent, it is $[B^{\times4},W^{\times4}]$. A design with $K$ layers is a clip of $1{+}K$ latents. Every frame has a resolution of about 0.9\,MP.

\noindent \textbf{Training.}
We train with flow matching, drawing half of the noise levels uniformly from $\sigma\in[0.95,1]$ and the rest from each model's shifted schedule. We keep each backbone's default timestep shift. The text prompt is fixed and dropped 10\% of the time. We use AdamW with gradient clipping at 1 and an EMA of the LoRA weights (decay 0.999), which is used at test time. \wan{} is trained at batch size 16 and \ltx{} at batch size 8, both with a learning rate of $5{\times}10^{-5}$ for around 100K iterations, on 4 RTX PRO 6000 GPUs. 

\noindent \textbf{Inference.}
We sample 30 steps without classifier-free guidance, with UniPC for \wan{} and Euler for \ltx{}. Each decoded alpha is cleaned with $\alpha'{=}\mathrm{clip}((\alpha-\tau)/(1-2\tau), 0, 1)$ and $\tau{=}0.1$, which removes decoding noise in transparent regions. 

\subsection{Text Prompts}
\label{sec:supp_prompts}
We do not use per-design captions. Each setting uses one fixed text prompt for all clips.

\begin{promptbox}{\method{} (training and inference)}
\emph{Layer decomposition of a graphic design. Each layer is shown alone, first on a black background and then on a white background, from the front layer to the back, ending with the full background.}
\end{promptbox}

\begin{promptbox}{Fly-out layout (\cref{sec:supp_motion})}
\emph{A motion graphics animation of a graphic design. The topmost element slides straight out of the frame and is gone, revealing the design underneath it. Everything else stays perfectly still.}
\end{promptbox}

\begin{promptbox}{Zero-shot video prior (used for the zero-shot I2V example in the main paper)}
\emph{A static graphic design on a fixed canvas. The elements of the design leave the scene one by one, front-most first. Each element completely leaves the scene: it is entirely gone, with nothing left behind, revealing what was behind it exactly as it was. This repeats until every element has completely left and only the plain background remains; the last frame shows the empty background with no element anywhere. The camera does not move, nothing else changes, the remaining elements stay exactly in place until it is their turn to leave.}
\end{promptbox}

\subsection{Benchmarks}
\label{sec:supp_benchmarks}
We prepare all benchmarks with the same pipeline. Each design is a stack of RGBA layers, and its composite is the input image. Non-overlapping elements are merged into depth-ordered groups with the LayerD~\cite{layerd} protocol as it is, giving $K$ layers per design. We keep designs with $2 \leq K \leq 8$.

\noindent \textbf{\crello{}}~\cite{crello}.
We use the test split with 1{,}971 designs, rendered at a short side of 1024\,px with LayerD's code, of which 1{,}950 have $2 \leq K \leq 8$. This is our in-domain benchmark, since we train only on \crello{} training designs.

\noindent \textbf{\lica{}}~\cite{hirsch2026lica}.
The public \lica{} release contains 1{,}148 designs, each given as a list of elements with a single flat render and no per-layer images. We render each element on a transparent canvas to obtain its RGBA layer, and keep a design only if the composite of these layers reproduces the provided render. We then merge the layers into depth groups using the same pipeline as \crello{}. The 620 remaining designs with $K{\leq}8$ layers form our test set. \lica{} designs contain more elements than \crello{} designs and use different templates and fonts. \lica{} serves as a zero-shot benchmark, unseen during training.

\noindent \textbf{\prism{}}~\cite{chen2025prismlayers}.
This dataset contains 20K synthetic designs in 21 artistic styles. Each design consists of an opaque background and RGBA layers on a $1024^2$  canvas. Following CLD~\cite{cld}, we use its test set, and merge the layers into depth groups using the same pipeline as \crello{}. The 997 designs with $K{\leq}8$ layers form our test set. Like \lica{}, \prism{} serves as a zero-shot benchmark, unseen during training.

\subsection{Evaluation}
\label{sec:supp_protocol}
Following~\cite{layerd,qwen_layered}, we evaluate layer decomposition using alpha soft IoU and RGB L1 between the ground-truth and predicted layers, computed with LayerD's implementation for all methods. We report results without merging (IoU@0) and with up to five merges (IoU@5), and likewise for L1. Predictions and ground truth are both resized to a short side of 640\,px, the inference resolution of \qwen{}~\cite{qwen_layered}. Every method except LayerD is given the ground-truth number of layers $K$. We also report PSNR and SSIM between the input image and the composite of the predicted layers before post-processing, computed at a resolution of $1024^2$ and averaged over all designs.

\noindent \textbf{Post-processing.}
\label{sec:supp_postprocessing}
We apply the same training-free post-processing to every method. We merge layers covering less than 0.2\% of the image into the layer directly behind them. We apply minimum-norm color correction that makes the layers composite exactly to the input, without changing alpha. Fully transparent pixels ($\alpha{=}0$) have no defined color, so we fill them with the input image's color, so that RGB L1 does not penalize arbitrary values in invisible regions.

\subsection{Baseline Settings}
\label{sec:supp_baselines}
All baselines run with their public weights and the inference settings recommended by their authors, on the same designs as our models. All predictions are evaluated under the exact same protocol, resized to a short side of 640\,px and with the same post-processing (\cref{sec:supp_protocol}). 

\noindent \textbf{LayerD}~\cite{layerd}.
We use the released checkpoint with its default settings, at the ground-truth resolution. LayerD is iterative and decides itself how many layers to extract, so it cannot be given $K$.

\noindent \textbf{\qwen{}}~\cite{qwen_layered}.
We use the public weights with the default settings, at 640\,px (about 0.4\,MP) with 50 sampling steps and a guidance scale of 4.0.

\noindent \textbf{Stable-Layers}~\cite{stablelayers}.
Stable-Layers is fine-tuned on top of \qwen{} with a LoRA. We run it with the authors' recommended settings, at 640\,px with 50 Heun steps and a guidance scale of 1.0.

\section{Training Ablations}
\label{sec: training_ablations}

\subsection{Importance of the Video Prior}
\label{sec:supp_prior}
We ask whether the pretrained video prior is needed, or whether the architecture alone is enough. We train the same architecture from random initialization, updating all transformer weights, and compare it with our rank-128 LoRA on pretrained \wan{}. Both variants use the same data and the same 30K training steps, and are evaluated on \crello{} and, zero-shot, on \lica{}.

\begin{figure*}[h]
    \centering
    \includegraphics[width=0.9\linewidth]{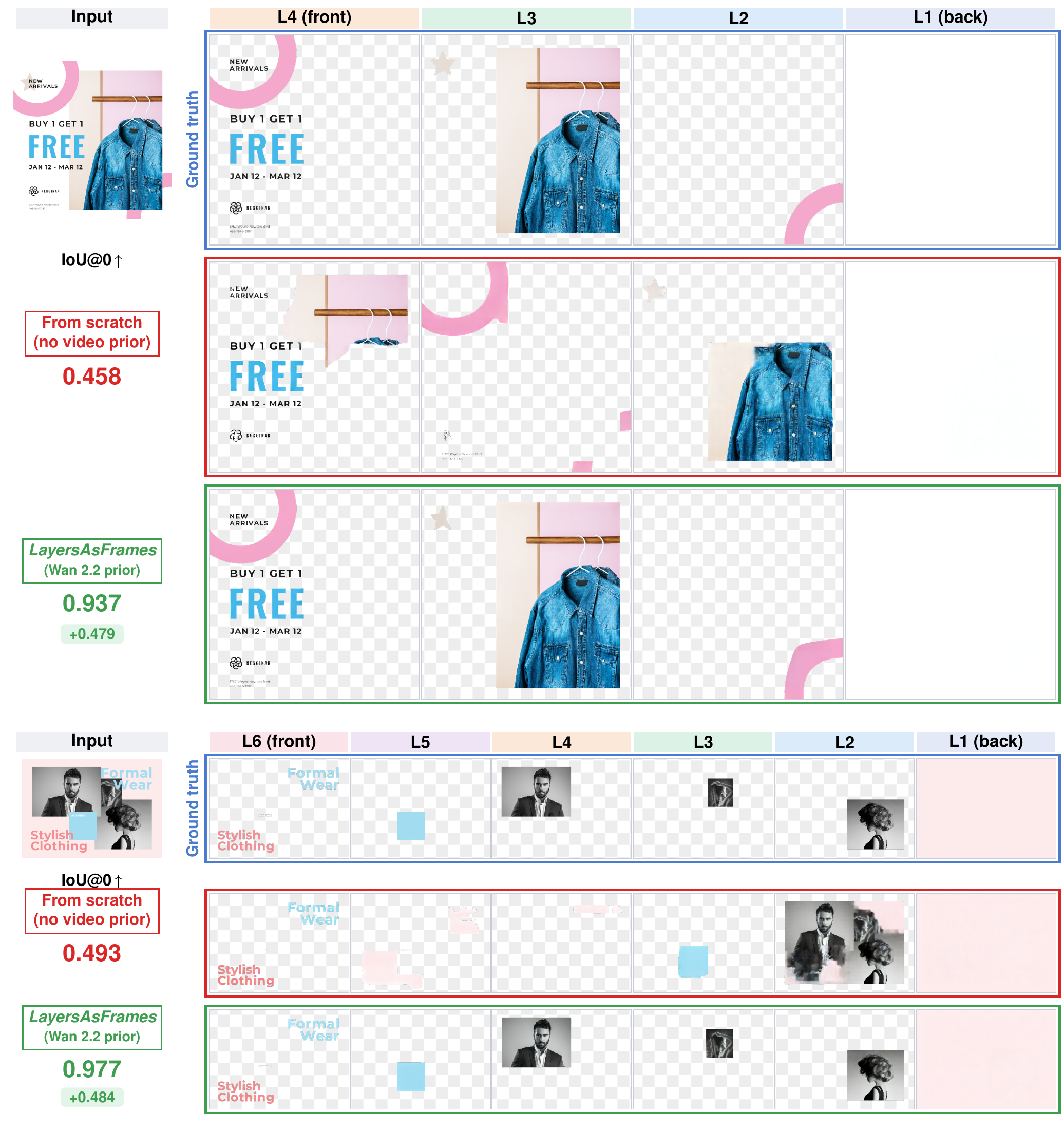}
    \caption{\textbf{Importance of the video prior} on two \crello{} designs with $K{=}4$ (top) and $K{=}6$ (bottom) layers. After the same 30K training steps, the model trained from scratch still splits a single photo across layers (top) or merges two photos into one layer (bottom), and places the remaining elements in the wrong layers. With the pretrained \wan{} prior, \method{} already recovers every layer in both. IoU\texttt{@0} is shown on the left.}
    \label{fig:prior}
\end{figure*}

\noindent \textbf{The video prior accounts for a large share of the performance.}
From \cref{tab:prior}, compared to training from scratch, starting from the pretrained video model improves IoU\texttt{@0} by \gain{+10.2} points (0.727 to 0.829) and IoU\texttt{@5} by \gain{+4.8} points (0.871 to 0.919) on \crello{}. \emph{On color accuracy}, it lowers RGB L1 by \gain{28.1\%} without merging and by \gain{23.1\%} with up to five merges. The model trained from scratch updates $15.5\times$ more parameters, so \textbf{the gain comes from the prior and not from additional trainable capacity}. Within the same 30K steps, the model trained from scratch does not reach the IoU that the video prior provides from the start (\cref{fig:prior}).

\noindent \textbf{The prior also holds on unseen designs.}
\emph{On \lica{}}, which is unseen during training, the video prior improves IoU\texttt{@0} by \gain{+10.5} points (0.617 to 0.722) and IoU\texttt{@5} by \gain{+5.9} points (0.828 to 0.887), and lowers RGB L1 by \gain{17.2\%}. \textbf{The gain on unseen designs is as large as on \crello{}, so the video prior also helps the model generalize.}

\noindent \textbf{The prior matters most for complex designs.}
On \crello{} designs with $K{\geq}5$ layers, the video prior improves IoU\texttt{@0} by \gain{+13.7} points (0.559 to 0.696), a larger gain than on the full test set. Such designs contain more occlusion and more hidden content to complete, which are the cases where the occlusion and completion priors of the video model help most.

\begin{table}[h]
\centering
\caption{\textbf{Importance of the video prior} on \crello{} and \lica{} (zero-shot). Both rows use the same architecture, data and 30K training steps. The first trains all transformer weights from random initialization, while ours trains a rank-128 LoRA on pretrained \wan{}.}
\label{tab:prior}
\scriptsize
\setlength{\tabcolsep}{3.2pt}
\setlength{\aboverulesep}{0pt}
\setlength{\belowrulesep}{0pt}
\renewcommand{\arraystretch}{1.12}
\begin{tabular}{@{}l c ccc cc@{}}
\toprule
 & Trainable & \multicolumn{3}{c}{IoU $\uparrow$} & \multicolumn{2}{c}{L1 $\downarrow$} \\
\cmidrule(lr){3-5}\cmidrule(l){6-7}
Initialization & params $\downarrow$ & @0 & @5 & @0, $K{\geq}5$ & @0 & @5 \\[-1pt]
\midrule
\multicolumn{7}{@{}l}{\textit{\crello{}}} \\
From scratch          & 5.0B & 0.727 & 0.871 & 0.559 & 0.064 & 0.039 \\
\rowcolor{oursrow}
Video prior (\wan{})  & \textbf{322M} & \textbf{0.829} & \textbf{0.919} & \textbf{0.696} & \textbf{0.046} & \textbf{0.030} \\
\midrule
\multicolumn{7}{@{}l}{\textit{\lica{}, zero-shot}} \\
From scratch          & 5.0B & 0.617 & 0.828 & 0.425 & 0.090 & 0.049 \\
\rowcolor{oursrow}
Video prior (\wan{})  & \textbf{322M} & \textbf{0.722} & \textbf{0.887} & \textbf{0.573} & \textbf{0.075} & \textbf{0.039} \\
\bottomrule
\end{tabular}

\end{table}

\clearpage

\subsection{Layer Ordering}
\label{sec:supp_layer_order}
We test whether the order in which layers are placed along the frame axis matters. All variants are rank-128 LoRAs on \wan{} trained for 15K steps and evaluated on \crello{}. With joint encoding, the causal VAE makes each layer's latent depend on the layers before it, so changing the order also changes the latents. To isolate the effect of order alone, we also encode each layer's latent separately, with only the composite before it. This per-layer encoding leaves performance nearly unchanged (0.819 vs.\ 0.814 IoU\texttt{@0}).

\noindent \textbf{A consistent depth order matters, whereas its direction has little effect.}
From \cref{tab:order}, with per-layer encoding, front-to-back and back-to-front ordering perform the same, reaching an IoU\texttt{@0} of \gain{0.819} and an IoU\texttt{@5} of \gain{0.915}. With joint encoding, back-to-front trails front-to-back by only 0.7 points at IoU\texttt{@0} (0.807 vs.\ 0.814). \textbf{The model does not depend on a particular direction, only on the layers following one fixed depth order.} Since front-to-back performs slightly better with joint encoding, it is the setting we use.

\noindent \textbf{Random order is clearly worse.}
When layers are placed in a random order during training, the model can no longer tell which layer to produce at each position. Evaluated as generated, IoU\texttt{@0} falls to 0.459. Part of this drop is only a mismatch in order, so we also re-sort the generated layers before scoring. Choosing, without labels, the order whose recomposition best matches the input recovers 0.740. \textbf{Even with the ground-truth order, random ordering reaches only 0.781, trailing a fixed order by 3.8 points.} Overall, a fixed depth order yields better layers and removes the need to recover their order afterwards.

\begin{table}[h]
\centering
\caption{\textbf{Layer order and layer encoding} on \crello{}. \emph{Joint} encodes the layer clip as one video, \emph{Per-layer} encodes each layer on its own. Layers from random-order models are evaluated \emph{as generated}, \emph{sorted} without labels by the order whose recomposition best matches the input, or rearranged into the ground-truth order (\emph{GT order}, an upper bound). Best per column in \textbf{bold}.}
\label{tab:order}

\scriptsize
\setlength{\tabcolsep}{4pt}
\setlength{\aboverulesep}{0pt}
\setlength{\belowrulesep}{0pt}
\renewcommand{\arraystretch}{1.12}
\begin{tabular}{@{}lll cc cc@{}}
\toprule
 & & & \multicolumn{2}{c}{IoU $\uparrow$} & \multicolumn{2}{c}{L1 $\downarrow$} \\
\cmidrule(lr){4-5}\cmidrule(l){6-7}
Encoding & Order & Read-out & @0 & @5 & @0 & @5 \\[-1pt]
\midrule
\rowcolor{oursrow}
Joint & Front to back (ours) & -- & 0.814 & \textbf{0.915} & 0.049 & \textbf{0.031} \\
Joint & Back to front & -- & 0.807 & 0.901 & 0.051 & 0.034 \\
\midrule
Per-layer & Front to back & -- & \textbf{0.819} & \textbf{0.915} & \textbf{0.047} & \textbf{0.031} \\
Per-layer & Back to front & -- & \textbf{0.819} & \textbf{0.915} & 0.049 & \textbf{0.031} \\
Per-layer & Random & As generated & 0.459 & 0.679 & 0.101 & 0.070 \\
Per-layer & Random & Sorted & 0.740 & 0.887 & 0.064 & 0.036 \\
Per-layer & Random & GT order & 0.781 & 0.887 & 0.059 & 0.036 \\
\bottomrule
\end{tabular}

\end{table}
\subsection{Motion-Based Clip Layouts}
\label{sec:supp_motion}
PLACID~\cite{placid} fine-tunes an image-to-video model on clips in which objects fly in along straight paths and assemble into a composite. We test the reverse for decomposition, whether showing the layers leaving the composite helps the model separate them.

\begin{figure*}[h]
    \centering
    \includegraphics[width=0.8\linewidth]{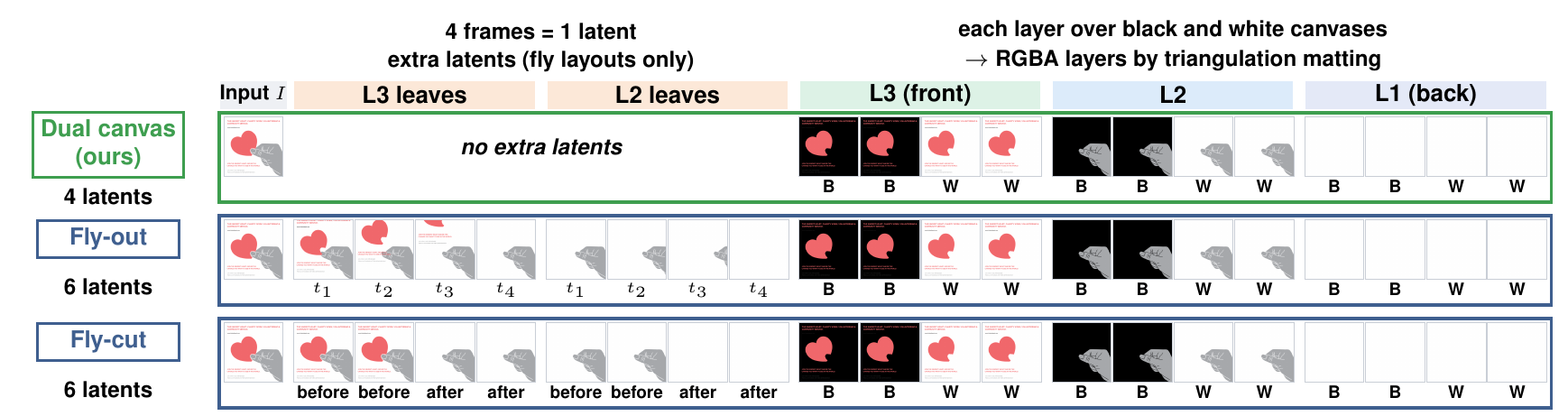}
    \caption{\textbf{Motion-based clip layouts}, shown for a design with $K{=}3$ layers. \emph{Ours} follows the composite $I$ directly with each layer over a black and a white canvas. \emph{Fly-out} first removes the foreground layers one at a time, front to back, each sliding out of the canvas within one latent. \emph{Fly-cut} shows the same removals as hard cuts, without motion. In all three, the RGBA layers are recovered from the black and white frames by triangulation matting. $L_1$ (the background) is opaque, so its two renders are identical.}
    \label{fig:layout}
\end{figure*}

\noindent \textbf{Layouts.}
We compare three ways of arranging a layered image as a clip (\cref{fig:layout}). All three start with the composite $I$ as the first frame and end with the layers in front-to-back order, $L_K, \dots, L_1$, each rendered over a black and a white canvas and occupying one latent. They differ only in what is shown between the composite and the layers.

\emph{Ours.} The layers directly follow the composite, with nothing in between.

\emph{Fly-out.} We add one latent per foreground layer between the composite and the layers (\cref{fig:layout}, middle row). Each latent spans four frames, $t_1$ to $t_4$. In the first latent, the frontmost layer $L_K$ slides out of the canvas, and by $t_4$ it is gone and the content behind it is fully visible. The next latent does the same for $L_{K-1}$, and so on until only the background $L_1$ remains. For the $K{=}3$ design in the figure, $L_3$ leaves first and $L_2$ second, which adds two latents.

\emph{Fly-cut.} We use the same additional latents as fly-out but remove the motion (\cref{fig:layout}, bottom row). In each latent, the first two frames show the composite before the layer is removed and the last two show it after, so the layer disappears in a hard cut. Comparing fly-out and fly-cut tests whether the motion itself helps, or whether showing each removal is enough.

In all three layouts, alpha and color are recovered from the two canvases by triangulation matting~\cite{bluescreen_matting}. Fly-out and fly-cut add $K{-}1$ latents, giving $2K$ latents per clip instead of $1{+}K$.

\noindent \textbf{Adding motion does not improve over our layout.}
From \cref{tab:layout}, fly-out exceeds fly-cut by 1.3 points at IoU\texttt{@0} (0.809 vs.\ 0.796) and by 0.5 points at IoU\texttt{@5}, so the motion carries more signal than a hard cut. However, fly-out only matches our layout at IoU\texttt{@0} (0.809 vs.\ 0.808) and trails it by 1.0 point at IoU\texttt{@5} (0.900 vs.\ \gain{0.910}), while using $K{-}1$ more latents per clip. \textbf{Overall, our layout matches or exceeds both motion-based layouts with a shorter clip}, so we keep it.

\begin{table}[h]
\centering
\caption{\textbf{Motion-based clip layouts} on the \crello{} test set. All rows train a rank-128 LoRA on pretrained \wan{} on the same data and for the same number of steps. Best in \textbf{bold}.}
\label{tab:layout}

\scriptsize
\setlength{\tabcolsep}{4pt}
\setlength{\aboverulesep}{0pt}
\setlength{\belowrulesep}{0pt}
\renewcommand{\arraystretch}{1.12}
\begin{tabular}{@{}l c cc@{}}
\toprule
 & & \multicolumn{2}{c}{IoU $\uparrow$} \\
\cmidrule(l){3-4}
Layout & Latents $\downarrow$ & @0 & @5 \\[-1pt]
\midrule
\rowcolor{oursrow}
Ours                       & $\boldsymbol{1{+}K}$ & 0.808 & \textbf{0.910} \\
Fly-out (motion + ours)    & $2K$ & \textbf{0.809} & 0.900 \\
Fly-cut (hard cut + ours)  & $2K$ & 0.796 & 0.895 \\
\bottomrule
\end{tabular}

\end{table}

\subsection{Guiding Decomposition with a Depth Map}
\label{sec:supp_depth}
\begin{figure}[h]
    \centering
    \includegraphics[width=0.7\linewidth]{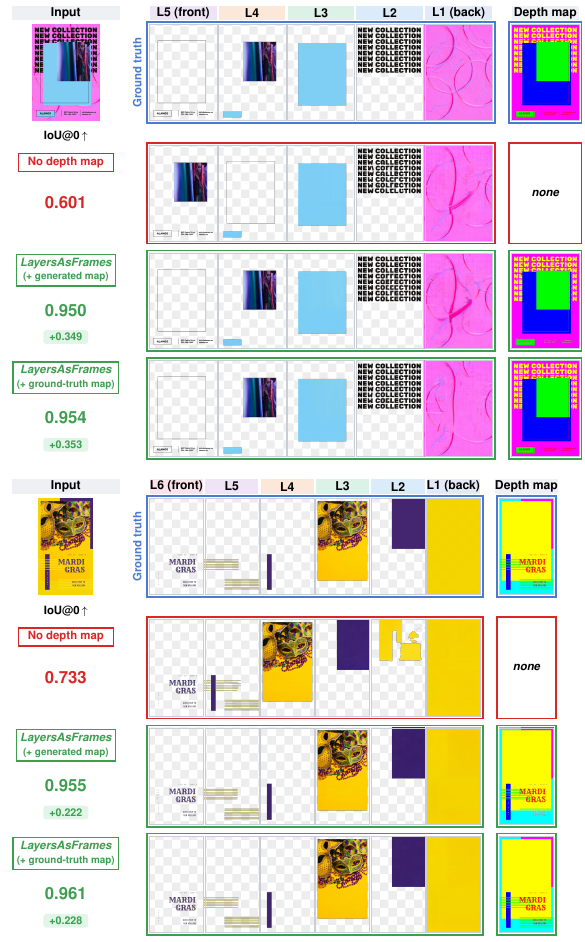}
    \caption{\textbf{Guiding decomposition with a depth map} on two \crello{} designs with $K{=}5$ and $K{=}6$ layers. The depth map (right) colors each pixel by the layer visible at that pixel. Without a depth map, some elements are placed in the wrong layers (\textcolor{red}{red}). The variant that generates its own depth map (\emph{+ generated map}) and the variant that receives the ground-truth map as input (\emph{+ ground-truth map}) both place each element in the correct layer.}
    \label{fig:depth}
\end{figure}

\method{} learns the depth order of layers only from their position along the frame axis. We test whether an explicit depth map helps. The depth map is a single image in which each layer has its own color, and each pixel takes the color of the layer visible at that pixel (\cref{fig:depth}, right). We encode the map with the VAE into one additional latent and place it after the composite. We train two variants on top of our \wan{} model for 5K further steps, on \crello{} data without any augmentations. We also train the first variant for 20K steps.

\noindent \textbf{Depth as an output.}
The first variant generates the depth map together with the layers. It needs no additional input at inference.

\noindent \textbf{Depth as an input.}
The second variant receives the depth map as a clean latent, like the composite. During training, we provide the map for only half of the clips, so that the model also works without it. At inference, we run it either without a map or with the ground-truth map.

\noindent \textbf{Generating the depth map helps, and more so with longer training.}
From \cref{tab:depth}, the variant that generates its own map improves IoU\texttt{@0} by \gain{+1.1} points over our model without depth after 5K steps (0.861 vs.\ 0.850), and by \gain{+2.0} points after 20K steps (0.869 vs.\ 0.850). On designs with $K{\geq}5$, the gain after 20K steps is \gain{+3.8} points (0.775 vs.\ 0.737). \textbf{Predicting the depth map alongside the layers helps the model assign elements to layers.}

\noindent \textbf{A user-provided depth map improves the decomposition much more.}
Without a map at inference, the second variant reaches an IoU\texttt{@0} of 0.856, so it loses nothing when no map is given. With the ground-truth map, it improves IoU\texttt{@0} by \gain{+5.6} points (0.906 vs.\ 0.850), and by \gain{+8.6} points on designs with $K{\geq}5$ (0.823 vs.\ 0.737). \emph{On color accuracy}, it lowers RGB L1 by \gain{19.5\%}. A user who specifies the layer order they want can therefore guide the model to a better decomposition (\cref{fig:depth}). \textbf{Overall, most of the remaining error lies in assigning elements to the right layers, and not in generating the layer content.}

\begin{table}[h]
\centering
\caption{\textbf{Guiding decomposition with a depth map} on the \crello{} test set. The depth variants are trained on top of our \wan{} model for the given number of steps, on \crello{} data without augmentations. \emph{Output} generates the depth map together with the layers. \emph{Input} receives the map as a clean latent, provided for half of the training clips. The ground-truth map is an upper bound. Best in \textbf{bold}.}
\label{tab:depth}
\scriptsize
\setlength{\tabcolsep}{3pt}
\setlength{\aboverulesep}{0pt}
\setlength{\belowrulesep}{0pt}
\renewcommand{\arraystretch}{1.05}
\begin{tabular}{@{}l c l ccc cc@{}}
\toprule
 & & & \multicolumn{3}{c}{IoU $\uparrow$} & \multicolumn{2}{c}{L1 $\downarrow$} \\
\cmidrule(lr){4-6}\cmidrule(l){7-8}
Depth & Steps & Test-time map & @0 & @5 & @0, $K{\geq}5$ & @0 & @5 \\[-1pt]
\midrule
\rowcolor{oursrow}
None (ours) & --  & --           & 0.850 & 0.927 & 0.737 & 0.041 & 0.028 \\
\midrule
Output      & 5K  & Generated    & 0.861 & 0.930 & 0.753 & 0.039 & 0.027 \\
Output      & 20K & Generated    & 0.869 & 0.933 & 0.775 & 0.037 & 0.027 \\
\midrule
Input       & 5K  & None         & 0.856 & 0.927 & 0.747 & 0.040 & 0.027 \\
Input       & 5K  & Ground truth & \textbf{0.906} & \textbf{0.946} & \textbf{0.823} & \textbf{0.033} & \textbf{0.026} \\
\bottomrule
\end{tabular}

\end{table}

\clearpage
\section{Inference Ablations}
\label{sec: inference_ablations}

\subsection{Effect of the Alpha Stretch}
\label{sec:supp_tau}
We study the alpha stretch $\tau$ applied to our decoded layers, on all three benchmarks with our \wan{} model.

\noindent \textbf{A small alpha stretch is needed.}
Without it ($\tau{=}0$), decoding noise leaves faint alpha in regions that should be transparent. From \cref{tab:tau}, applying the stretch with $\tau{=}0.1$ improves IoU\texttt{@0} by \gain{+4.9} points on \crello{} (0.850 vs.\ 0.801), by \gain{+5.5} points on \lica{} and by \gain{+3.9} points on \prism{}. We use $\tau{=}0.1$ for both models, as we observe the same trend with \ltx{}.

\begin{table}[h]
\centering
\caption{\textbf{Effect of the alpha stretch $\tau$} for our \wan{} model. The shaded row uses $\tau{=}0.1$, the value used in all other tables. Best per column in \textbf{bold}.}
\label{tab:tau}
\scriptsize
\setlength{\tabcolsep}{4pt}
\setlength{\aboverulesep}{0pt}
\setlength{\belowrulesep}{0pt}
\renewcommand{\arraystretch}{1.12}
\begin{tabular}{@{}l cc cc cc@{}}
\toprule
 & \multicolumn{2}{c}{\crello{}} & \multicolumn{2}{c}{\lica{} (zero-shot)} & \multicolumn{2}{c}{\prism{} (zero-shot)} \\
\cmidrule(lr){2-3}\cmidrule(lr){4-5}\cmidrule(l){6-7}
$\tau$ & IoU@0 $\uparrow$ & IoU@5 $\uparrow$ & IoU@0 $\uparrow$ & IoU@5 $\uparrow$ & IoU@0 $\uparrow$ & IoU@5 $\uparrow$ \\[-1pt]
\midrule
0    & 0.801 & 0.881 & 0.687 & 0.837 & 0.690 & 0.860 \\
0.05 & 0.848 & 0.926 & 0.741 & 0.883 & 0.727 & 0.899 \\
\rowcolor{oursrow}
0.1 (ours) & \textbf{0.850} & \textbf{0.927} & \textbf{0.742} & \textbf{0.884} & \textbf{0.729} & \textbf{0.901} \\
\bottomrule
\end{tabular}
\end{table}

\subsection{Effect of Post-processing}
\label{sec:supp_raw}
We report the raw results of all methods, before any post-processing, next to their post-processed results.

\noindent \textbf{Post-processing has little effect on IoU.}
From \cref{tab:raw_vs_post}, post-processing changes IoU by at most 0.5 points for every method and benchmark. \textbf{Without any post-processing, \method{} still achieves the highest IoU\texttt{@0} on all three benchmarks.} With \ltx{}, it reaches 0.875 on \crello{}, 0.755 on \lica{} and 0.743 on \prism{}, exceeding the strongest baseline by \gain{+10.9}, \gain{+5.8} and \gain{+4.7} points.

\noindent \textbf{Post-processing lowers RGB L1 for all methods.}
\emph{On color accuracy}, the color correction lowers RGB L1 for all baselines on all three benchmarks, by 24\% to 57\% without merging. On \crello{} RGB L1 reduces from 0.145 to 0.104 for \qwen{} and from 0.127 to 0.076 for LayerD. Our models benefit as well, with RGB L1 reducing from 0.074 to 0.041 for \wan{}. On \crello{}, our raw L1 is already lower than that of every baseline, with or without post-processing of the baselines.

\begin{table*}[h]
\centering
\caption{\textbf{Raw and post-processed results of all methods.} Every method is evaluated with the same code at a short side of 640\,px, before (\emph{Raw}) and after (\emph{Post-processed}) the post-processing of \cref{sec:supp_postprocessing}. All other tables report the post-processed results. Best per dataset and column in \textbf{bold}.}
\label{tab:raw_vs_post}
\scriptsize
\setlength{\tabcolsep}{4pt}
\setlength{\aboverulesep}{0pt}
\setlength{\belowrulesep}{0pt}
\renewcommand{\arraystretch}{1.12}
\begin{tabular}{@{}l cc cc c cc cc@{}}
\toprule
 & \multicolumn{4}{c}{Raw} & & \multicolumn{4}{c}{Post-processed} \\
\cmidrule(lr){2-5}\cmidrule(l){7-10}
 & \multicolumn{2}{c}{IoU $\uparrow$} & \multicolumn{2}{c}{L1 $\downarrow$} & & \multicolumn{2}{c}{IoU $\uparrow$} & \multicolumn{2}{c}{L1 $\downarrow$} \\
\cmidrule(lr){2-3}\cmidrule(lr){4-5}\cmidrule(lr){7-8}\cmidrule(l){9-10}
Method & @0 & @5 & @0 & @5 & & @0 & @5 & @0 & @5 \\[-1pt]
\midrule
\multicolumn{10}{@{}l}{\textit{\crello{}}} \\
LayerD~\cite{layerd}            & 0.766 & 0.910 & 0.127 & 0.058 & & 0.771 & 0.907 & 0.076 & 0.040 \\
\qwen{}~\cite{qwen_layered}     & 0.707 & 0.867 & 0.145 & 0.075 & & 0.710 & 0.863 & 0.104 & 0.055 \\
Stable-Layers~\cite{stablelayers} & 0.697 & 0.856 & 0.165 & 0.095 & & 0.696 & 0.852 & 0.089 & 0.052 \\
\rowcolor{oursrow}
Ours (\wan{})                   & 0.850 & 0.927 & 0.074 & 0.042 & & 0.850 & 0.927 & 0.041 & 0.028 \\
\rowcolor{oursrow}
Ours (\ltx{})                   & \textbf{0.875} & \textbf{0.935} & \textbf{0.065} & \textbf{0.038} & & \textbf{0.874} & \textbf{0.936} & \textbf{0.036} & \textbf{0.025} \\
\midrule
\multicolumn{10}{@{}l}{\textit{\lica{}, zero-shot}} \\
LayerD~\cite{layerd}            & 0.697 & 0.881 & 0.129 & 0.064 & & 0.700 & 0.878 & 0.081 & 0.045 \\
\qwen{}~\cite{qwen_layered}     & 0.589 & 0.811 & 0.172 & 0.083 & & 0.591 & 0.811 & 0.131 & 0.066 \\
Stable-Layers~\cite{stablelayers} & 0.605 & 0.819 & 0.180 & 0.094 & & 0.604 & 0.821 & 0.115 & 0.061 \\
\rowcolor{oursrow}
Ours (\wan{})                   & 0.743 & \textbf{0.885} & 0.109 & 0.050 & & 0.742 & 0.884 & 0.070 & 0.037 \\
\rowcolor{oursrow}
Ours (\ltx{})                   & \textbf{0.755} & \textbf{0.885} & \textbf{0.102} & \textbf{0.047} & & \textbf{0.755} & \textbf{0.885} & \textbf{0.066} & \textbf{0.036} \\
\midrule
\multicolumn{10}{@{}l}{\textit{\prism{}, zero-shot}} \\
LayerD~\cite{layerd}            & 0.642 & 0.884 & \textbf{0.112} & 0.064 & & 0.645 & 0.879 & 0.054 & \textbf{0.030} \\
\qwen{}~\cite{qwen_layered}     & 0.690 & 0.873 & 0.114 & 0.067 & & 0.691 & 0.869 & 0.064 & 0.042 \\
Stable-Layers~\cite{stablelayers} & 0.696 & 0.881 & 0.118 & 0.075 & & 0.695 & 0.878 & 0.051 & 0.036 \\
\rowcolor{oursrow}
Ours (\wan{})                   & 0.729 & 0.902 & 0.129 & 0.067 & & 0.729 & 0.901 & \textbf{0.048} & 0.033 \\
\rowcolor{oursrow}
Ours (\ltx{})                   & \textbf{0.743} & \textbf{0.908} & 0.125 & \textbf{0.063} & & \textbf{0.742} & \textbf{0.905} & \textbf{0.048} & 0.032 \\
\bottomrule
\end{tabular}
\end{table*}
\clearpage
\subsection{Effect of Guidance}
\label{sec:supp_guidance}
We compare sampling without classifier-free guidance (guidance scale 1) and with a guidance scale of 2 for our \wan{} model.

\noindent \textbf{Guidance does not improve the layers.}
From \cref{tab:guidance}, both settings reach the same IoU\texttt{@0} of \gain{0.850} on \crello{}. On \lica{} and \prism{}, guidance 2 trails guidance 1 by 0.5 points at IoU\texttt{@0} (0.737 vs.\ 0.742 and 0.724 vs.\ 0.729). \emph{On color accuracy}, RGB L1 does not improve on any benchmark.

\noindent \textbf{Guidance 1 matches the quality of guidance 2 at half the sampling cost.}
Guidance 2 runs the model twice per denoising step, once with and once without the condition. We observe the same trend with \ltx{}, and therefore use guidance 1 for both models.

\begin{table}[h]
\centering
\caption{\textbf{Effect of guidance} for our \wan{} model on \crello{}, \lica{} and \prism{}. Best per dataset and column in \textbf{bold}.}
\label{tab:guidance}
\scriptsize
\setlength{\tabcolsep}{4pt}
\setlength{\aboverulesep}{0pt}
\setlength{\belowrulesep}{0pt}
\renewcommand{\arraystretch}{1.12}
\begin{tabular}{@{}ll cc cc@{}}
\toprule
 & & \multicolumn{2}{c}{IoU $\uparrow$} & \multicolumn{2}{c}{L1 $\downarrow$} \\
\cmidrule(lr){3-4}\cmidrule(l){5-6}
Dataset & Guidance & @0 & @5 & @0 & @5 \\[-1pt]
\midrule
\rowcolor{oursrow}
\crello{} & 1 (ours) & \textbf{0.850} & \textbf{0.927} & \textbf{0.041} & \textbf{0.028} \\
\crello{} & 2 & \textbf{0.850} & 0.925 & \textbf{0.041} & \textbf{0.028} \\
\midrule
\rowcolor{oursrow}
\lica{} & 1 (ours) & \textbf{0.742} & \textbf{0.884} & \textbf{0.070} & \textbf{0.037} \\
\lica{} & 2 & 0.737 & 0.878 & 0.071 & 0.038 \\
\midrule
\rowcolor{oursrow}
\prism{} & 1 (ours) & \textbf{0.729} & \textbf{0.901} & \textbf{0.048} & \textbf{0.033} \\
\prism{} & 2 & 0.724 & 0.896 & 0.050 & \textbf{0.033} \\
\bottomrule
\end{tabular}
\end{table}
\subsection{Effect of Resolution}
\label{sec:supp_resolution}

In our main comparison, \qwen{} runs at its default resolution of 0.4\,MP and our models at 0.9\,MP. We test whether a higher resolution changes this comparison, by running all three models at 1\,MP on \lica{}.

\noindent \textbf{A higher resolution barely affects IoU.}
From \cref{tab:resolution}, running at 1\,MP improves IoU\texttt{@0} by only 1.3 points for \qwen{} (0.605 vs.\ 0.591). Our models change by 0.1 points with \wan{} and by 1.1 points with \ltx{}. \textbf{At 1\,MP, \method{} still exceeds \qwen{} by \gain{+13.9} points with \wan{} and \gain{+16.2} points with \ltx{}.}

\begin{figure}[h]
    \centering
    \includegraphics[width=0.5\linewidth]{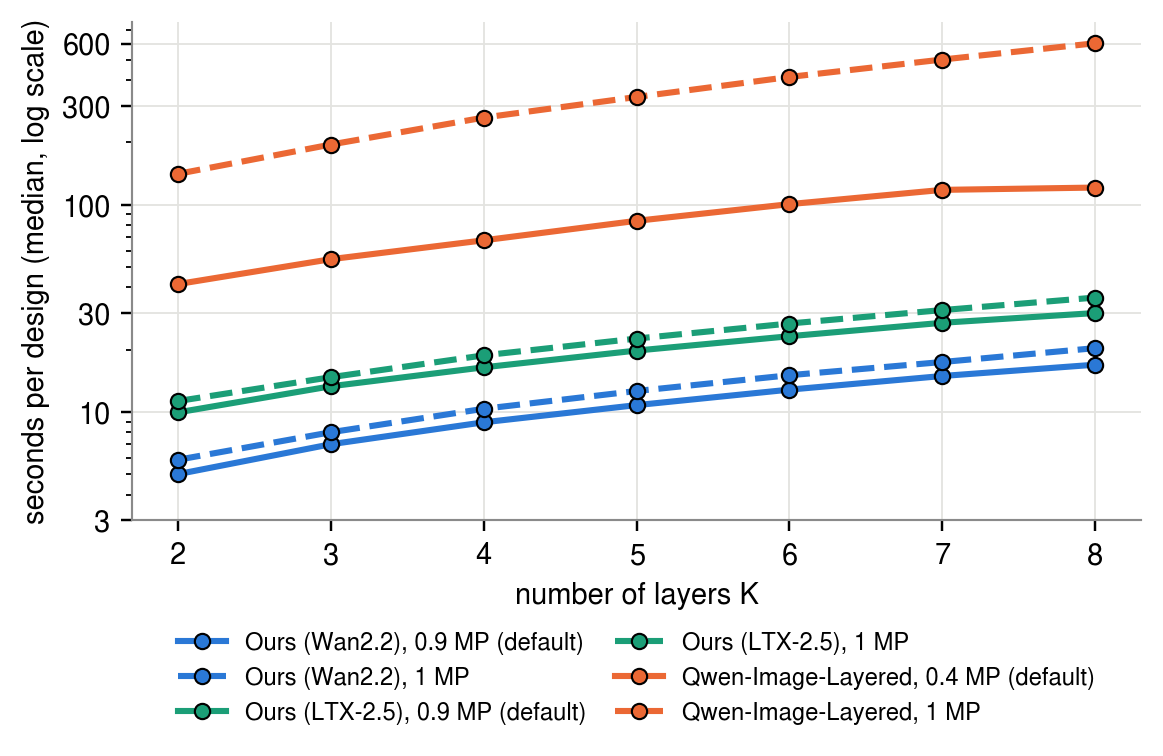}
    \caption{\textbf{Inference time by number of layers $K$}, in median seconds per design on a log scale. Solid lines show each model's default resolution and dashed lines 1\,MP. At matched resolution, \qwen{} is far slower than our models for every $K$.}
    \label{fig:resolution}
\end{figure}

\noindent \textbf{The speed gap is larger at matched resolution.}
Our default resolution of 0.9\,MP is already close to 1\,MP, while the default of \qwen{} uses less than half as many pixels. At 1\,MP, \qwen{} takes 234.5\,s per design, while our models take only \gain{9.2\,s} and \gain{16.9\,s}. \textbf{At matched resolution, \method{} is thus 13.9$\times$ and 25.5$\times$ faster than \qwen{}.}
The gap holds for every number of layers (\cref{fig:resolution}).

\begin{table}[h]
\centering
\caption{\textbf{Effect of inference resolution} on \lica{}. \emph{Default} is the setting of our main comparison. Time is the median number of seconds per design. Best in \textbf{bold}.}
\label{tab:resolution}
\scriptsize
\setlength{\tabcolsep}{4pt}
\setlength{\aboverulesep}{0pt}
\setlength{\belowrulesep}{0pt}
\renewcommand{\arraystretch}{1.12}
\begin{tabular}{@{}ll cc cc c@{}}
\toprule
 & & \multicolumn{2}{c}{IoU $\uparrow$} & \multicolumn{2}{c}{L1 $\downarrow$} & \\
\cmidrule(lr){3-4}\cmidrule(lr){5-6}
Method & Resolution & @0 & @5 & @0 & @5 & Time (s) $\downarrow$ \\[-1pt]
\midrule
\qwen{}~\cite{qwen_layered} & 0.4\,MP (default) & 0.591 & 0.811 & 0.131 & 0.066 & 62.1 \\
\qwen{}~\cite{qwen_layered} & 1\,MP             & 0.605 & 0.830 & 0.137 & 0.061 & 234.5 \\
\midrule
\rowcolor{oursrow}
Ours (\wan{}) & 0.9\,MP (default) & 0.742 & 0.884 & 0.070 & 0.037 & \textbf{8.0} \\
\rowcolor{oursrow}
Ours (\wan{}) & 1\,MP             & 0.744 & 0.885 & 0.071 & 0.038 & 9.2 \\
\midrule
\rowcolor{oursrow}
Ours (\ltx{}) & 0.9\,MP (default) & 0.755 & 0.885 & \textbf{0.066} & 0.036 & 14.9 \\
\rowcolor{oursrow}
Ours (\ltx{}) & 1\,MP             & \textbf{0.766} & \textbf{0.890} & 0.067 & \textbf{0.035} & 16.9 \\
\bottomrule
\end{tabular}
\end{table}

\FloatBarrier

\subsection{Performance Across Merge Levels}
\label{sec:supp_merges}
We report intermediate merge levels on the two zero-shot benchmarks, \lica{} and \prism{}, which no method was trained on.

\noindent \textbf{\method{} leads at every merge level.}
From \cref{tab:merges}, our models achieve the highest IoU at all six merge levels on both benchmarks, with \ltx{} first and \wan{} second throughout. On \lica{}, \ltx{} exceeds the strongest baseline by \gain{+5.5} points without merging (0.755 vs.\ 0.700) and by \gain{+0.7} points with five merges (0.885 vs.\ 0.878). On \prism{}, the gap is \gain{+4.7} points without merging (0.742 vs.\ 0.695) and \gain{+2.6} points with five merges (0.905 vs.\ 0.879). \textbf{The gap is largest when no merging is allowed}, where every element must be in exactly the right layer.

\noindent \textbf{Color accuracy holds across merge levels.}
\emph{On color accuracy}, our models have the lowest RGB L1 at every merge level on \lica{}. With \ltx{}, RGB L1 is \gain{18.5\%} lower than the strongest baseline without merging and \gain{19.2\%} lower with five merges. On \prism{}, our models have the lowest RGB L1 for up to two merges and remain comparable to LayerD with more merges.

\begin{table*}[h]
\centering
\caption{\textbf{Zero-shot layer decomposition at every merge level.} IoU and RGB L1 after 0 to 5 merges on \lica{} and \prism{}, for the methods of our main comparison. All methods are evaluated at a short side of 640\,px after the same post-processing. Best in \textbf{bold}, second \underline{underlined}, per benchmark.}
\label{tab:merges}
\scriptsize
\setlength{\tabcolsep}{4pt}
\setlength{\aboverulesep}{0pt}
\setlength{\belowrulesep}{0pt}
\renewcommand{\arraystretch}{1.12}
\begin{tabular}{@{}l cccccc c cccccc@{}}
\toprule
 & \multicolumn{6}{c}{IoU $\uparrow$} & & \multicolumn{6}{c}{L1 $\downarrow$} \\
\cmidrule(lr){2-7}\cmidrule(l){9-14}
Method & @0 & @1 & @2 & @3 & @4 & @5 & & @0 & @1 & @2 & @3 & @4 & @5 \\[-1pt]
\midrule
\multicolumn{14}{@{}l}{\textit{\lica{}, zero-shot}} \\
LayerD~\cite{layerd}              & 0.700 & 0.775 & 0.830 & 0.855 & 0.871 & 0.878 & & 0.081 & 0.063 & 0.053 & 0.048 & 0.046 & 0.045 \\
\qwen{}~\cite{qwen_layered}       & 0.591 & 0.661 & 0.753 & 0.775 & 0.805 & 0.811 & & 0.131 & 0.107 & 0.084 & 0.076 & 0.069 & 0.066 \\
Stable-Layers~\cite{stablelayers} & 0.604 & 0.675 & 0.762 & 0.782 & 0.813 & 0.821 & & 0.115 & 0.097 & 0.076 & 0.070 & 0.063 & 0.061 \\
\rowcolor{oursrow}
Ours (\wan{})  & \underline{0.742} & \underline{0.799} & \underline{0.846} & \underline{0.864} & \underline{0.878} & \underline{0.884} & & \underline{0.070} & \underline{0.056} & \underline{0.046} & \underline{0.041} & \underline{0.039} & \underline{0.037} \\
\rowcolor{oursrow}
Ours (\ltx{})  & \textbf{0.755} & \textbf{0.807} & \textbf{0.856} & \textbf{0.870} & \textbf{0.882} & \textbf{0.885} & & \textbf{0.066} & \textbf{0.052} & \textbf{0.042} & \textbf{0.039} & \textbf{0.037} & \textbf{0.036} \\
\midrule
\multicolumn{14}{@{}l}{\textit{\prism{}, zero-shot}} \\
LayerD~\cite{layerd}              & 0.645 & 0.755 & 0.822 & 0.858 & 0.873 & 0.879 & & 0.054 & 0.044 & \underline{0.038} & \textbf{0.032} & \textbf{0.030} & \textbf{0.030} \\
\qwen{}~\cite{qwen_layered}       & 0.691 & 0.751 & 0.841 & 0.850 & 0.867 & 0.869 & & 0.064 & 0.057 & 0.045 & 0.044 & 0.042 & 0.042 \\
Stable-Layers~\cite{stablelayers} & 0.695 & 0.752 & 0.848 & 0.857 & 0.877 & 0.878 & & \underline{0.051} & 0.047 & 0.039 & 0.039 & 0.037 & 0.036 \\
\rowcolor{oursrow}
Ours (\wan{})  & \underline{0.729} & \underline{0.788} & \underline{0.862} & \underline{0.882} & \underline{0.896} & \underline{0.901} & & \textbf{0.048} & \textbf{0.042} & \textbf{0.036} & \underline{0.035} & \underline{0.033} & 0.033 \\
\rowcolor{oursrow}
Ours (\ltx{})  & \textbf{0.742} & \textbf{0.797} & \textbf{0.871} & \textbf{0.885} & \textbf{0.902} & \textbf{0.905} & & \textbf{0.048} & \underline{0.043} & \textbf{0.036} & \underline{0.035} & \underline{0.033} & \underline{0.032} \\
\bottomrule
\end{tabular}
\end{table*}

\clearpage
\section{Extending to New Domains}
\label{sec:supp_new_domains}
Our models are trained only on graphic designs. We test whether the same recipe extends to a different domain when a small amount of data from that domain is added. We evaluate on two domains. DreamLayer~\cite{dreamlayer} contains generated natural scenes with an opaque background and two or three RGBA foreground layers at $1024^2$. We use 1{,}000 images for training and a separate 1{,}000 images for testing. MuLAn~\cite{mulan} decomposes COCO~\cite{coco} images into an inpainted background and one RGBA layer per object instance. We test on the 658 annotated COCO \texttt{val2017} images and train on 1{,}000 images from COCO \texttt{train2017}, disjoint from the test set. We follow the same evaluation protocol as LayerD~\cite{layerd}. For reference, we also fine-tune \qwen{} with a LoRA on the same 1K images, for the same 2{,}500 steps at batch size 16.

\begin{figure}[h]
    \centering
    \includegraphics[width=0.85\linewidth]{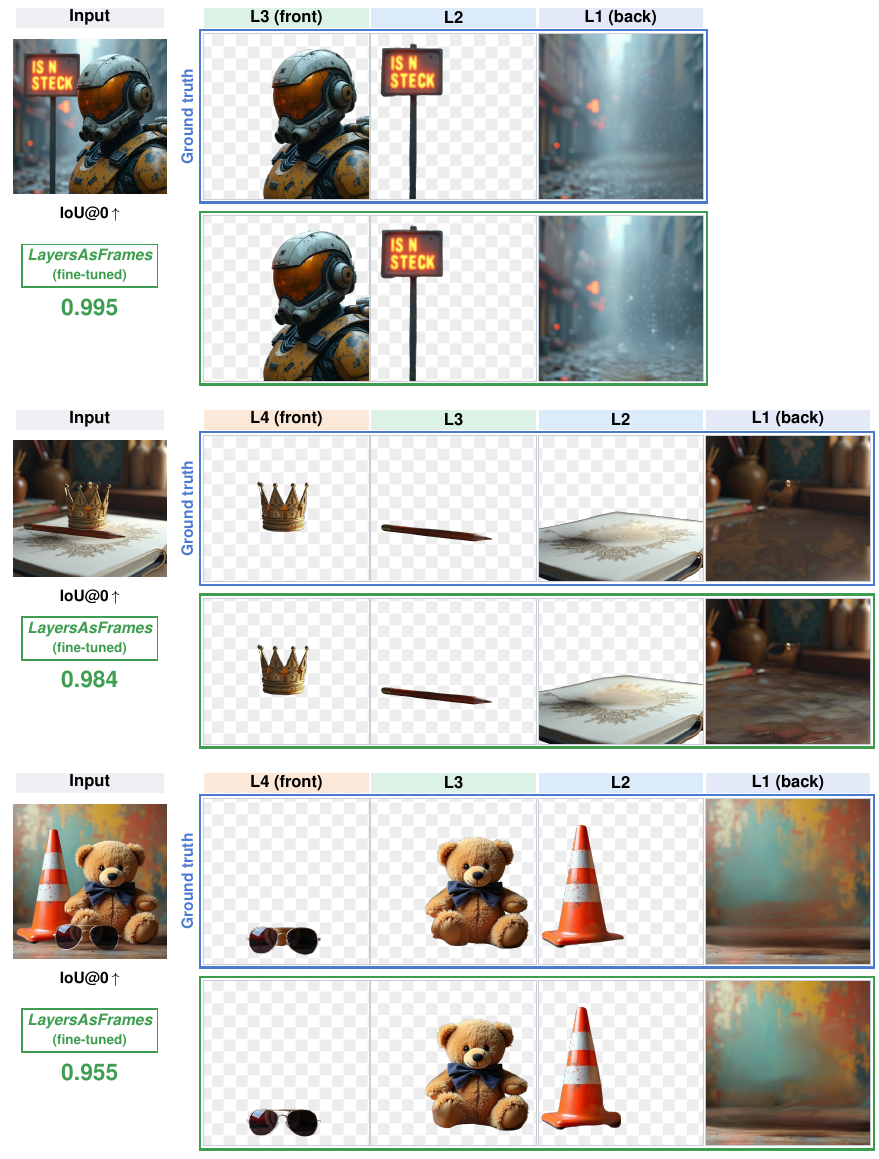}
    \caption{\textbf{Decomposition of generated natural scenes} from DreamLayer~\cite{dreamlayer}. After 2{,}500 further steps on DreamLayer, our \wan{} model recovers each object and the background as separate layers.}
    \label{fig:dreamlayer}
\end{figure}

\begin{figure}[h]
    \centering
    \includegraphics[width=0.85\linewidth]{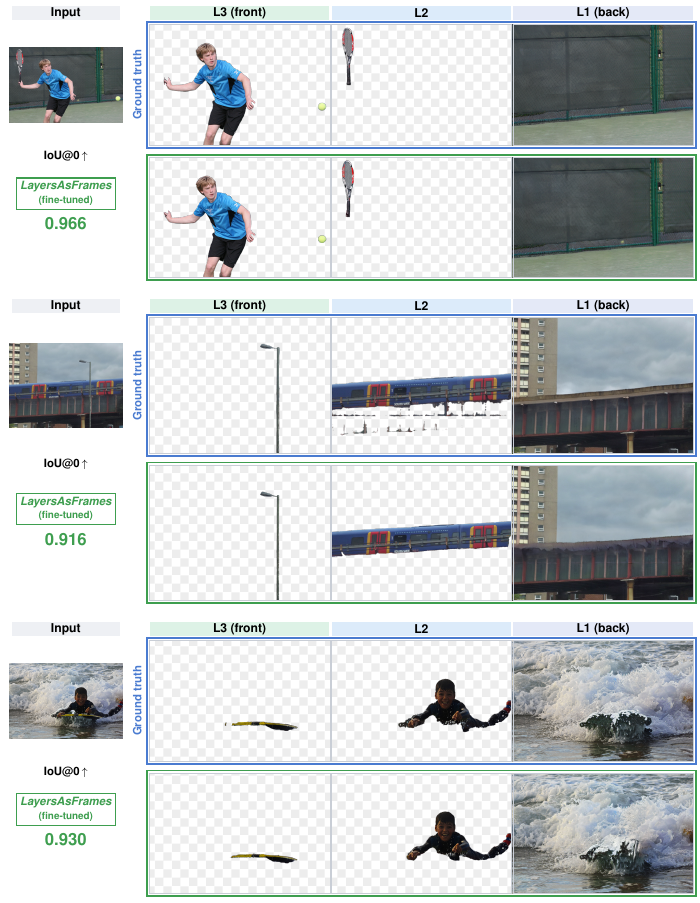}
    \caption{\textbf{Decomposition of natural images} from MuLAn~\cite{mulan}. After 2{,}500 further steps on 1{,}000 MuLAn images, our \wan{} model separates people and objects into their own layers and completes the background behind them.}
    \label{fig:mulan}
\end{figure}

\noindent \textbf{Limited data and training are enough for a new domain.}
We fine-tune our \wan{} model on each dataset for only 2{,}500 further steps, using the same training recipe as for designs. From \cref{tab:new_domains}, with only 1K images it reaches an IoU\texttt{@0} of \gain{0.918} and an IoU\texttt{@5} of \gain{0.972} on DreamLayer (\cref{fig:dreamlayer}). On MuLAn, 1K images give an IoU\texttt{@0} of \gain{0.807} and an IoU\texttt{@5} of \gain{0.939}. The fine-tuned model separates people and objects and completes the background behind them (\cref{fig:mulan}).

\noindent \textbf{\method{} is on par with or better than \qwen{}, with far less layered data.}
\qwen{} is pretrained on large-scale proprietary layered data, while our model has seen only 19.3K \crello{} designs before fine-tuning. With the same 1K images and the same training budget, our model is on par with the fine-tuned \qwen{} on DreamLayer, with an IoU\texttt{@0} within 1.5 points (0.918 vs.\ 0.934), a slightly higher IoU\texttt{@5} (0.972 vs.\ 0.969) and the same RGB L1. On MuLAn, it exceeds \qwen{} by \gain{+2.2} points at IoU\texttt{@0} (0.807 vs.\ 0.785) and by \gain{+2.4} points at IoU\texttt{@5} (0.939 vs.\ 0.915), and lowers RGB L1 by \gain{20.2\%}. Our model is also much cheaper to fine-tune. On a single GPU, fine-tuning takes about 5 hours for \wan{} and about 26 hours for \qwen{} on either dataset, therefore, a speedup of about \gain{$5\times$}. \textbf{Overall, a small amount of in-domain data and a short fine-tuning are enough to extend \method{} to a new domain, with no change to the architecture or the clip layout.}

\begin{table}[h]
\centering
\caption{\textbf{Extending to new domains.} DreamLayer results are on 1{,}000 held-out test images and MuLAn results on 658 COCO \texttt{val2017} images. Both models are fine-tuned for 2{,}500 steps at batch size 16 on the same 1K images. \qwen{} is pretrained on large-scale proprietary layered data. Best in \textbf{bold}.}
\label{tab:new_domains}
\scriptsize
\setlength{\tabcolsep}{4pt}
\setlength{\aboverulesep}{0pt}
\setlength{\belowrulesep}{0pt}
\renewcommand{\arraystretch}{1.12}
\begin{tabular}{@{}l cc cc@{}}
\toprule
 & \multicolumn{2}{c}{IoU $\uparrow$} & \multicolumn{2}{c}{L1 $\downarrow$} \\
\cmidrule(lr){2-3}\cmidrule(l){4-5}
Method & @0 & @5 & @0 & @5 \\[-1pt]
\midrule
\multicolumn{5}{@{}l}{\textit{DreamLayer, generated natural scenes}} \\
\qwen{}~\cite{qwen_layered} + LoRA  & \textbf{0.934} & 0.969 & \textbf{0.011} & \textbf{0.010} \\
\rowcolor{oursrow}
Ours (\wan{})                       & 0.918 & \textbf{0.972} & \textbf{0.011} & \textbf{0.010} \\
\midrule
\multicolumn{5}{@{}l}{\textit{MuLAn, natural images}} \\
\qwen{}~\cite{qwen_layered} + LoRA  & 0.785 & 0.915 & 0.034 & 0.023 \\
\rowcolor{oursrow}
Ours (\wan{})                       & \textbf{0.807} & \textbf{0.939} & \textbf{0.027} & \textbf{0.021} \\
\bottomrule
\end{tabular}
\end{table}

\clearpage

\clearpage
\section{Additional Qualitative Results}
\label{sec:supp_qualitative}
We show additional comparisons with \qwen{}~\cite{qwen_layered}, Stable-Layers~\cite{stablelayers} and LayerD~\cite{layerd}, grouped by benchmark and by the number of layers $K$. In all figures, IoU\texttt{@0} is shown on the left, and \textcolor{red}{\textbf{red boxes}} mark layers with displaced elements.

\subsection{\crello{}}
\label{sec:supp_qual_crello}
\begin{figure}[!htbp]
    \centering
    \includegraphics[width=0.4\linewidth]{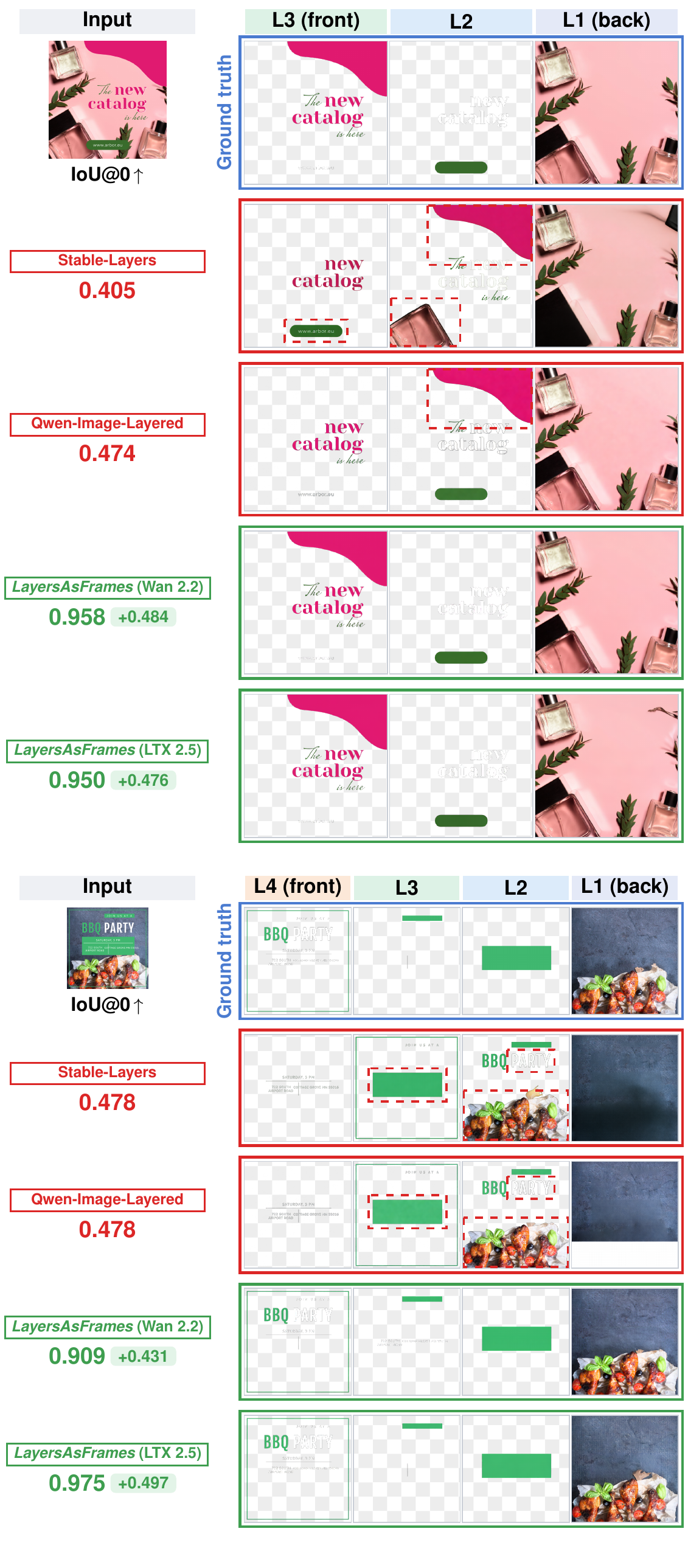}
    \caption{\textbf{Qualitative comparison on \crello{}} for designs with $K{=}3$ and $K{=}4$ layers. The baselines merge elements, misorder layers, or leave elements in the background. \method{} stays close to the ground truth with both backbones, including text and small decorations.}
    \label{fig:qual_crello_34}
\end{figure}

\begin{figure}[!htbp]
    \centering
    \includegraphics[width=\linewidth]{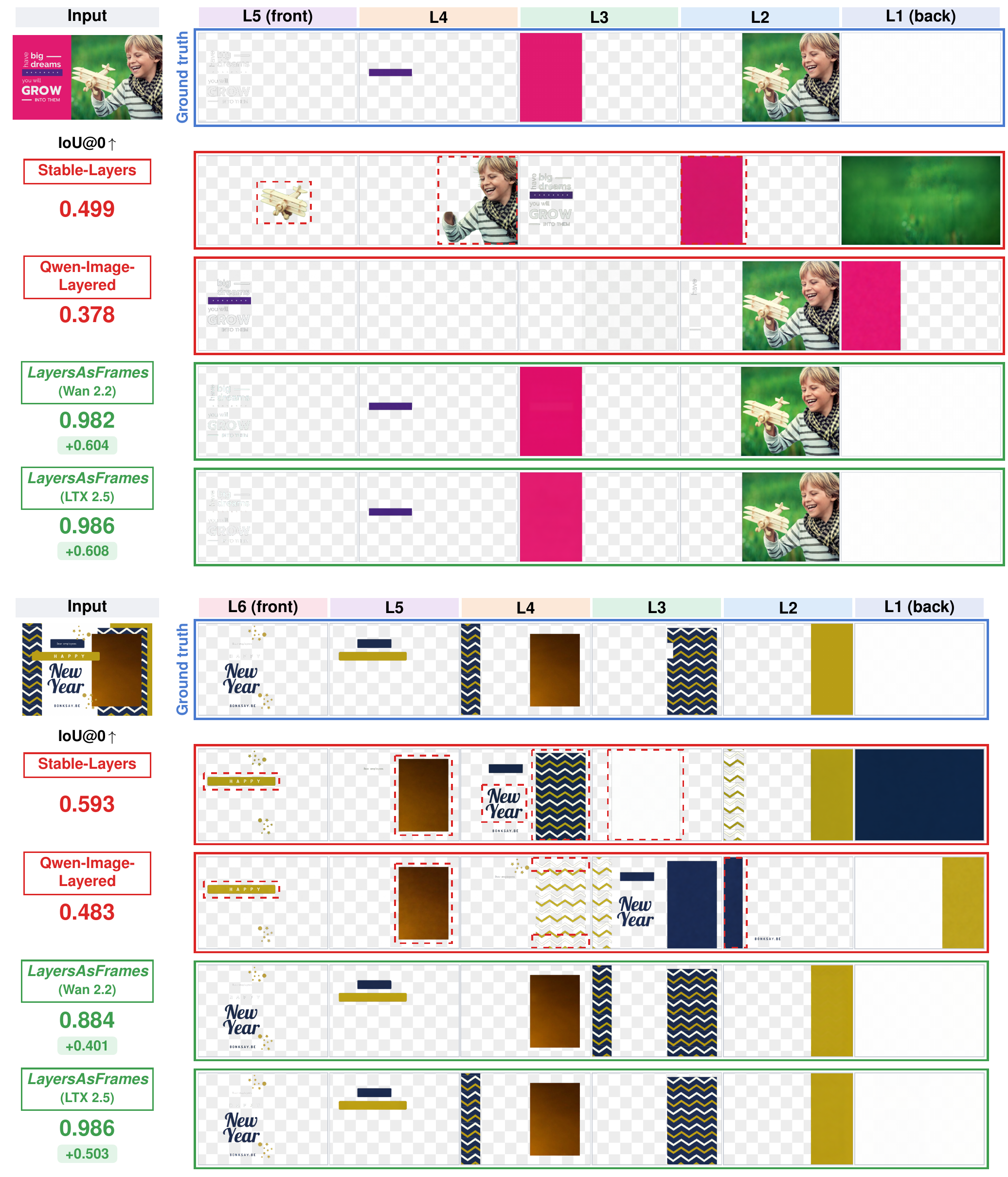}
    \caption{\textbf{Qualitative comparison on \crello{}} for designs with $K{=}5$ and $K{=}6$ layers. As $K$ grows, the baselines place more elements in the wrong layer, while \method{} keeps each element in its own layer.}
    \label{fig:qual_crello_56}
\end{figure}

\begin{figure}[!htbp]
    \centering
    \includegraphics[width=\linewidth]{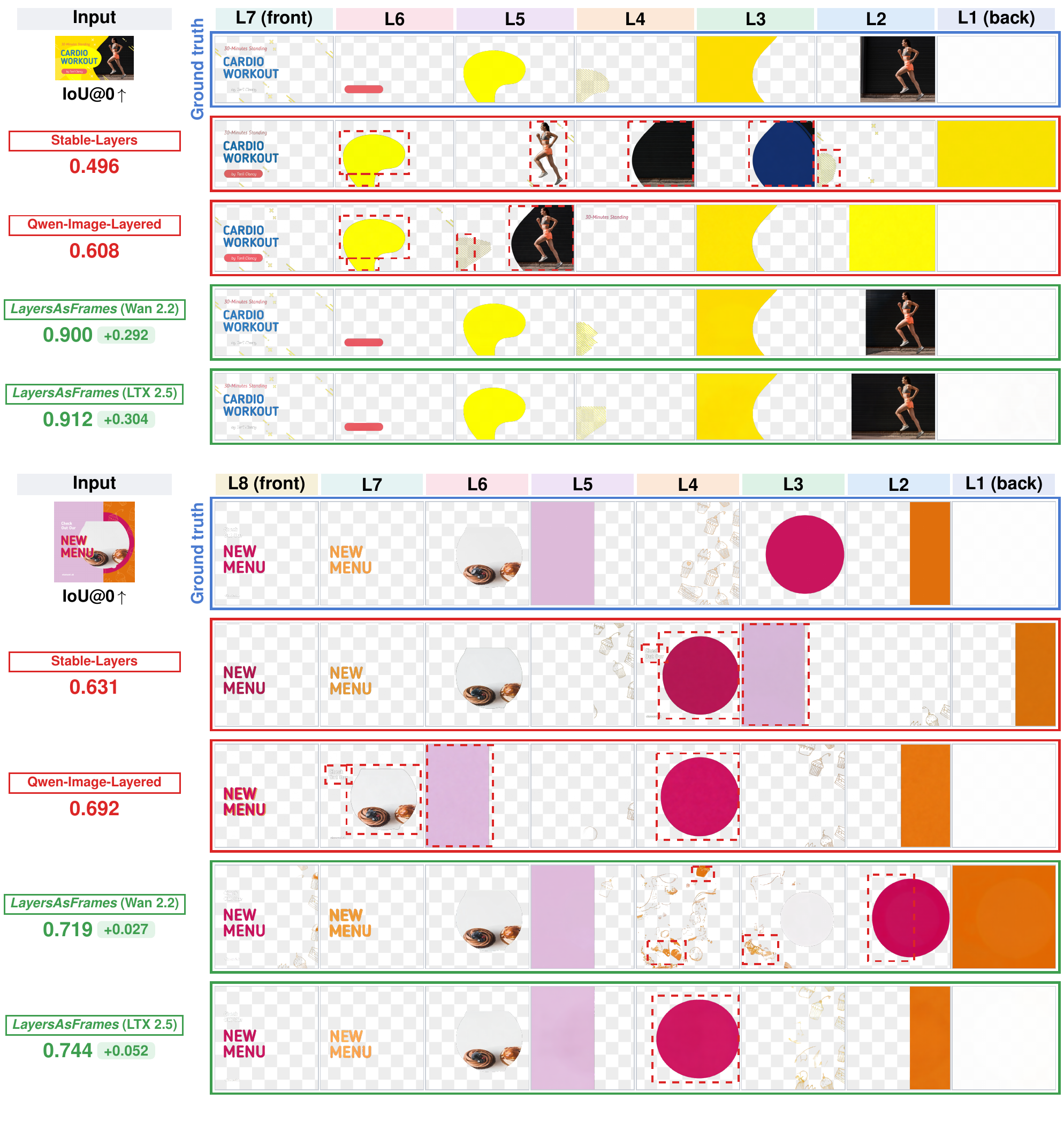}
    \caption{\textbf{Qualitative comparison on \crello{}} for designs with $K{=}7$ and $K{=}8$ layers. These are the most complex designs and make up only a small share of the training data. \method{} still separates most elements into the correct layers.}
    \label{fig:qual_crello_78}
\end{figure}

\begin{figure}[h]
    \centering
    \includegraphics[width=0.5\linewidth]{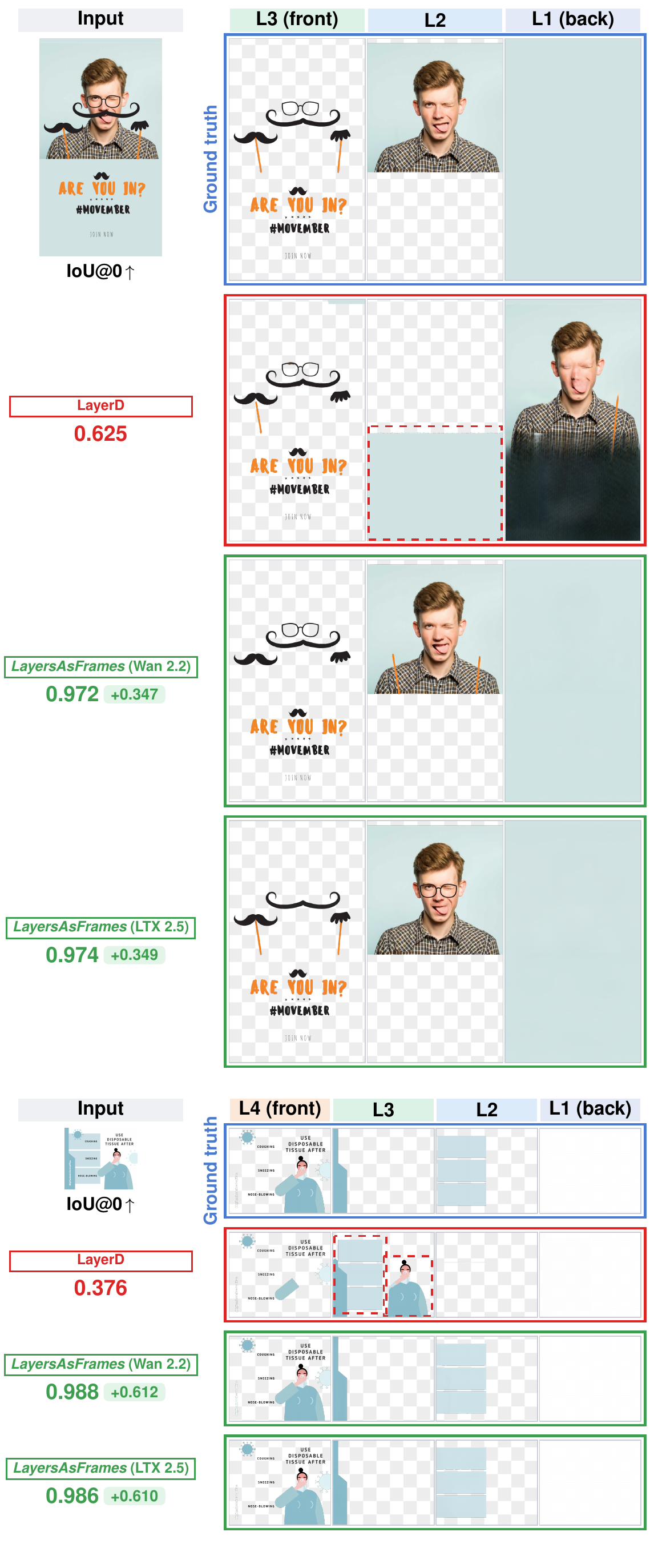}
    \caption{\textbf{Qualitative comparison with LayerD on \crello{}} for designs with $K{=}3$ and $K{=}4$ layers. LayerD extracts layers one at a time. LayerD misorders the photo and the background and leaves artifacts in the completed photo (top), and merges the panels and the figure into one layer (bottom).
    \method{} recovers the ground-truth layers with both backbones.}
    \label{fig:qual_layerd}
\end{figure}

\cref{fig:qual_crello_34,fig:qual_crello_56,fig:qual_crello_78} show designs from the \crello{} test set with increasing numbers of layers. \cref{fig:qual_layerd} adds a comparison with the iterative method LayerD.

\clearpage

\subsection{Zero-shot \lica{}}
\label{sec:supp_qual_lica}
\begin{figure}[!htbp]
    \centering
    \includegraphics[width=0.5\linewidth]{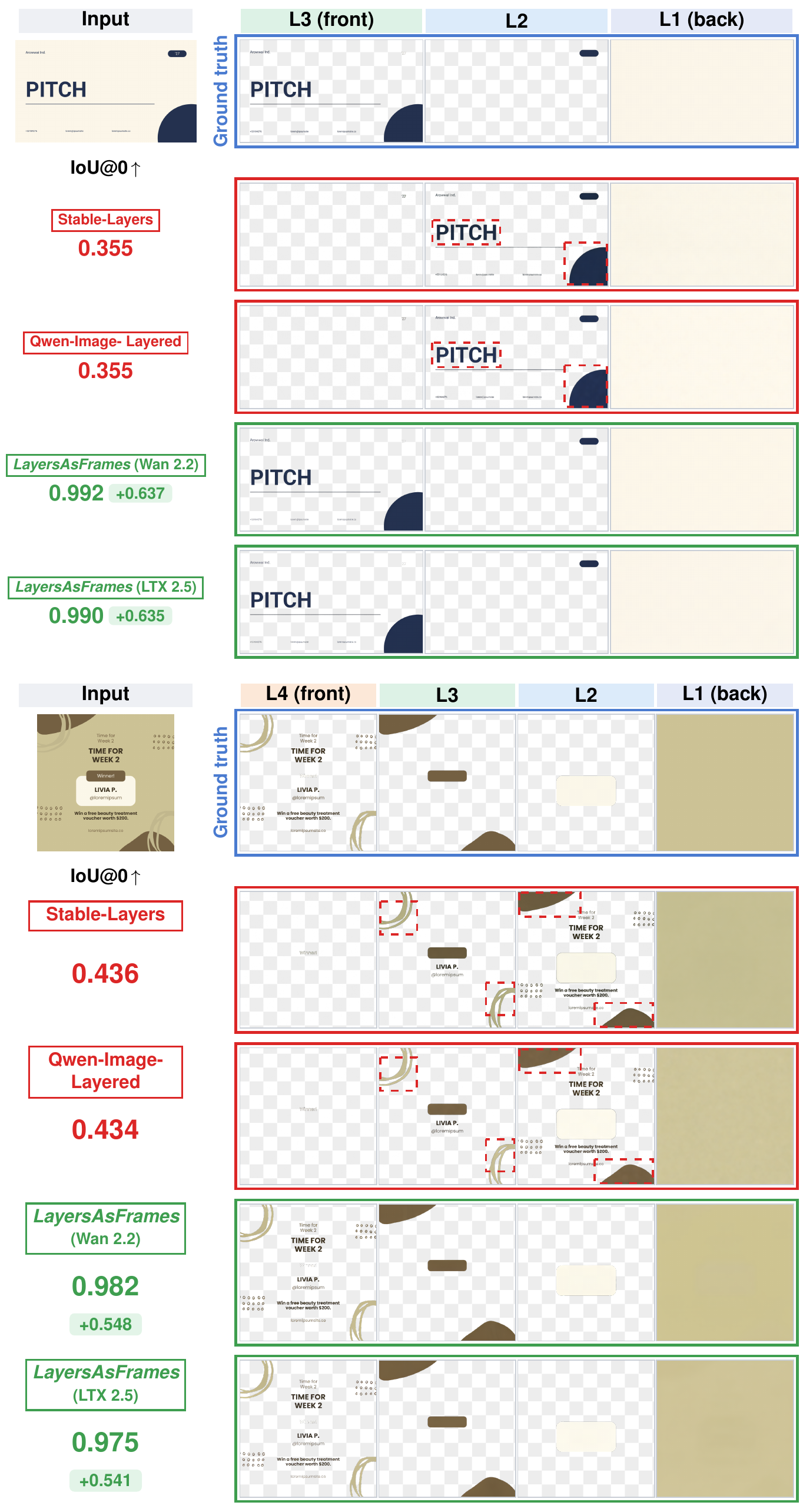}
    \caption{\textbf{Zero-shot qualitative comparison on \lica{}} for designs with $K{=}3$ and $K{=}4$ layers. \method{} recovers the ground-truth layers on templates and fonts unseen during training.}
    \label{fig:qual_lica_34}
\end{figure}

\begin{figure}[!htbp]
    \centering
    \includegraphics[width=\linewidth]{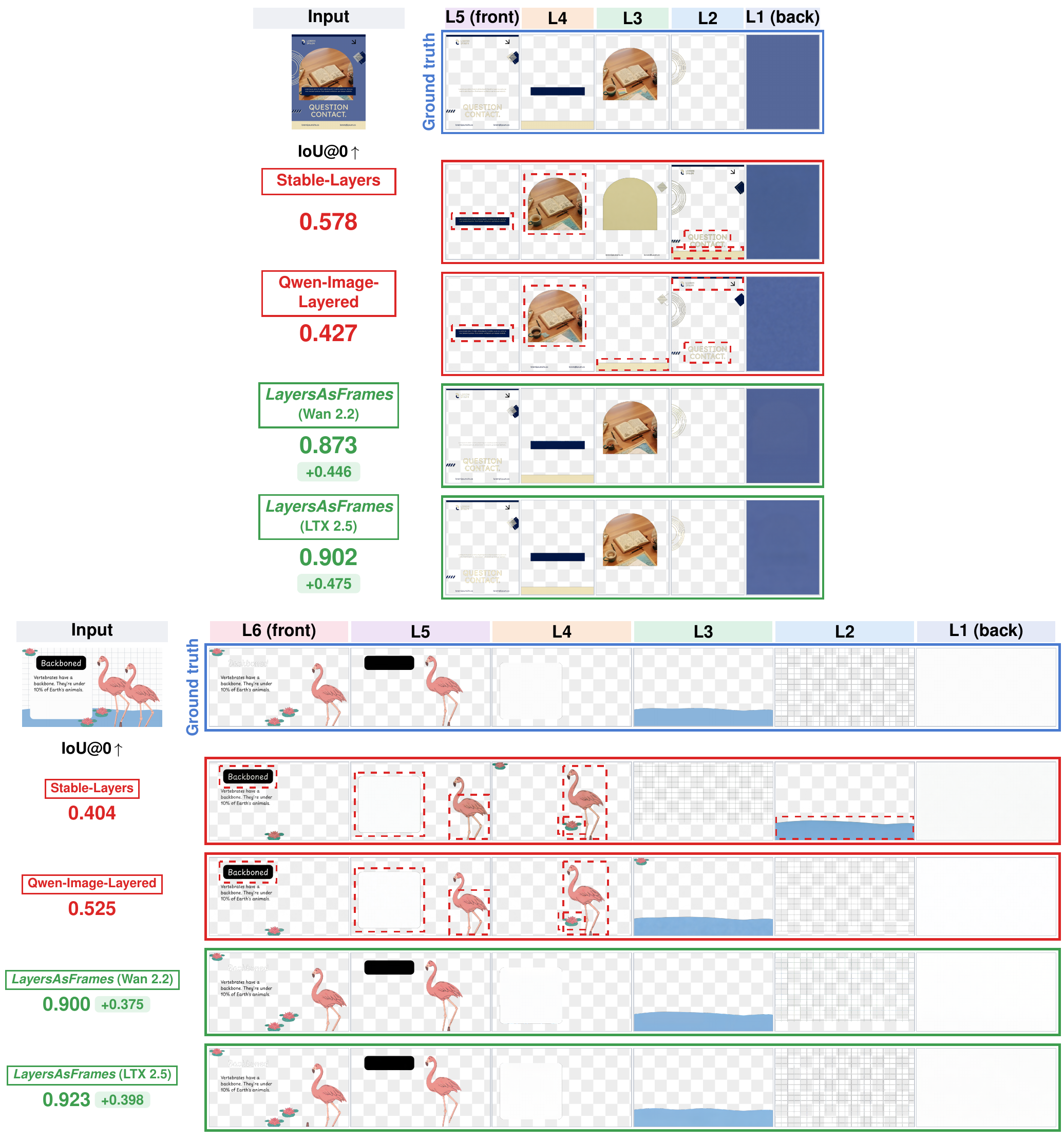}
    \caption{\textbf{Zero-shot qualitative comparison on \lica{}} for designs with $K{=}5$ and $K{=}6$ layers.}
    \label{fig:qual_lica_56}
\end{figure}

\begin{figure}[!htbp]
    \centering
    \includegraphics[width=\linewidth]{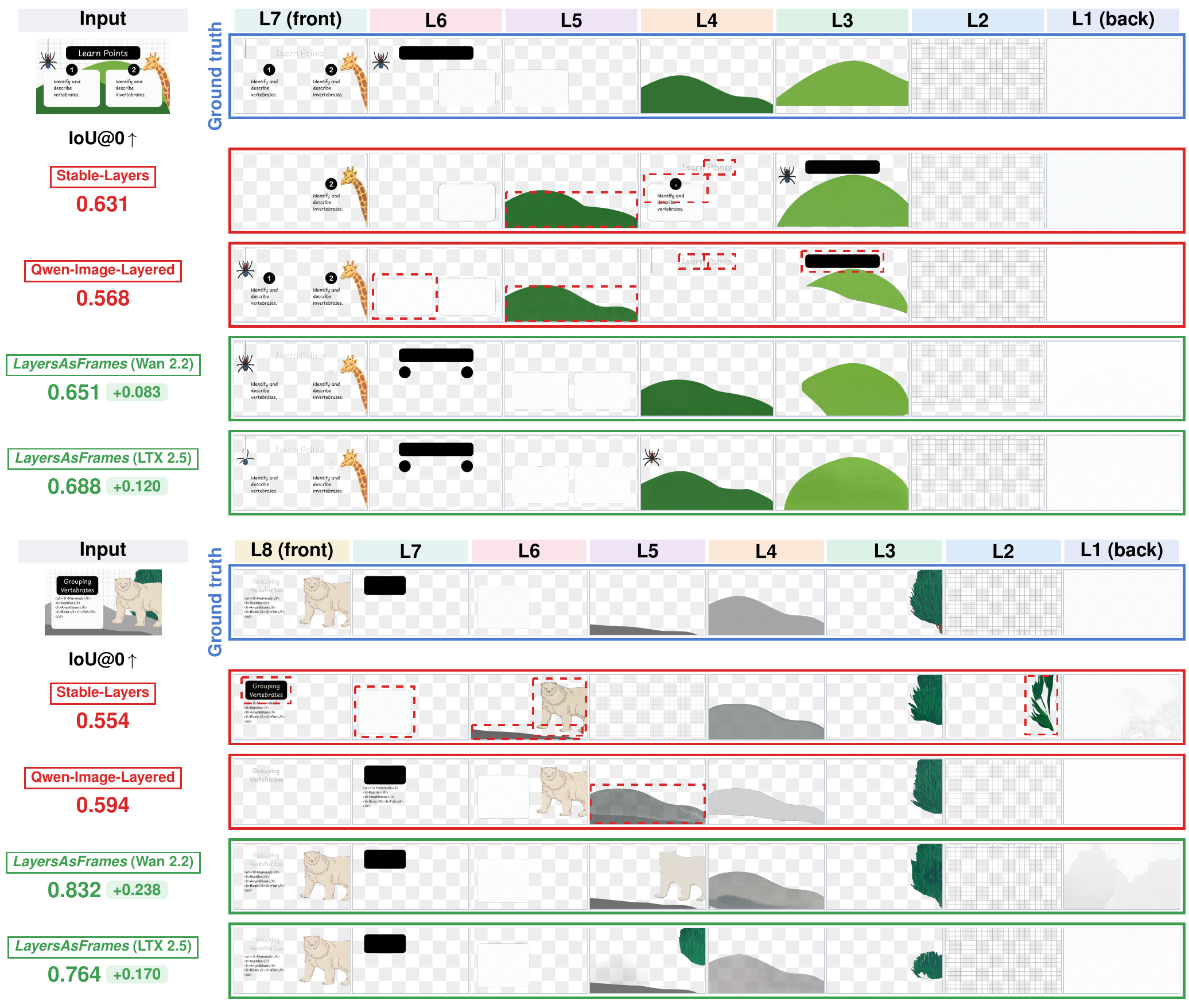}
    \caption{\textbf{Zero-shot qualitative comparison on \lica{}} for designs with $K{=}7$ and $K{=}8$ layers.}
    \label{fig:qual_lica_78}
\end{figure}

\cref{fig:qual_lica_34,fig:qual_lica_56,fig:qual_lica_78} show designs from \lica{}, which is a zero-shot benchmark for all the methods.

\clearpage

\subsection{Zero-shot \prism{}}
\label{sec:supp_qual_prism}
\begin{figure}[!htbp]
    \centering
    \includegraphics[width=0.5\linewidth]{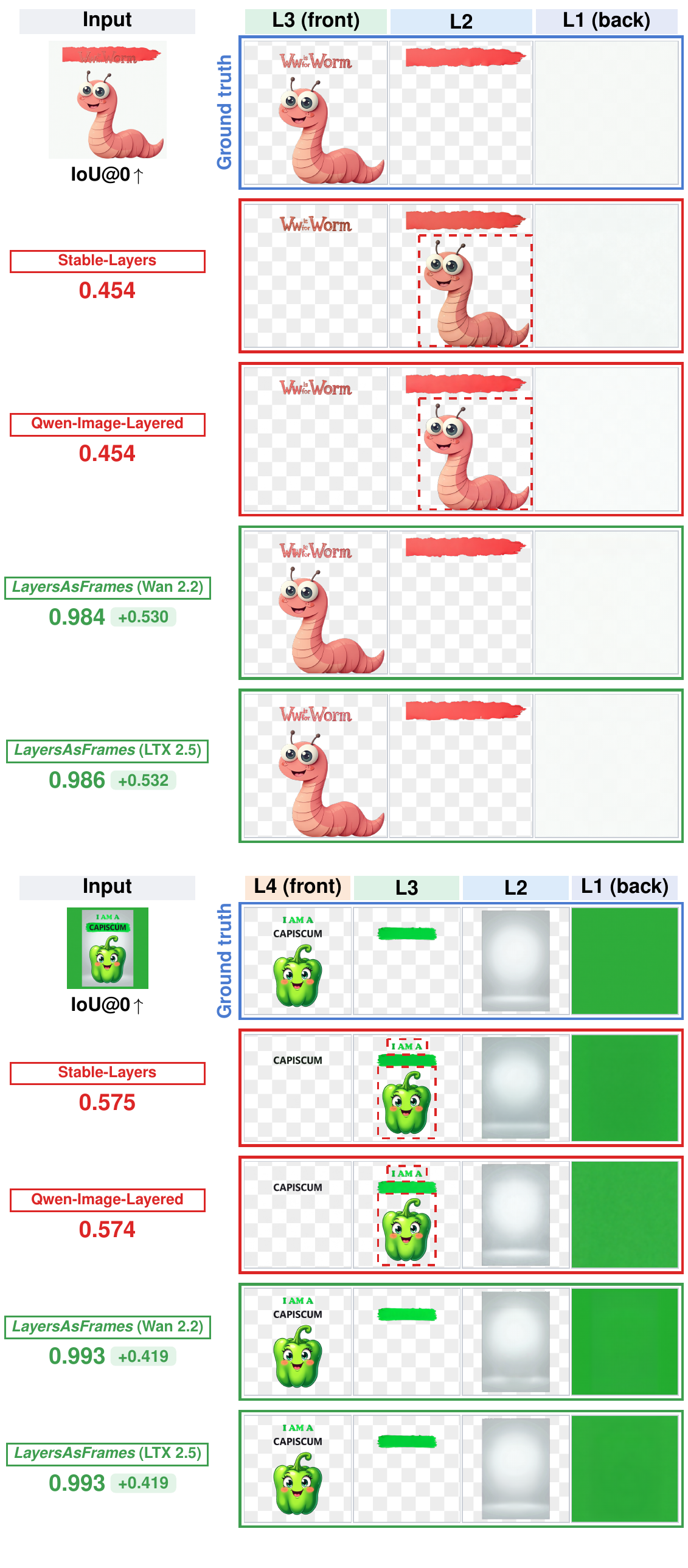}
    \caption{\textbf{Zero-shot qualitative comparison on \prism{}} for designs with $K{=}3$ and $K{=}4$ layers.}
    \label{fig:qual_prism_34}
\end{figure}

\begin{figure}[!htbp]
    \centering
    \includegraphics[width=0.75\linewidth]{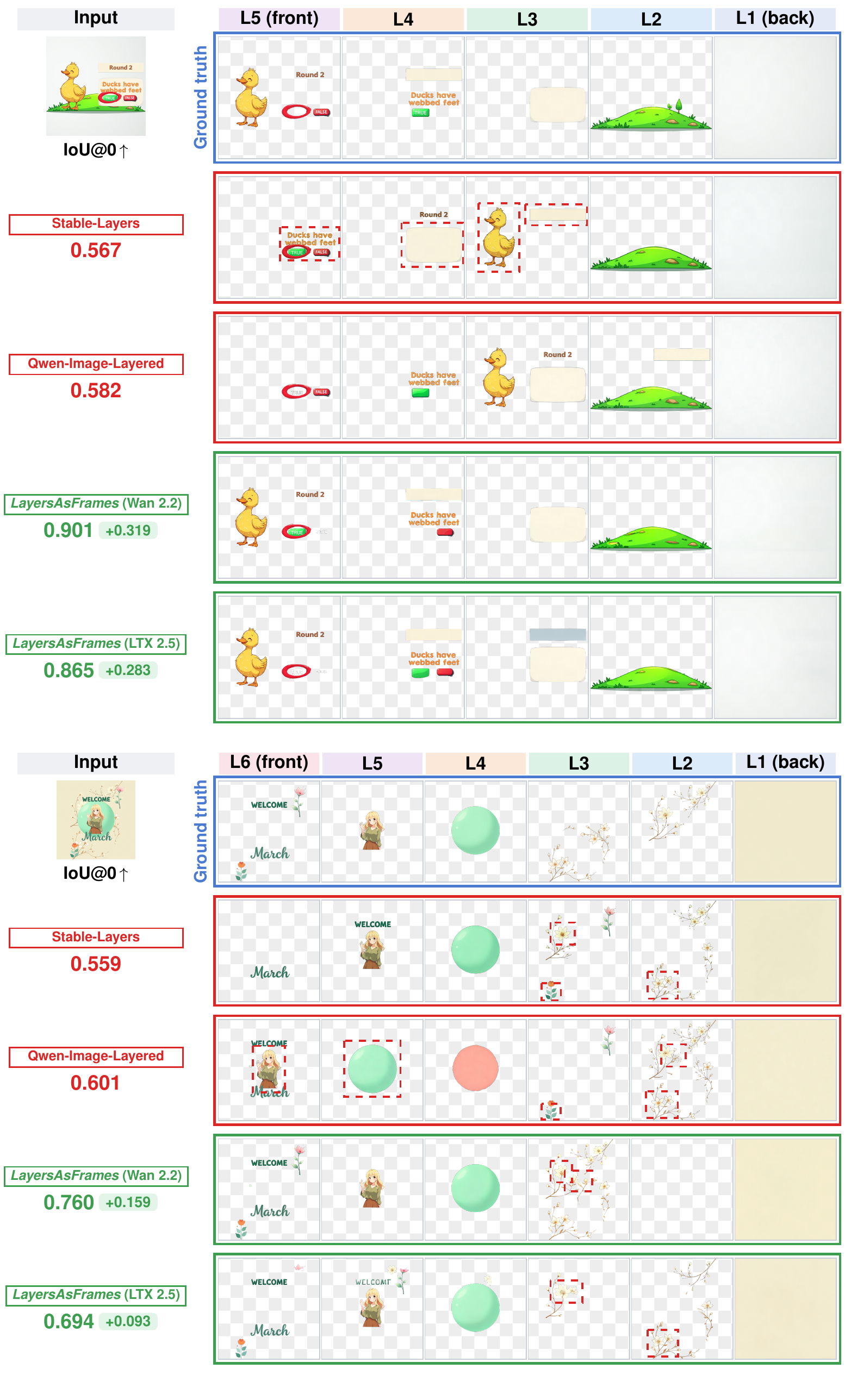}
    \caption{\textbf{Zero-shot qualitative comparison on \prism{}} for designs with $K{=}5$ and $K{=}6$ layers.}
    \label{fig:qual_prism_56}
\end{figure}

\cref{fig:qual_prism_34,fig:qual_prism_56} show designs from \prism{}, which contains generated designs in artistic styles that differ from the \crello{} training data.

\clearpage

\subsection{Varying the Number of Layers}
\label{sec:supp_wrong_k}
\begin{figure}[h]
    \centering
    \includegraphics[width=0.5\linewidth]{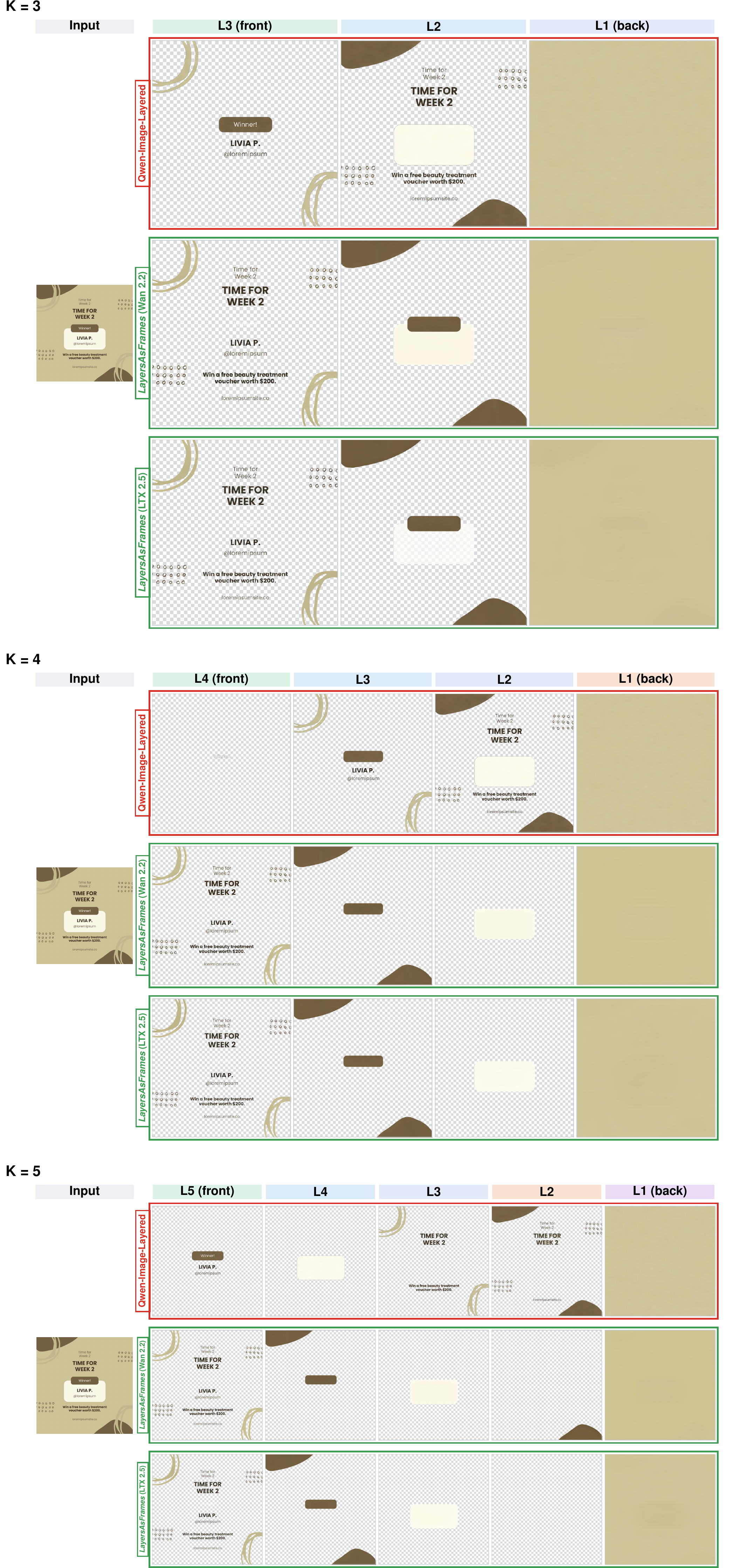}
    \caption{\textbf{Decomposition with a different number of layers} on a \lica{} design with four layers, for $K{=}3$ to $5$. With $K{=}3$, our models merge adjacent layers. With $K{=}5$, they keep the four true layers and leave the additional layer empty or place a single shape in it. In contrast, \qwen{} regroups the elements at every $K$, so its layers are not consistent across settings.}
    \label{fig:wrong_k}
\end{figure}

\method{} takes the number of layers $K$ as input. \cref{fig:wrong_k} shows the effect of requesting a different number of layers than the design contains.

\clearpage

\subsection{Color Layer Separation}
\label{sec:supp_qual_art}
\begin{figure*}[h]
    \centering
    \includegraphics[width=0.6\linewidth]{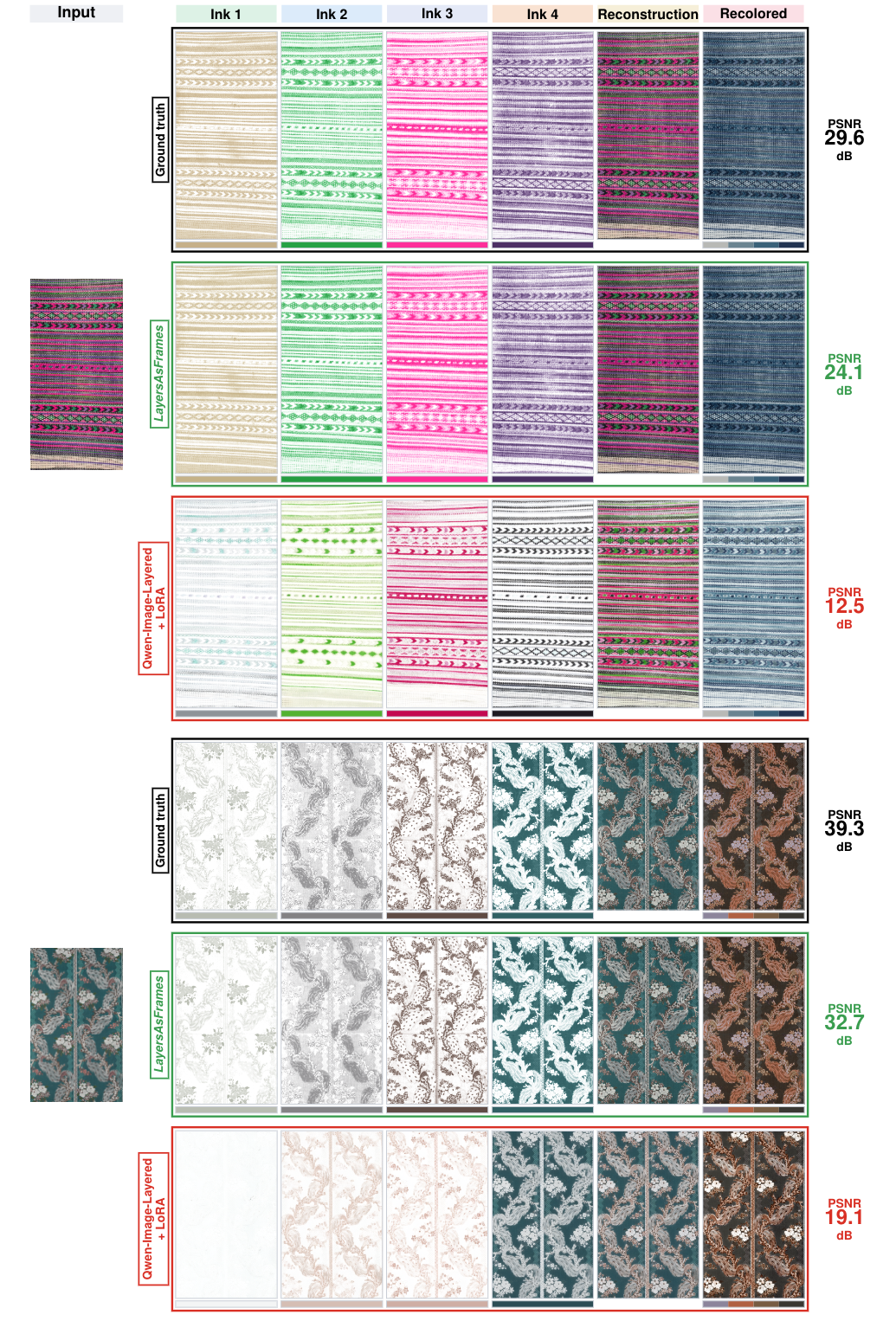}
    \caption{\textbf{Color layer separation on held-out textile artworks.} Each artwork is decomposed into four ink layers, shown with their ink color below. \emph{Reconstruction} recomposes the predicted layers, and \emph{Recolored} recomposes them with a new set of ink colors. \method{} stays close to the ground truth, while \qwen{} with a LoRA mixes or misses inks. The PSNR between the reconstruction and the input is shown on the right.}
    \label{fig:color_sep}
\end{figure*}

We show additional color layer separation results on held-out artworks (\cref{fig:color_sep}). Each artwork is decomposed into four ink layers, each with a single ink color. Both \method{} and \qwen{} are trained with a LoRA on the same 150 artworks.

\noindent \textbf{\method{} recovers each ink as a separate layer.}
Our ink layers match the ground truth in both pattern and color. \qwen{} with a LoRA assigns wrong colors to the inks, mixes several inks into one layer, or leaves layers almost empty. \textbf{Since our layers are accurate, they recompose to the input and can be recolored by changing only the ink colors.}

\clearpage
\subsection{Zero-shot Artwork}
\label{sec:supp_qual_art}
We show examples on real-world artwork. No ground-truth layers exist for these images, so we report the PSNR between the recomposited layers and the input.

\begin{figure*}[h]
    \centering
    \includegraphics[width=0.8\linewidth]{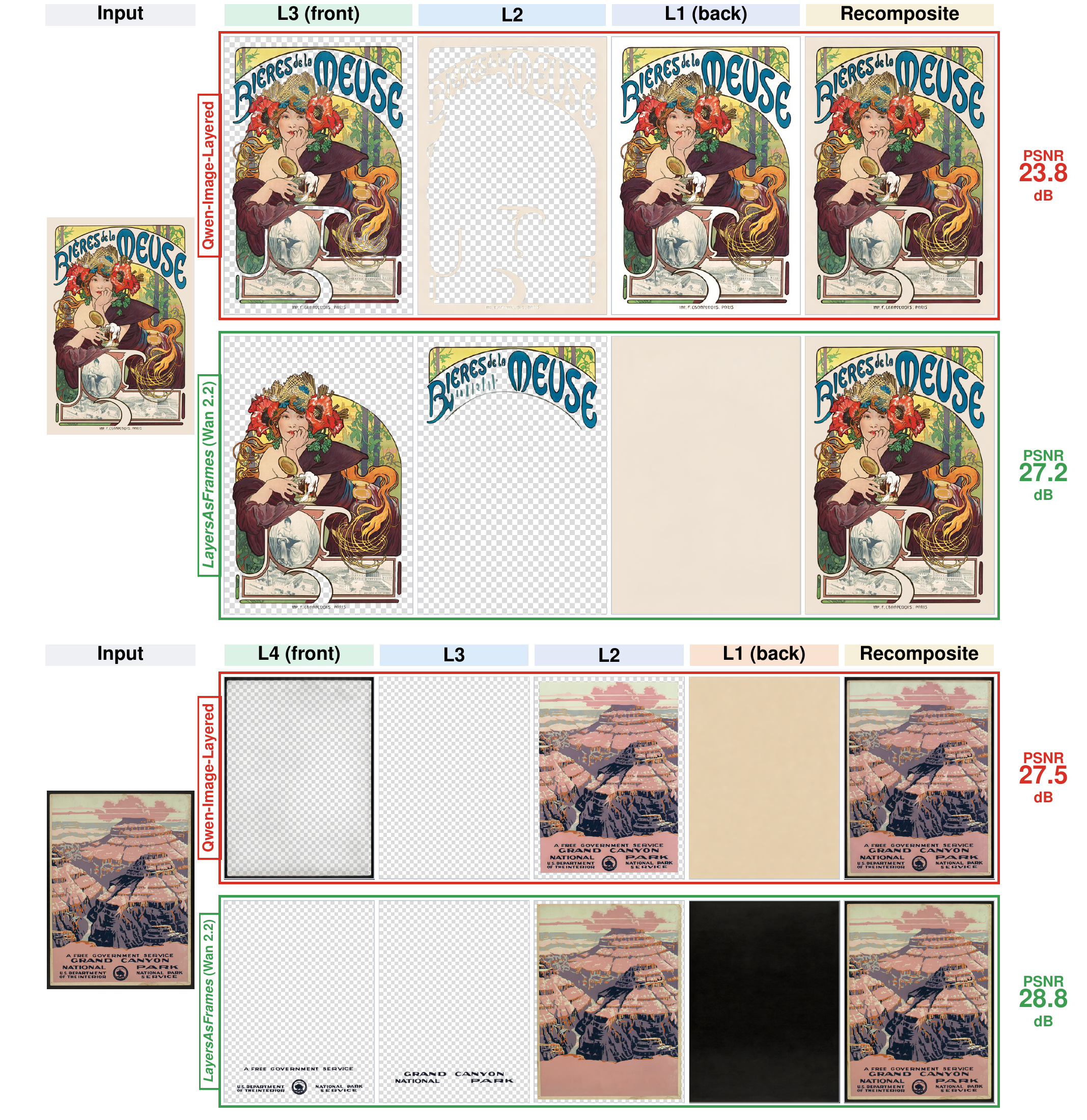}
    \caption{\textbf{Zero-shot decomposition of real-world artwork.} \qwen{} keeps almost the whole poster in one layer. \method{} separates the illustration, the lettering and the background into individual layers. \emph{Recomposite} composites the predicted layers, and its PSNR against the input is shown on the right.}
    \label{fig:artwork}
\end{figure*}

\clearpage

\clearpage
\section{Failure Cases}
\label{sec:supp_failures}
\begin{figure}[!htp]
    \centering
    \includegraphics[width=0.7\linewidth]{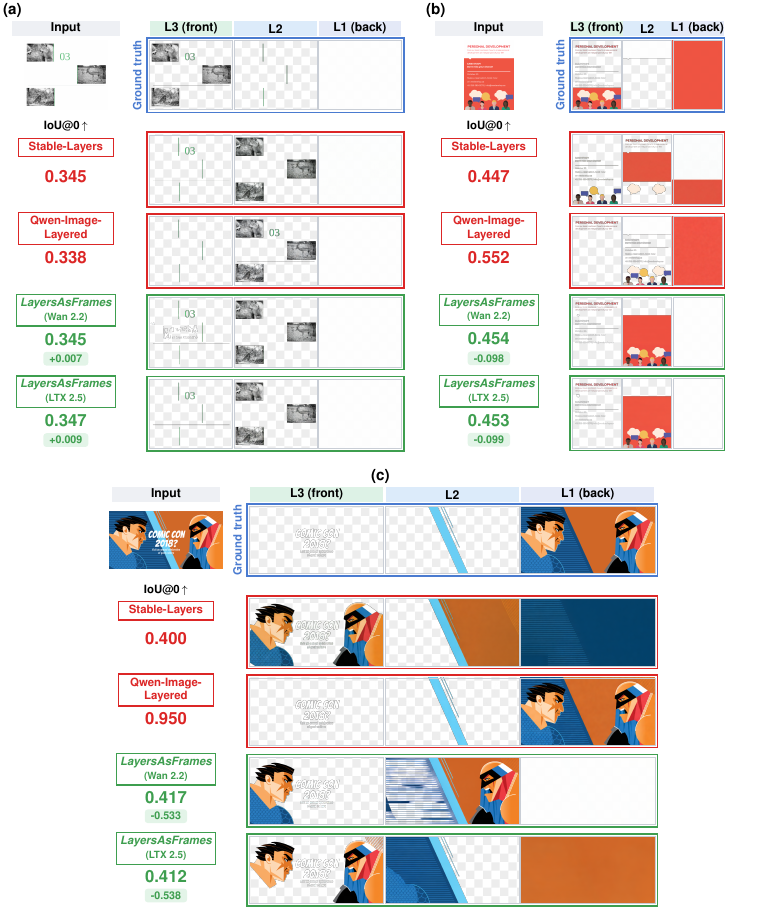}
    \caption{\textbf{Failure cases} on \crello{}, where both of our models fall below 0.5 IoU@0. (a) Elements that never overlap have no depth order visible in the composite. (b) Two flat color regions can each be the background and produce the same composite. (c) A single flat illustration is split into separate layers. In (a) and (b) the predicted layers are valid decompositions that differ from the ground truth.}
    \label{fig:failures}
\end{figure}

Both of our models fall below 0.5 IoU@0 on only 33 of the \crello{} test designs (1.7\%). \textbf{Most of these failures are ambiguities and not errors.} The predicted layers contain the right content but group or order it differently from the ground truth, and allowing merges recovers them (\cref{fig:failures}).

\noindent \textbf{Depth order of elements that never overlap.}
This is the most common cause. When two elements do not overlap, the composite cannot reveal which one is in front. The animal photos and green rules in \cref{fig:failures}a do not overlap, so the ground truth's choice of placing the photos in front is arbitrary, and every method orders them the other way.

\noindent \textbf{Which flat color region is the background.}
In \cref{fig:failures}b, a red page with a white panel on top and a white page with a red panel on top produce the same composite, so both decompositions are valid.

\noindent \textbf{Over-segmentation.}
In \cref{fig:failures}c, the two characters are part of a single flat illustration, but our models decompose them out as separate layers, similar to the training designs.

\end{document}